%% file: main.tex
\PassOptionsToPackage{dvipsnames}{xcolor}
\documentclass[onecolumn]{awomo}
\input{preamble}
\hypersetup{
  pdftitle={Awomo-0.5 Technical Report},
  pdfsubject={Scaling World Action Models with Heterogeneous Embodied Data},
  pdfkeywords={world action models}
}

\title{Awomo-0.5 Technical Report}
  \vspace{-1.0cm}
\author{Awomo-WAM Team\endgraf
  \vspace{0.2em}
  {\normalfont\normalsize See \hyperref[sec:contributions]{Contributions}
  for the full author list.\endgraf}
  \vspace{0.2em}
  {\normalfont\normalsize
  \begin{tabular}{@{}cl@{}}
  \faGithub & \url{https://github.com/Awomo-WestlakeDI/Awomo-0.5} \\
  \raisebox{-0.2em}{\includegraphics[height=0.8em]{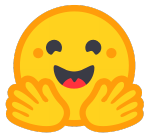}} &
  \url{https://huggingface.co/collections/Auwomo/awomo-05}
  \end{tabular}\endgraf}
}
\date{}

\abstract{
We introduce Awomo-0.5, a world action modeling framework that adapts pretrained visual generators to robot control. Our primary model, \AMOImage{}, represents robot actions as image-like patches and jointly generates a future image and an action chunk, reusing the image transformer's input and output patch projections. We also study \AMOVideo{}, a video-based variant that jointly generates future video and actions through a learned action interface. 
Both models are pretrained on over \num{36000} hours of real-robot trajectories, simulated demonstrations, public and in-house egocentric video, and UMI recordings, and our training data is organized around atomic skill families.
A unified action representation and source-specific validity masks enable joint training across embodiments, covering single-arm, bimanual, dexterous-hand, and mobile platforms. 
We further introduce the Real-World Atomic Skill Benchmark on Piper, designed to assess transfer from atomic-task supervision to unseen conditions and held-out skill compositions. Evaluation spans five simulation benchmarks and this real-world benchmark.
\AMOImage{} achieves a 95.9\% category mean on LIBERO-Plus, 64.4\% overall success on RoboCasa365, and 79.7\% overall success across 69 real-world evaluation entries. With Piper adaptation using only atomic-task demonstrations, it succeeds on five of six held-out compositional entries (83.3\%). These results support direct reuse of image-generation interfaces for robot action learning and demonstrate skill composition in the evaluated real-world tasks.
}

\begin{document}

\maketitle
\justifying

\begingroup
\vspace*{-0.5cm}
\def\amoTeaserHeight{0.375\textheight}
\input{figures/amo_teaser}
\endgroup

\clearpage
\begingroup
\small
\setlength{\cftbeforesecskip}{3pt}
\setlength{\cftbeforesubsecskip}{0pt}
\setlength{\cftbeforesubsubsecskip}{0pt}
\renewcommand{\contentsname}{\textcolor{awomolinkcolor}{Contents}}
\tableofcontents
\endgroup
\clearpage

\section{Introduction}
\label{sec:introduction}

Robot policies must follow language instructions while adapting to changes in objects, scenes, viewpoints, and task requirements. Large vision-language-action models transfer pretrained visual and semantic representations into control~\citep{black2026pi0visionlanguageactionflowmodel,
	intelligence2025pi05visionlanguageactionmodelopenworld,
	zheng2025xvlasoftpromptedtransformerscalable}. World action models draw on pretrained visual generators~\citep{ye2026world,kim2026cosmospolicyfinetuningvideo,guo2026xwam} to learn actions jointly with their visual consequences. Adapting these generators to robot control requires an interface for representing and predicting robot actions within the visual backbone. A central design question is how directly action generation can reuse the pretrained components used for visual generation.

We present Awomo-0.5~\cref{fig:amo-overview}, centered on \AMOImage{}, an action-as-patch world action model that directly reuses an image transformer’s input and output projections for robot action generation. Each action vector is represented as an image-like patch, allowing visual and action tokens to pass through the same patch projections and transformer. Conditioned on language, the current observation, and robot state, the model jointly denoises a future image and an action chunk. We also study \AMOVideo{}, a video-based variant that uses learned action encoding and decoding layers within a shared video-action transformer. This variant provides an additional architecture for examining the transfer of visual generation to control. 

Both variants are pretrained on over \num{36000} hours of real-robot trajectories, simulated demonstrations, public and in-house egocentric video, and UMI recordings. Robot trajectories and retargeted UMI recordings supervise both visual prediction and the available action coordinates. Egocentric video without reliable action labels contributes only to the visual objective. Considering that real-world manipulation tasks are sequences of physical primitives, we organize the pretraining corpus around atomic skill families rather than end-to-end task labels, and long-horizon episodes are decomposed into atomic segments. 
This organization makes coverage gaps directly measurable, and also supports cross-embodiment transfer. 

We treat cross-embodiment generalization as a core capability of our models.
However, training across heterogeneous embodied data requires accommodating differences in action dimensions, coordinate conventions, and label availability. Therefore, we use a unified action representation, embodiment-aware conditioning, and source-specific validity masks. This formulation supports joint training across sources with different levels of action supervision, and allows our models to be trained to control single-arm, bimanual, and dexterous platforms simultaneously, rather than fitting a separate policy per robot.

Evaluating generalization also requires distinguishing execution of learned
skills from their reuse under new conditions and compound instructions. We
therefore design the \textit{Real-World Atomic Skill Benchmark} on the Piper platform. We collect 3,921 demonstrations spanning five atomic task types and construct 69 evaluation entries, divided into
44 seen atomic entries, 19 held-out atomic entries, and six compositional entries. Piper adaptation uses only demonstrations of individual task goals; compound instructions are reserved for evaluation. The compositional tasks test repeated use of a skill across objects and ordered execution of different skills. For example, placing two blocks into a plate requires repeating a placement skill, while placing one block into the plate and then stacking another on it requires the first operation to establish the conditions for the second.

We evaluate downstream adaptation on five simulation benchmarks and our real-world benchmark. The simulation suite covers robustness to perturbations, bimanual manipulation, diverse manipulation tasks, kitchen-task composition, and object interaction. \AMOImage{} achieves a 95.9\% category mean on LIBERO-Plus, 64.4\% overall success on RoboCasa365, and 79.7\% overall success on the Real-World Atomic Skill Benchmark. It completes five of the six held-out compositional entries (83.3\%), while the evaluated $\pi_{0.5}$ and DreamZero baselines complete none. Across evaluations reporting both Awomo-0.5 variants, the image-based model achieves higher overall success in most settings.

This report makes three main contributions:
\begin{itemize}
	\item We introduce two implementations for adapting pretrained visual
	      generators to robot control: an image-based action-as-patch interface and a
	      video-based joint video-action interface.
	\item We build a large heterogeneous pretraining mixture organized by atomic capabilities, and a unified action representation is designed to support cross-embodiment generalization.
	\item We evaluate downstream adaptation in simulation and in the real world,
	      including a diagnostic benchmark that measures transfer from an atomic task
	      supervision to unseen conditions and multi-goal instructions.
\end{itemize}

\section{Architecture}
\label{sec:architecture}

Awomo-0.5 formulates robot control as conditional flow generation over visual
and action variables. The conditioning context $\mathbf{c}$ contains an
embodied prompt (\cref{sec:prompt-conditioning}), the current
camera observations, and the current robot state. The generated variables are a
future visual latent $\mathbf{x}$ and an action chunk
$\mathbf{a}\in\mathbb{R}^{H\times 80}$ of horizon $H$. Both are initialized from
noise and iteratively denoised by one shared transformer; the state remains a
condition and is not predicted. Multiple camera views are tiled into a single
mosaic frame, so a fixed visual input interface serves single-arm, bimanual, and
mobile platforms.

States and actions use the 80-dimensional unified space of
\cref{sec:unified-format}. Each dataset scatters its native dimensions
into fixed slots after per-dataset quantile normalization, and the validity mask
$\mathbf{m}$ marks the slots that the embodiment provides. At inference, the
generated chunk is gathered back through the same index map and
de-normalized into native robot commands.

\Cref{fig:amo-method} shows how both variants are trained. They read the
same inputs: the text prompt, the camera observations, the robot state, and the
targets $\mathbf{x}_0$ and $\mathbf{a}_0$, which are noised at a shared flow
time $t$ (\cref{sec:pretraining-objective}). Each variant turns these
inputs into tokens with its own encoders, processes the tokens with its
pretrained transformer backbone, and maps the outputs to the visual velocity
$\hat{\mathbf{v}}_x$ and the action velocity $\hat{\mathbf{v}}_a$. The variants
differ in the visual prior, the text encoder, and how actions enter and leave
the backbone.

\input{figures/amo_method}

\subsection{Image-based action generation}
\label{sec:arch-image}

\AMOImage{} is initialized from the FLUX.2-klein-base-4B image transformer. Four
encoders turn the inputs into tokens. A Qwen3-VL-4B-Instruct encoder reads the
current observation followed by the text prompt; hidden states from layers 9,
18, and 27 are concatenated into 7680-dimensional context tokens, and up to 128
text positions are kept. It is frozen in pretraining and unfrozen in
fine-tuning only for benchmarks with subtask goals. A linear layer maps the current state to one context
token that is inserted after the valid text tokens. The frozen FLUX.2
autoencoder encodes the current frame as a clean reference image and the frame
aligned with the end of the action chunk as the noisy future-image target, and
both latents are flattened into 128-channel patches. Each action step, an
80-dimensional vector, is zero-padded to the same width and treated as one
additional patch.

The patch sequence is therefore [reference image, noisy future image, noisy
actions], and all patches share the transformer's input projection and output
projection. The backbone contains 5 double-stream blocks followed by 20
single-stream blocks with hidden size 3072. In a double-stream block, the
context tokens and the image and action patches keep separate timestep
modulation and feed-forward weights and interact through joint attention; a
single-stream block processes all tokens with one set of weights. The first 80
channels of the output at each action position give the action velocity, so the
model needs no separate action expert and the pretrained image backbone
processes actions directly. The future-image patches are decoded by the frozen
autoencoder.

\subsection{Video-based action generation}
\label{sec:arch-video}

\AMOVideo{} is initialized from the Wan2.2-TI2V-5B video transformer. The frozen
Wan2.2 video autoencoder encodes the observation clip into video latents, which
enter through the backbone's 3D convolutional patch embedding. A learned action
encoder maps noisy actions and their diffusion timestep into the transformer's
token space, and an independent MLP embeds the state. The text prompt is encoded
by the frozen UMT5-XXL text encoder and is not part of the token sequence.

Each backbone block applies timestep modulation, self-attention over the video,
state, and action tokens, cross-attention to the UMT5-XXL text features, and a
feed-forward layer. A video head predicts the velocity of the video latents, and
a dedicated MLP decoder maps the action tokens to the action velocity. The
initial observation frame is kept clean as context and excluded from the visual
loss; the model jointly denoises the following video frames and the aligned
actions.

\AMOVideo{} groups time into chunks. Each chunk pairs one block of future video
latents with $H=24$ actions and the state at the start of the chunk, and
pretraining uses four chunks per sample.
\AMOImage{} uses one chunk per sample for some datasets, conditioning on the
current frame only, and several chunks per sample for others, conditioning
each chunk on the clean frames up to its start (\cref{sec:attention-masks}).

\input{figures/amo_attention_mask}

\subsection{Attention masks}
\label{sec:attention-masks}
\label{sec:arch-attention}

The attention masks in \cref{fig:amo-attention-mask} preserve clean visual
history while preventing predicted chunks from leaking future information. In
\AMOImage{}, the condition tokens (text, state, and clean reference image)
attend only to condition tokens, and the noisy image and action tokens attend to
all valid tokens. When a sample contains several chunks, the noisy image and
action tokens of a chunk attend to the text, the state of that chunk, the clean
images up to the chunk start, and the noisy tokens of the same chunk; noisy
tokens and states of different chunks do not attend to each other. In
\AMOVideo{}, self-attention is block-causal over chunks: clean video tokens
attend to clean video up to the current block, each state token attends only to
itself, and the noisy video and action tokens of a chunk attend to the clean
history together with the noisy video, actions, and state of the same chunk.
Text enters every non-text token through cross-attention. These masks let both
variants learn from multi-chunk sequences under teacher forcing while retaining
the dependency structure required at inference time.

At inference, both variables start from Gaussian noise and are integrated over
a fixed number of denoising steps. The robot executes a prefix of the generated
chunk and then replans from new observations; the per-benchmark settings are
listed in \cref{tab:inference-config}.

\subsection{Flow-matching objective}
\label{sec:pretraining-objective}

Pretraining uses paired flow-matching objectives for visual generation and
action generation. \AMOImage{} predicts a future image and its aligned action
chunk from the current image, instruction, and state. \AMOVideo{} predicts
future video content together with the corresponding actions from an observation
history.

Let $\mathbf{x}_0$ denote the clean visual latent of the prediction target, a
future image for \AMOImage{} and future video content for \AMOVideo{}, and let
$\mathbf{a}_0\in\mathbb{R}^{H\times 80}$ denote the aligned action chunk of
horizon $H$ in the unified action space. The conditioning context $\mathbf{c}$
contains the instruction, current visual observations, and robot state. For a
flow time $t\in[0,1]$ and Gaussian noise
$\boldsymbol{\epsilon}_x,\boldsymbol{\epsilon}_a\sim\mathcal{N}(\mathbf{0},\mathbf{I})$,
both variables follow the linear interpolation path
\begin{equation}
	\mathbf{x}_t=(1-t)\,\mathbf{x}_0+t\,\boldsymbol{\epsilon}_x,\qquad
	\mathbf{a}_t=(1-t)\,\mathbf{a}_0+t\,\boldsymbol{\epsilon}_a,
	\label{eq:flow-path}
\end{equation}
whose target velocities are $\boldsymbol{\epsilon}_x-\mathbf{x}_0$ and
$\boldsymbol{\epsilon}_a-\mathbf{a}_0$. The shared transformer predicts both
velocities from the joint noisy input,
$(\hat{\mathbf{v}}_x,\hat{\mathbf{v}}_a)=v_\theta(\mathbf{x}_t,\mathbf{a}_t,t,\mathbf{c})$,
and is trained with
\begin{align}
	\mathcal{L}_{\text{vis}} & =
	\mathbb{E}\Big[\big\lVert\hat{\mathbf{v}}_x-(\boldsymbol{\epsilon}_x-\mathbf{x}_0)\big\rVert_2^2\Big],
	\label{eq:loss-vis}                                                                                   \\
	\mathcal{L}_{\text{act}} & =
	\mathbb{E}\bigg[\frac{\delta}{H\lVert\mathbf{m}\rVert_1}
		\big\lVert\mathbf{m}\odot\big(\hat{\mathbf{v}}_a-(\boldsymbol{\epsilon}_a-\mathbf{a}_0)\big)\big\rVert_2^2\bigg],
	\label{eq:loss-act}                                                                                   \\
	\mathcal{L}              & = \lambda_v\,\mathcal{L}_{\text{vis}}+\lambda_a\,\mathcal{L}_{\text{act}},
	\label{eq:loss-total}
\end{align}
where $\mathbf{m}\in\{0,1\}^{80}$ is the validity mask of
\cref{sec:unified-format}, broadcast over the $H$ action steps,
$\delta\in\{0,1\}$ indicates whether the sample carries reliable action
labels, and $\lambda_v$ and $\lambda_a$ weight the visual and action terms.
For robot trajectories and
retargeted UMI recordings, $\delta=1$ and both objectives are active. For
egocentric sources without reliable robot commands, $\delta=0$ removes the
action loss while retaining the visual objective. Within action-labeled samples,
$\mathbf{m}$ excludes unsupported embodiment dimensions, allowing a shared model
to learn from platforms with different control spaces without fabricating
labels. At inference, both variables start from noise at $t=1$ and are
integrated to $t=0$ with the predicted velocities.

The objective therefore separates what each source can supervise while keeping
the backbone and conditioning interface shared. Visual-only data broadens the
model's representation of objects, scenes, and manipulation dynamics; robot and
retargeted data anchor that representation to executable actions.

\input{section/03_data}

\section{Pretraining Analysis}
\label{sec:pretraining}

This section analyzes pretraining through per-skill validation error, its effect on downstream adaptation, and ablations on human data.

\input{section/04_pretrain_atomic_ability}

\input{section/04_pretraining_adaptation}

\input{section/04_human_pretraining_ablation}

\FloatBarrier

\input{post_training}
\FloatBarrier

\input{section/07_real_world_experiments}

\section{Related Work}
\label{sec:related-work}

\paragraph{Vision-language-action models.}
Vision-language-action models map visual observations and language instructions
to robot commands, often by adapting large multimodal representations to
continuous or tokenized control. $\pi_0$ and $\pi_{0.5}$ use flow-based action
generation at scale, with the latter emphasizing open-world generalization
\citep{black2026pi0visionlanguageactionflowmodel,
	intelligence2025pi05visionlanguageactionmodelopenworld}. X-VLA studies a scalable
cross-embodiment interface through soft prompts
\citep{zheng2025xvlasoftpromptedtransformerscalable}. These models establish the
value of large-scale semantic pretraining for action generation. Awomo-0.5
instead starts from visual-generation backbones and makes the visual future an
explicit part of the control objective.

\paragraph{World action models.}
World action models jointly represent environment dynamics and robot actions.
DreamZero shows that a video generator can become a zero-shot policy
\citep{ye2026world}, and Cosmos Policy fine-tunes a video model for visuomotor
control and planning \citep{kim2026cosmospolicyfinetuningvideo}. Subsequent work
explores asynchronous video-action denoising, latent dynamics, native
video-action pretraining, and efficient inference
\citep{guo2026xwam,li2026lingbotva,zhang2026lingbotva2,
	yuan2026fastwamworldactionmodels}. ImageWAM questions whether a single generated
image can provide sufficient dynamics supervision
\citep{zhang2026imagewam}. Awomo-0.5 studies both sides of this design choice
under a shared data and evaluation program: \AMOImage{} integrates actions as
image-like patches, while \AMOVideo{} retains explicit future-video generation.

\paragraph{Heterogeneous embodied pretraining.}
Large robot datasets improve diversity but differ in embodiment, observation
layout, action convention, and annotation quality. Egocentric human video adds
broader object and scene coverage, yet does not always provide executable robot
actions. Our data pipeline addresses this mismatch with source-specific validity
masks, an end-effector-centered action space, and embodiment-aware conditioning.
This design complements prior efforts that scale robot experience or learn
latent dynamics from egocentric video \citep{luo2026beingh07latentworldactionmodel}.

\section{Limitations}
\label{sec:limitations}

\paragraph{Inference cost.}
Both variants denoise visual content together with each action chunk, using 10
to 16 denoising steps per replanning call. \AMOVideo{} additionally conditions
on a multi-frame observation history and generates future video. On LIBERO-Plus,
RoboTwin 2.0, and MolmoSpaces, \AMOVideo{} also applies classifier-free guidance
with a scale of 5, which adds an unconditional forward pass at every denoising
step (\cref{tab:inference-config}). This joint
generation makes each control step more expensive than a policy that predicts
actions alone, and it limits the replanning frequency available for reactive or
high-rate control.

\paragraph{Generalization beyond trained skills.}
Skill composition works when the required atomic skills appear in the
post-training data, but it extends poorly to unseen skill parameters. All
evaluated policies fail the held-out left-relation and third-drawer-opening
conditions, and ordered placement followed by stacking remains substantially
harder than repeating a placement skill. Robustness to scene variation is also
incomplete: on RoboDojo, success under randomized generalization is 14.11
percentage points lower than under standard conditions, and long-horizon tasks
often make partial progress without reaching completion.

\paragraph{Action supervision from human data.}
Egocentric video contributes only to the visual objective because its actions
are masked, and UMI recordings supervise only end-effector poses and a
parallel-gripper aperture. Human data therefore provide no direct supervision
for dexterous hands, mobile bases, or whole-body control, and the corresponding
slots of the unified action space are learned from robot data alone.

\section{Conclusion}
\label{sec:conclusion}

Awomo-0.5 turns pretrained image and video generators into robot policies through
two direct action interfaces. \AMOImage{} shares image-patch projections with
actions, while \AMOVideo{} embeds actions in a joint video-action transformer.
Combined with a heterogeneous corpus of over \num{36000} hours and a unified masked action
space, both variants adapt to simulation and real-world manipulation tasks. The
reported results favor the image-based route for LIBERO-Plus adaptation and
real-world skill composition. More
controlled ablations and broader deployment are required, but the present study
supports visual generation as a practical backbone for scalable robot learning.

\section{Contributions}
\label{sec:contributions}

Contributors are listed alphabetically by first name.

\paragraph{Model Training.}
Heng Jia, Jiahuan Zhang, Jian Zhang, Liyang Jin, Maochun Luo, Shiwen Li,
Tianheng Wang, Yadong Li, Zhe Yang, Zijian Ma.

\paragraph{Data \& Infra.}
Bin Zhu, Danjiao Ma, Xin Wang, Yongqiang Huang, Zhiyi Hou.

\paragraph{Project Leads.}
Jianhua Xu, Tong Zhang.

\paragraph{Project Sponsors.}
Jianhua Xu, Kaicheng Yu.

\bibliographystyle{unsrtnat}
\bibliography{references,section/03_data_reference}

\input{appendix}

\end{document}

%% file: preamble.tex
\usepackage{booktabs} %
\usepackage{amsmath}
\usepackage{siunitx} %
\usepackage{colortbl} %
\usepackage[T1]{fontenc}    %
\usepackage{graphicx} %
\usepackage{fontawesome5} %

\usepackage{hyperref}       %
\usepackage[utf8]{inputenc} %
\usepackage{multirow, multicol} %
\usepackage{tabularray} %
\UseTblrLibrary{booktabs,siunitx}
\usepackage{pifont} %
\usepackage{url}            %
\usepackage{xcolor}
\definecolor{amoimagecolor}{HTML}{147D80}
\definecolor{amovideocolor}{HTML}{7455A5}
\DeclareRobustCommand{\AMOImage}{\textcolor{amoimagecolor}{\textbf{Awomo-0.5I}}}
\DeclareRobustCommand{\AMOVideo}{\textcolor{amovideocolor}{\textbf{Awomo-0.5V}}}
\usepackage{caption}
\usepackage[titles]{tocloft}

\cftsetindents{section}{0pt}{2em}
\cftsetindents{subsection}{2em}{2.6em}
\cftsetindents{subsubsection}{4.6em}{3.4em}

\newcommand{\cmark}{\ding{51}}
\newcommand{\xmark}{\ding{55}}

\newcommand{\hfcheck}[1]{\href{#1}{\ding{51}}}
\newcolumntype{H}{>{\setbox0=\hbox\bgroup}c<{\egroup}@{\hspace{-\tabcolsep}}}

\makeatletter
\patchcmd{\NAT@citexnum}{\def@NAT@last@yr{--\NAT@penalty}}{\def@NAT@last@yr{-\NAT@penalty}}{}{\PackageWarning{awomo}{Failed to patch natbib citation range dash}}
\makeatother

\newif\iffinalbuild
\finalbuildfalse

\newcommand{\auditmode}{paper}

\makeatletter
\def\audit@mode@review{review}
\def\audit@mode@paper{paper}
\def\audit@mode@off{off}
\edef\audit@selectedmode{\auditmode}
\newif\ifauditreview
\newif\ifauditpaper
\newif\ifauditoff
\ifx\audit@selectedmode\audit@mode@review
  \auditreviewtrue
  \auditpaperfalse
  \auditofffalse
\else\ifx\audit@selectedmode\audit@mode@paper
  \auditreviewfalse
  \auditpapertrue
  \auditofffalse
\else\ifx\audit@selectedmode\audit@mode@off
  \auditreviewfalse
  \auditpaperfalse
  \auditofftrue
\else
  \PackageError{awomo}{Invalid audit mode `\auditmode`}{Use review, paper, or off.}
\fi\fi\fi

\newcommand{\auditedarxivids}{2608.01265,2607.18060,2607.13429,2607.04816,2606.17846,2607.00678,2601.11404,2605.03269,2605.11832,2605.24890,2504.16054,2605.29416,2606.03784,2606.17046,2606.25215,2603.16666,2605.00078,2601.16163,2606.19531}
\newcommand{\reportedauditedarxivids}{2606.17846,2607.00678}
\newcommand{\liberoplushiddenproofids}{}
\newcommand{\robotwinauditedarxivids}{full-2606.30552-pi0,full-2512.13030-xvla,full-2601.18692}

\newif\ifrowaudited
\newcommand{\ifaudited}[1]{%
  \global\rowauditedfalse
  \def\@thisaxid{#1}%
  \@for\@ax:=\auditedarxivids\do{\ifx\@ax\@thisaxid\global\rowauditedtrue\fi}%
}
\newcommand{\auditlink}[2]{%
  \ifauditpaper
    \href{https://arxiv.org/abs/#1}{#2}%
  \else\ifauditreview
    \ifaudited{#1}%
    \ifrowaudited
      \href{https://arxiv.org/abs/#1}{#2}%
    \else
      \hyperlink{audit:#1}{#2}%
    \fi
  \else
    #2%
  \fi\fi
}
\newcommand{\auditlinkfrom}[3]{%
  \ifauditpaper
    \href{https://arxiv.org/abs/#2}{#3}%
  \else\ifauditreview
    \def\@thisreported{#2}%
    \global\rowauditedfalse
    \@for\@reportedid:=\reportedauditedarxivids\do{\ifx\@reportedid\@thisreported\global\rowauditedtrue\fi}%
    \ifrowaudited
      \href{https://arxiv.org/abs/#2}{#3}%
    \else
      \hyperlink{audit:#1}{#3}%
    \fi
  \else
    #3%
  \fi\fi
}

\makeatletter
\newcommand{\robotwinlink}[2]{%
  \ifauditpaper
    \href{https://arxiv.org/abs/#1}{#2}%
  \else\ifauditreview
    \def\@robotwinthis{#1}%
    \global\rowauditedfalse
    \@for\@robotwindone:=\robotwinauditedarxivids\do{\ifx\@robotwindone\@robotwinthis\global\rowauditedtrue\fi}%
    \ifrowaudited \href{https://arxiv.org/abs/#1}{#2}\else \hyperlink{audit:#1}{#2}\fi
  \else
    #2%
  \fi\fi
}
\makeatother
\makeatletter
\newcommand{\robotwinprooflink}[3]{%
  \def\@robotwinsource{#1}%
  \def\@robotwinurl{#2}%
  \global\rowauditedfalse
  \@for\@robotwindone:=\robotwinauditedarxivids\do{\ifx\@robotwindone\@robotwinsource\global\rowauditedtrue\fi}%
  \ifauditreview
    \ifrowaudited
      \ifx\@robotwinurl\@empty #3\else\href{#2}{#3}\fi
    \else
      \hyperlink{audit:robotwin:#1}{#3}%
    \fi
  \else\ifauditpaper
    \ifx\@robotwinurl\@empty #3\else\href{#2}{#3}\fi
  \else #3\fi\fi
}
\makeatother
\makeatletter
\newcommand{\benchmarklink}[4]{%
  \ifauditpaper
    \href{https://arxiv.org/abs/#1}{#4}%
  \else\ifauditreview
    \global\rowauditedfalse
    \def\@benchthis{#1}%
    \@for\@benchone:=#2\do{\ifx\@benchone\@benchthis\global\rowauditedtrue\fi}%
    \ifrowaudited\href{https://arxiv.org/abs/#1}{#4}\else\hyperlink{audit:#3:#1}{#4}\fi
  \else
    #4%
  \fi\fi
}
\newcommand{\benchmarkproofblock}[3]{%
  \ifauditreview
    \@for\@benchax:=#3\do{%
      \hypertarget{audit:#1:\@benchax}{}%
      \par\medskip
      \begin{center}
        \includegraphics[width=0.7\textwidth,height=0.82\textheight,keepaspectratio]{#2/\@benchax.jpg}
        \par\smallskip
        {\small proof: \texttt{\@benchax}}%
      \end{center}
    }%
  \fi
}
\makeatother

\makeatother

\makeatletter
\newcommand{\auditproofblock}[1]{%
  \ifauditreview
    \@for\@ax:=#1\do{%
      \global\rowauditedfalse
      \@for\@done:=\auditedarxivids\do{\ifx\@done\@ax\global\rowauditedtrue\fi}%
      \def\@hideprooffalse{0}%
      \@for\@hidden:=\liberoplushiddenproofids\do{\ifx\@hidden\@ax\def\@hideprooffalse{1}\fi}%
      \ifrowaudited\else\ifnum\@hideprooffalse=0
        \hypertarget{audit:\@ax}{}%
        \par\medskip
        \begin{center}
          \includegraphics[width=0.7\textwidth]{audit/libero_plus/\@ax.jpg}
          \par\smallskip
          {\small proof: \texttt{\@ax}}
        \end{center}
      \fi\fi
    }%
  \fi
}
\makeatother
\makeatletter

\newcommand{\auditproofsourcehidden}[2]{%
  \ifauditreview\hypertarget{audit:#1}{}\fi
}
\makeatother
\makeatletter
\newcommand{\auditproofblockpath}[2]{%
  \ifauditreview
    \@for\@ax:=#2\do{%
      \global\rowauditedfalse
      \@for\@done:=\robotwinauditedarxivids\do{\ifx\@done\@ax\global\rowauditedtrue\fi}%
      \ifrowaudited\else
        \clearpage
        \hypertarget{audit:robotwin:\@ax}{}%
        \par\medskip
        \begin{center}
          \IfFileExists{#1/\@ax.pdf}{%
            \includegraphics[width=\textwidth,height=0.82\textheight,keepaspectratio]{#1/\@ax.pdf}%
          }{%
            \includegraphics[width=0.7\textwidth]{#1/\@ax.jpg}%
          }%
          \par\smallskip
          {\small proof: \texttt{\expandafter\detokenize\expandafter{\@ax}}}
        \end{center}
      \fi
    }%
  \fi
}
\makeatother
\definecolor{tabfirst}{rgb}{1,0.7,0.7}
\definecolor{tabsecond}{rgb}{1,0.85,0.7}
\definecolor{tabthird}{rgb}{1,1,0.7}
\definecolor{darkred}{rgb}{0.6,0.16,0.25}
\definecolor{heavygray}{gray}{0.90}

\usepackage{tikz}
\usetikzlibrary{positioning,arrows.meta,calc,fit,backgrounds,decorations.pathreplacing}
\definecolor{apviolet}{HTML}{5B35D5}
\definecolor{apslate}{HTML}{7F8CA3}
\definecolor{apblue}{HTML}{7FA9DC}
\definecolor{appink}{HTML}{E093B0}
\definecolor{apgreen}{HTML}{2E8B57}
\definecolor{apink}{HTML}{071A4A}

%% file: figures/amo_teaser.tex
\begin{figure}[H]
    \centering
    \providecommand{\amoTeaserHeight}{0.58\textheight}
    \includegraphics[width=\linewidth,height=\amoTeaserHeight,keepaspectratio]{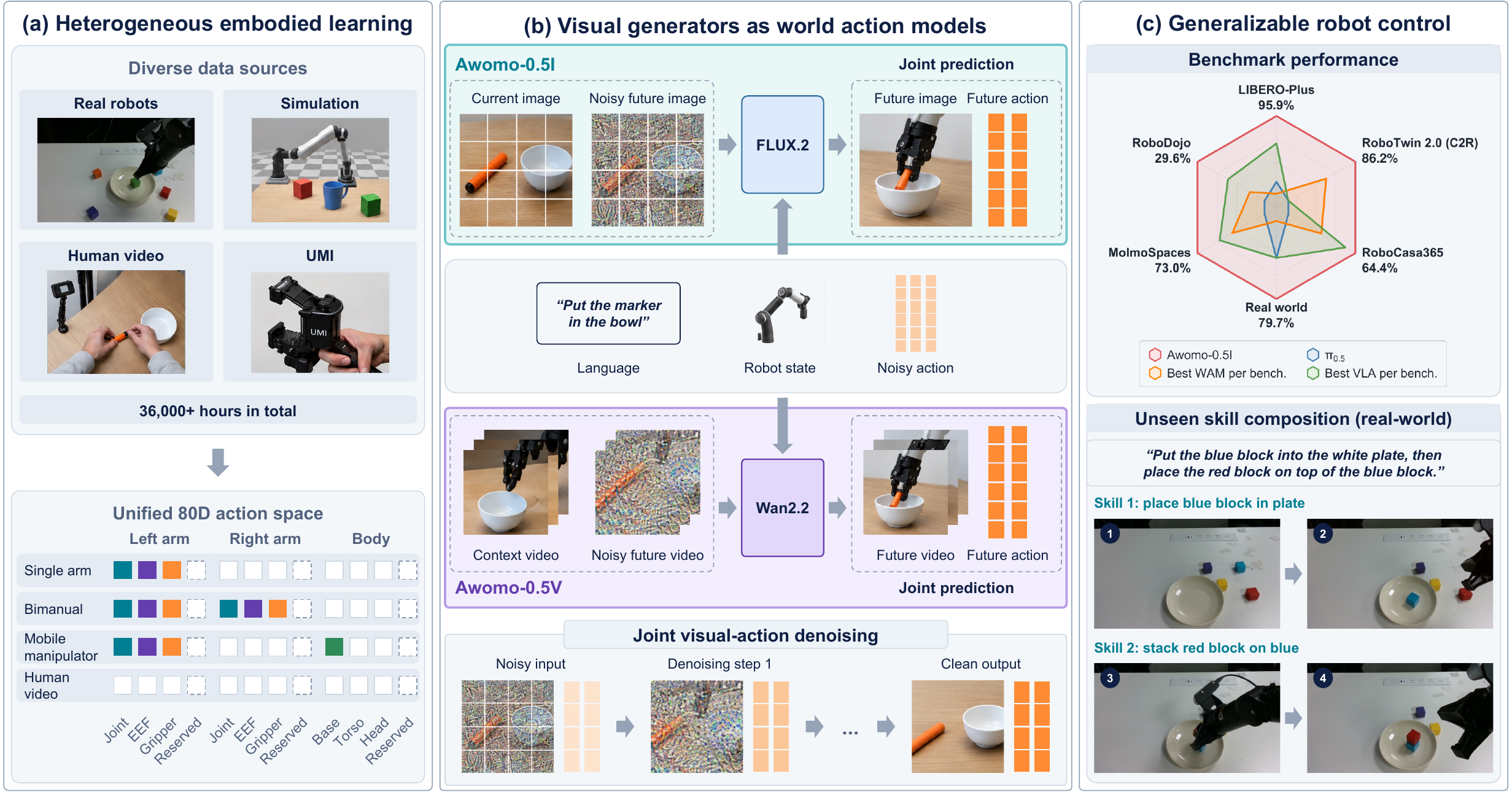}
    \caption{Overview of Awomo-0.5. We pretrain world action models on
    heterogeneous robot and human data in a unified action space; the resulting
    \AMOImage{} performs strongly across simulation and real-world benchmarks.}
    \label{fig:amo-overview}
\end{figure}

%% file: figures/amo_method.tex
\begin{figure}[!tp]
    \centering
    \includegraphics[width=\linewidth,height=0.58\textheight,keepaspectratio]{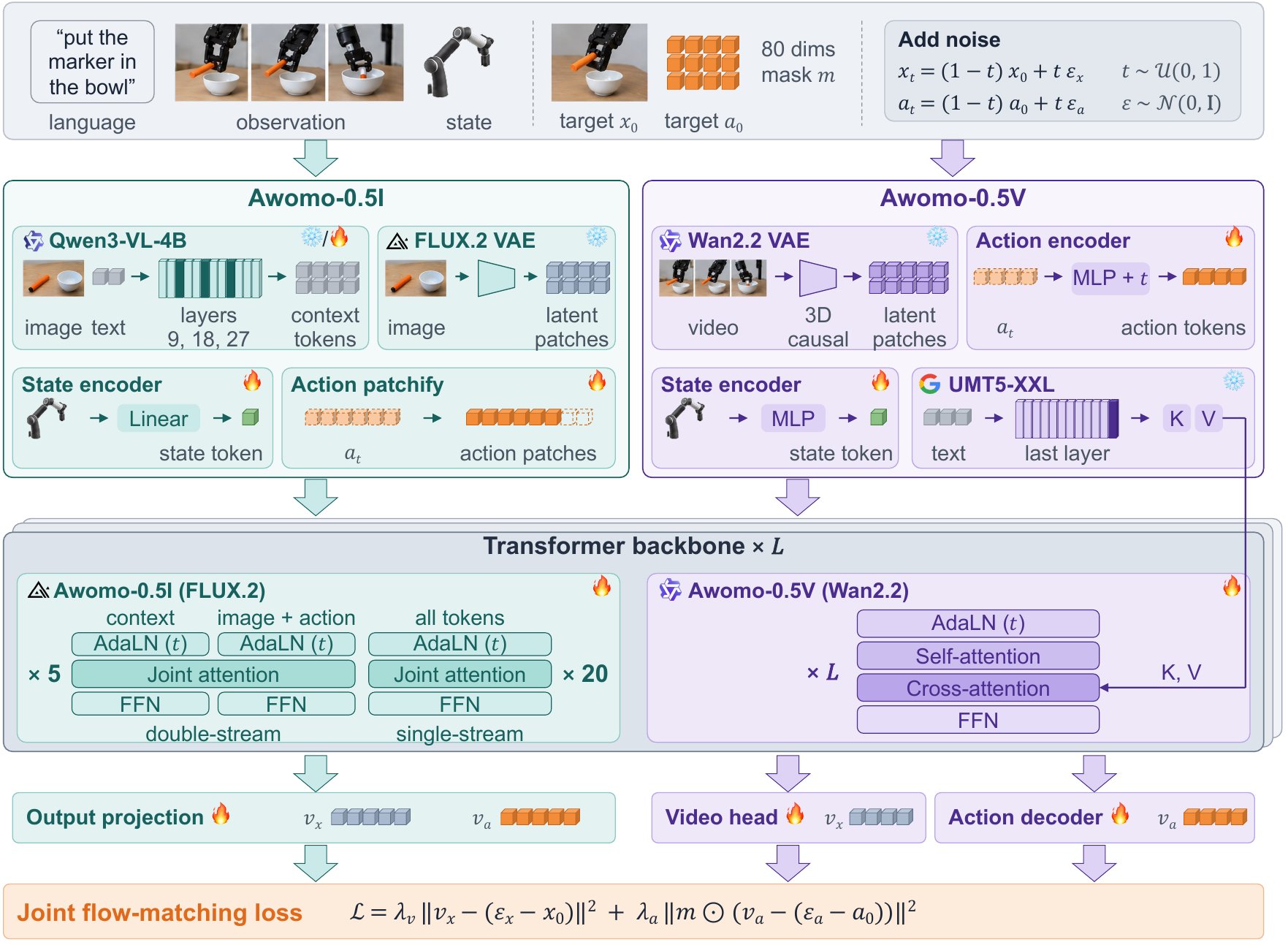}
    \caption{Training architectures of \AMOImage{} and \AMOVideo{}.}
    \label{fig:amo-method}
\end{figure}

%% file: figures/amo_attention_mask.tex
\begin{figure}[!tp]
    \centering
    \includegraphics[width=\linewidth]{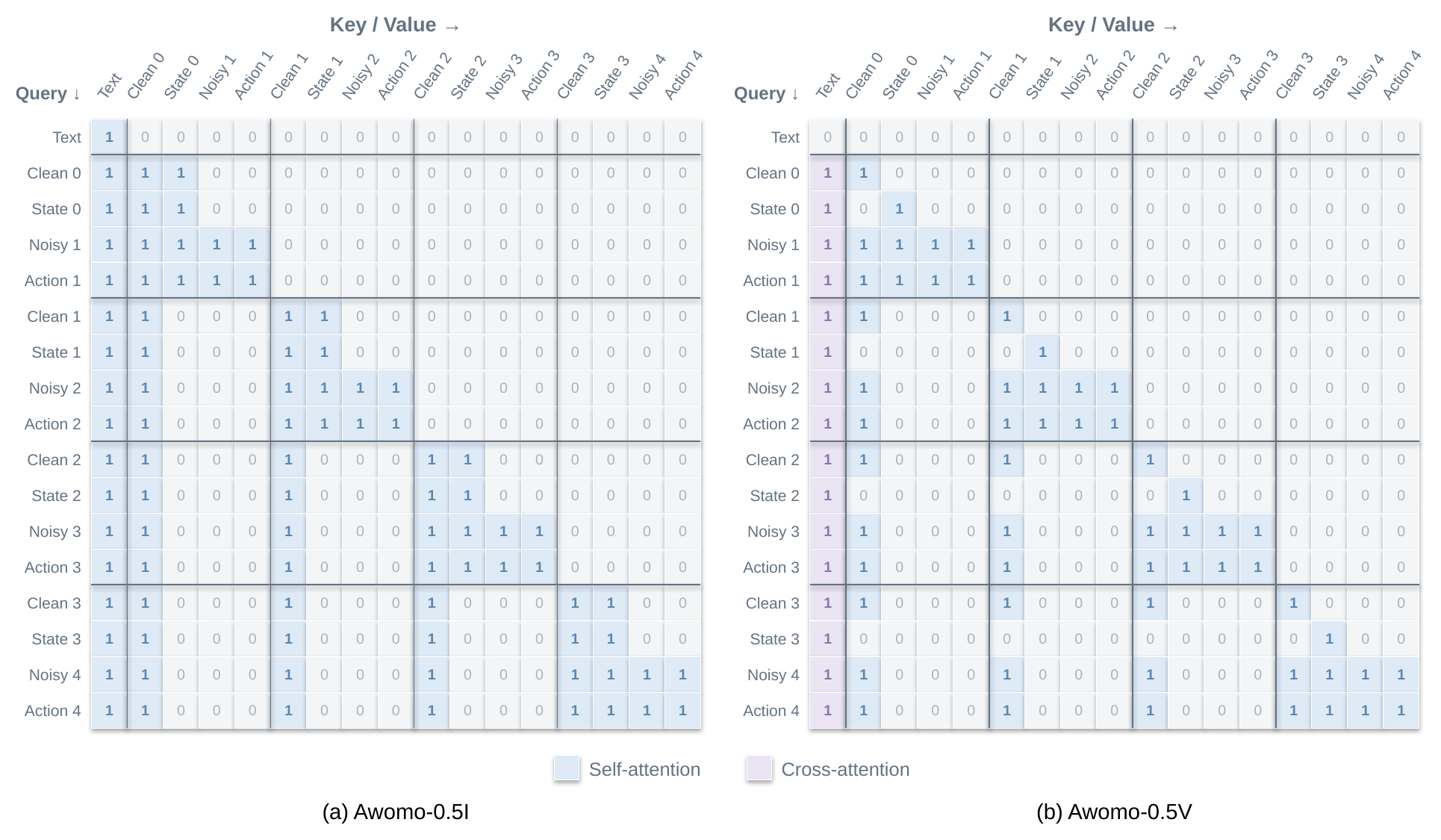}
    \caption{Attention masks of \AMOImage{} and \AMOVideo{}.}
    \label{fig:amo-attention-mask}
\end{figure}

%% file: section/03_data.tex
\section{Pretraining Data}

\subsection{Data Composition}
\label{sec:data-composition}

The pretraining corpus determines the effective upper bound on how far the model can be optimized across heterogeneous embodiments and task families. Accordingly, a large-scale and heterogeneous pretraining mixture is constructed to endow the model with broad embodied perception, spatial reasoning, and action-generation capabilities. As shown in \cref{tab:pretraining-data-composition}, the mixture is partitioned into four source categories: real robot trajectories (\SI{30}{\percent}), simulated robot trajectories (\SI{30}{\percent}), UMI human demonstrations (\SI{20}{\percent}), and pure egocentric human video (\SI{20}{\percent}). In aggregate, the corpus comprises over \num{36000} hours of multi-domain interaction data.

\begin{table}[htp]
    \centering
    \caption{Composition of the Awomo-0.5 pretraining corpus.}
    \label{tab:pretraining-data-composition}
    \begin{tblr}{
        width=\textwidth,
        colspec={Q[l,m,wd=0.13\textwidth]Q[l,m,wd=0.06\textwidth]X[l,m]Q[c,m,wd=0.05\textwidth]Q[c,m,wd=0.06\textwidth]Q[c,m,wd=0.07\textwidth]Q[c,m,wd=0.07\textwidth]},
        cells={font=\scriptsize},
        row{1}={font=\scriptsize\bfseries},
        colsep=4pt,
        rowsep=1.5pt,
        column{1}={leftsep=0pt},
        column{Z}={rightsep=0pt},
    }
        \toprule
        Data type & Source & Datasets & Hours & Episodes & Weight & Action \\
        \midrule
        \SetCell[r=2]{l,m} {Real robot\\ trajectories} & Public & AgiBot World Alpha~\cite{agibot2025}, AgiBot World Beta~\cite{bu2025}, AgiBotWorld-2026~\cite{agibotworld2026}, BC-Z~\cite{jang2022}, BridgeDataV2~\cite{walke2024}, DROID~\cite{khazatsky2024}, Galaxea~\cite{jiang2025}, RDT-1B~\cite{liu2025a}, RH20T~\cite{fang2023}, RoboChallenge~\cite{robochallenge2025}, RoboCOIN~\cite{wu2025}, RoboMINDV1/V2~\cite{wu2025a,hou2025}, RobotSet~\cite{bharadhwaj2023}, RT-1~\cite{brohan2022} & 6.0K & 336.2K & \SetCell[r=2]{c,m} \SI{30}{\percent} & \SetCell[r=2]{c,m} \cmark \\
        & In-house & Proprietary & 5.0K & 105.6K & & \\
        \midrule
        \SetCell[r=2]{l,m} Simulated robot trajectories & Public & InternData-A1~\cite{tian2025}, NVIDIA Kitchen Demos~\cite{nvidiakitchendemos2025} & 2.1K & 207K & \SetCell[r=2]{c,m} \SI{30}{\percent} & \SetCell[r=2]{c,m} \cmark \\
        & In-house & Proprietary & 8.5K & 3.6M & & \\
        \midrule
        UMI human demonstrations & In-house & Proprietary & 5.0K & 990.9K & \SI{20}{\percent} & \cmark \\
        \midrule
        \SetCell[r=2]{l,m} Egocentric human videos & Public & Ego4D~\cite{grauman2022}, EgoDex~\cite{hoque2026}, EgoSuite-Open100K~\cite{egosuiteopen100k2026}, EgoVerse~\cite{punamiya2026}, EPIC-KITCHENS~\cite{damen2022}, Xperience~\cite{ropedia2026} & 6.7K & 351.5K & \SetCell[r=2]{c,m} \SI{20}{\percent} & \SetCell[r=2]{c,m} \xmark \\
        & In-house & Proprietary & 3.5K & 1.9M & & \\
        \midrule
        Total & & & 36.8K & 7.5M & \SI{100}{\percent} & \\
        \bottomrule
    \end{tblr}
\end{table}

\subsubsection{Real Robot Trajectories}
\label{sec:real-robot-traj}
Real-world robot trajectories provide the most faithful visual observations of robots interacting with the physical world. To improve data scale, diversity, and cross-embodiment generalization, publicly available real-robot datasets are incorporated: DROID~\cite{khazatsky2024}, AgiBot World Alpha~\cite{agibot2025}, AgiBot World Beta~\cite{bu2025}, AgiBotWorld-2026~\cite{agibotworld2026}, RoboChallenge~\cite{robochallenge2025}, RoboCOIN~\cite{wu2025}, RobotSet~\cite{bharadhwaj2023}, Galaxea~\cite{jiang2025}, RoboMINDV1/V2~\cite{wu2025a,hou2025}, RDT-1B~\cite{liu2025a}, BridgeDataV2~\cite{walke2024}, RH20T~\cite{fang2023}, RT-1~\cite{brohan2022}, and BC-Z~\cite{jang2022}. Together they cover single-arm and bimanual manipulation on Franka and AgiBot platforms, among others, and amount to approximately \num{6021} hours of interaction. The resulting mixture delivers complementary supervision over robot morphologies, camera viewpoints, object categories, backgrounds, language instructions, and action distributions, which mitigates overfitting to any single embodiment or environment. The corpus is further supplemented by 5.0K hours of in-house real-robot trajectories
covering a variety of manipulation tasks and platforms. Real-robot data contribute \SI{30}{\percent} of the pretraining mixture.

\subsubsection{Simulated Robot Trajectories}
\label{sec:simulated-robot-traj}
Beyond real-robot recordings, the mixture is complemented by simulation-generated trajectories, which reach object arrangements and task layouts that are expensive to stage physically and cover long-tail configurations that teleoperation campaigns rarely encounter by chance. Synthetic supervision reaches us through two distinct channels: public simulation datasets, and demonstrations produced by our own generation pipeline SimDataEngine. Both channels are curated and converted into the unified observation-action format before training, with each set's original task semantics preserved so that synthetic and real experience can be mixed freely.

\begin{figure}[t]
    \centering
    \includegraphics[
        width=\linewidth,
        height=0.48\textheight,
        trim=10pt 18pt 10pt 43pt,
        keepaspectratio
    ]{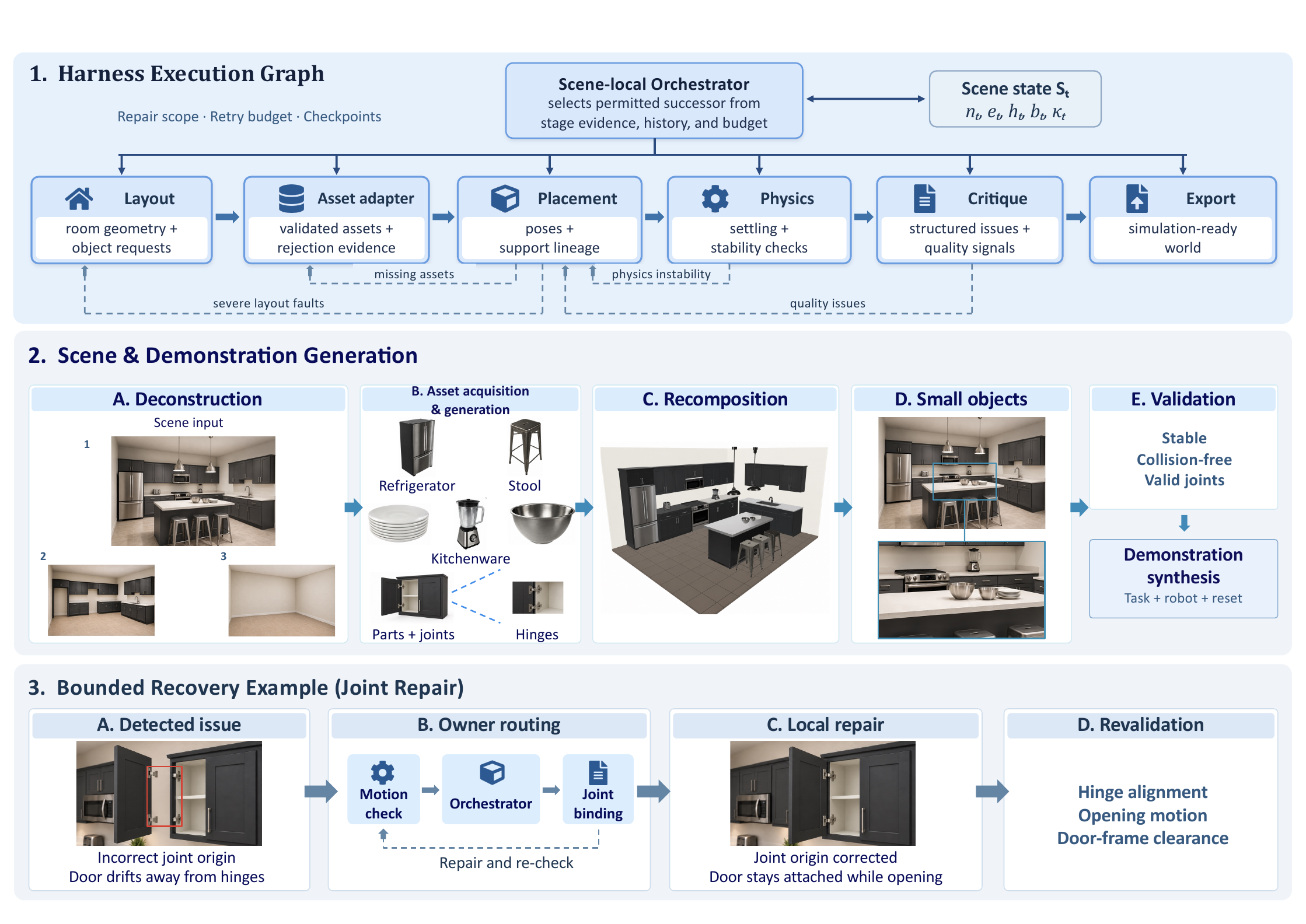}
    \caption{SimDataEngine overview. (1) The graph-native harness coordinates execution, validation, and bounded repair. (2) The illustrated image-driven route uses Unravel to reconstruct scenes using acquired or generated assets, including articulated assets generated by ISArt. PolicyForge synthesizes demonstrations from validated worlds with task, robot, and reset specifications. (3) A schematic example illustrates failure detection and owner routing, followed by joint-origin correction and motion revalidation.}
    \label{fig:sim_data_engine}
\end{figure}

\paragraph{Public simulation datasets.}
We incorporate InternData-A1~\cite{tian2025} and NVIDIA Kitchen Demos~\cite{nvidiakitchendemos2025}, which together contribute approximately \num{2145} hours. These datasets are generated by scripted or motion-planned demonstrations across a range of virtual environments. InternData-A1 covers rigid, articulated, deformable, and fluid-object manipulation, along with long-horizon tasks and multi-arm collaboration, which supplies supervision well beyond standard tabletop pick-and-place. Because these sets are produced under limited task and scene assumptions, they are not tailored to the embodiments and task families we care most about, which is what motivates the in-house channel below.

\paragraph{In-house simulation data.}
The more targeted share of synthetic supervision is produced in house, through our scalable pipeline SimDataEngine~\cite{awomosimdataengine2026} (\cref{fig:sim_data_engine}). SimDataEngine is an agentic, simulation-ready pipeline for world construction and demonstration synthesis. It supplies interactive, physically valid, and reproducible synthetic supervision for embodied-policy training. Generation follows a three-tier chain spanning asset, scene, and demonstration. First, a structure-aware asset service (ISArt) generates rigid and articulated objects whose parts and joints remain geometrically consistent. Scene generation proceeds through two complementary pathways: \emph{Unravel} reconstructs editable scenes from a single image, whereas \emph{SimForge} synthesizes environments ranging from single-room to multi-room configurations from textual descriptions; both preserve object and articulation identities. A graph-native execution harness handles construction, validation, and bounded repair, routing failures to the originating module while retaining the unaffected portion of the scene state. On the validated worlds, \emph{PolicyForge} binds the scene, a task contract (goal, interaction, and success predicates), and a robot-embodiment record, then records synchronized multi-camera RGB imagery, proprioceptive states, and end-effector actions within NVIDIA Isaac Sim. Only episodes satisfying the task-success predicate are retained and exported in LeRobot format, supporting multiple embodiments such as Franka, the Piper dual-arm platform, and AgiBot G1/G2. Scale is expanded through digital-cousin variants and sampling across the scene-task difficulty space. The data also serves as cross-simulator co-training material: co-training with Isaac Sim demonstrations on the MuJoCo-based LIBERO-Plus benchmark raises the overall success rate of a World Action Model from \SI{77.2}{\percent} to \SI{89.4}{\percent} (success on the goal and spatial task suites improves by \num{31.7} and \num{6.3} percentage points, respectively), substantiating the utility of simulation data for cross-simulator policy training. The pretraining mixture uses approximately 8.5K hours (3.6 million episodes) of SimDataEngine demonstrations.

\subsubsection{UMI Human Demonstrations}
\label{sec:umi-data}
The UMI human demonstrations are first-person human-manipulation demonstrations collected with DAS data-acquisition system. Acquisition employs the DAS-Ego head-mounted six-camera rig together with two DAS Gripper handheld grippers with fisheye cameras, deployed in real home, commercial, and industrial scenarios. Every camera stream operates at a resolution of at least $1600\times1300$ and a frame rate of $\ge \SI{30}{Hz}$; the head rig provides a horizontal field of view of $270^\circ\times150^\circ$ and simultaneously covers both hands, while each gripper integrates at least one fisheye camera with a field of view of $\ge 150^\circ$ and a magnetic encoder that logs gripper open-close distance at $\ge \SI{50}{Hz}$; automotive-grade IMUs record inertial information at $\SI{200}{Hz}$. Head-camera pose is tracked synchronously at $\ge \SI{30}{Hz}$, with global time-synchronization error $< \SI{1}{ms}$ and an overall frame-drop rate $< \SI{1}{\percent}$. Each \num{0.5}-\num{5} minute clip is collected through crowdsourcing under a strict prohibition on staged actions. Every episode synchronously contains six ego RGB streams, left and right finger RGB, high-precision 6D pose reconstruction for the ego and both fingers, IMU, gripper open-close distance, camera intrinsic and extrinsic calibration, and audio recordings, together with per-frame and per-segment validity flags and quality-inspection labels. Annotation follows a three-level structure (video level, task level, and subtask level), providing coarse semantic descriptions and fine-grained task/subtask segments. The pretraining mixture uses approximately \num{4963} hours of UMI recordings.

\paragraph{UMI Action Solving and Retargeting}
UMI recordings carry no robot commands, so the end-effector state and the action stream are solved from multi-camera video, 6D pose reconstructions, and raw gripper encoder readings, and are expressed in the same absolute end-effector parameterization as robot data (\cref{app:umi-action-solving,app:umi-retargeting}). The two grippers populate the two mirrored arm blocks of the unified action space, and slots the rig cannot supply are excluded by the validity mask.

\subsubsection{Egocentric Human Videos}
\label{sec:human-data}

Compared with teleoperated robot trajectories, egocentric human demonstrations offer a substantially more abundant and scalable source of real-world manipulation experience. Humans continuously interact with diverse objects across open-world environments, naturally producing dexterous manipulation behaviors that span a considerably broader range of scenes, objects, and task semantics than robot teleoperation permits. Multiple studies have established that pretraining on large-scale egocentric human video endows vision-language-action models with richer manipulation priors and improves generalization to downstream robotic tasks~\cite{kareer2025,luo2025,li2026b,luo2026,zheng2026,hu2026}. Motivated by these findings, a diverse
corpus of egocentric human manipulation data is integrated to provide our model with broad manipulation priors that complement the robot-trajectory data.

\paragraph{Public Ego datasets.}
The public egocentric corpus combines Ego4D~\cite{grauman2022}, EgoDex~\cite{hoque2026}, EgoSuite-Open100K~\cite{egosuiteopen100k2026}, EgoVerse~\cite{punamiya2026}, EPIC-KITCHENS~\cite{damen2022}, and Xperience~\cite{ropedia2026}, which together contribute approximately \num{6710} hours of first-person manipulation video. Their annotations do not provide precise, robot-executable state and action labels, and human hand motion cannot be converted into end-effector commands without committing to a specific kinematic chain. Their action and proprioception channels are therefore fully masked, and the data supervises only the video stream, contributing visual dynamics and manipulation priors through the world-modeling objective. Action supervision comes instead from robot trajectories and from the UMI recordings described above.

\begin{figure}[t]
    \includegraphics[
        width=\linewidth,
        height=0.48\textheight,
        keepaspectratio
    ]{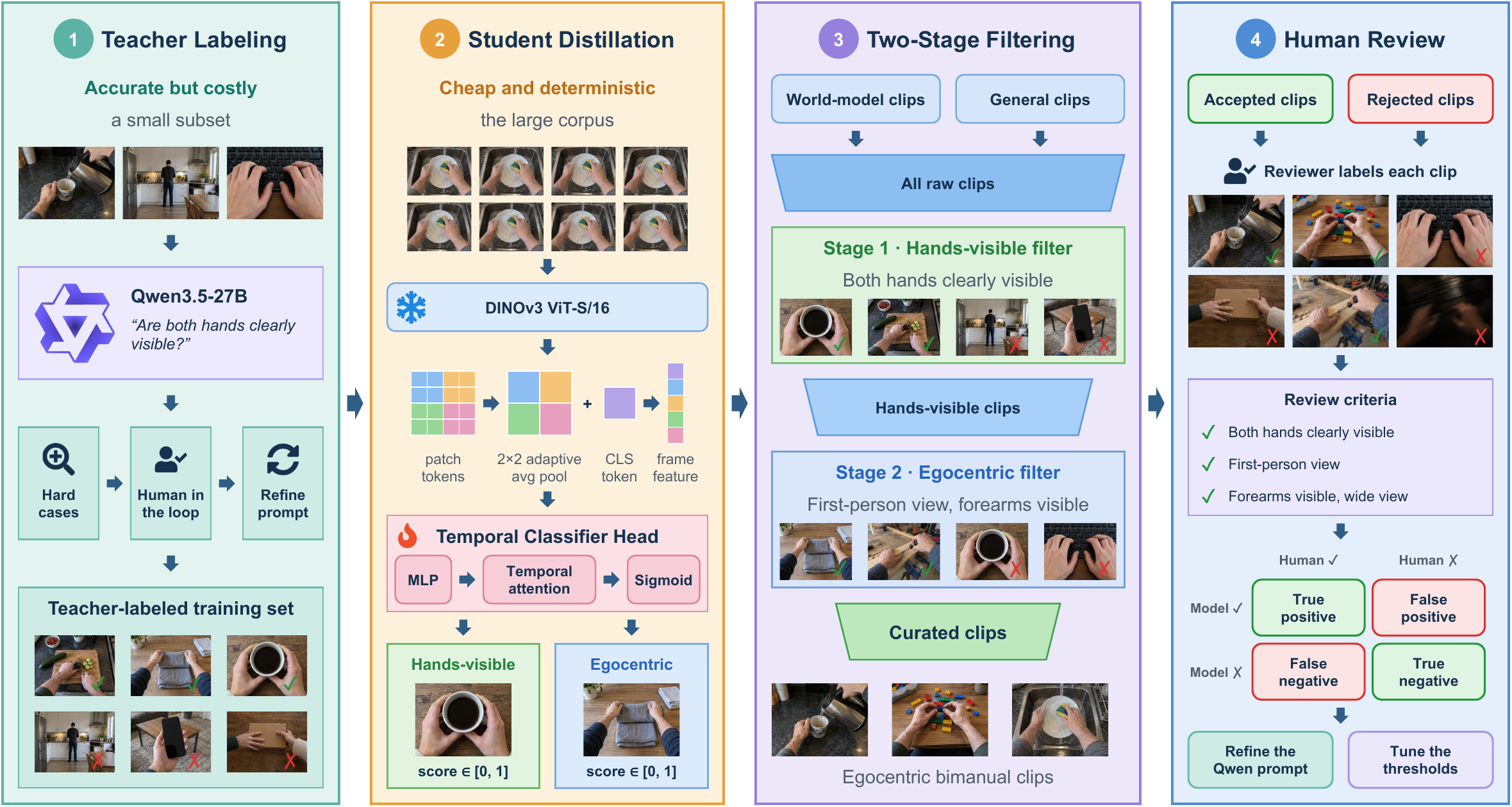}
    \caption{Egocentric clip filtering pipeline.}
    \label{fig:ego-filtering}
\end{figure}

\paragraph{In-house Ego videos.}
The in-house egocentric corpus is mined from a large pool of short first-person clips, most of which do not show a manipulating operator: many lack visible hands, show a third-person view of another person, or contain only one hand. Labeling every clip with a vision-language model is too costly at this scale, so the filter is distilled from a teacher into a lightweight student (\cref{fig:ego-filtering}). (1)~Teacher labeling: Qwen3.5-27B labels a small subset of roughly \num{6000} clips by judging whether both hands of the same operator are clearly visible; hard cases are reviewed by humans and used to refine the teacher prompt, and the resulting labels form the student's training set. (2)~Student distillation: each clip is represented by \num{8} sampled frames, encoded by a frozen DINOv3 ViT-S/16 backbone into a CLS token and $2\times2$ adaptively pooled patch features per frame; a temporal classifier head (MLP, temporal attention, and sigmoid) aggregates the frame features into a clip-level score in $[0, 1]$. Two heads are trained, one for hand visibility and one for the egocentric view. (3)~Two-stage filtering: the hands-visible head first screens all raw clips, and the egocentric head then keeps only first-person clips in which both forearms are visible within a wide field of view; both stages use a score threshold of \num{0.7}. (4)~Human review: reviewers inspect sampled accepted and rejected clips against the same criteria, and the resulting confusion counts are used to refine the teacher prompt and tune the thresholds.

\subsection{Data Processing}
\label{sec:data-processing}

\subsubsection{Unified Action Space}
\label{sec:unified-format}

All real and simulated datasets are converted into a unified observation-action format that
preserves their original task semantics, enabling scalable training over heterogeneous robot experience.

\paragraph{Unified action space.}
Different datasets adopt incompatible action conventions: some provide absolute end-effector poses in
Cartesian space~\cite{xie2026}, others delta end-effector commands, and yet others absolute or relative
joint-space control signals. A single benchmark may pass actions through directly (for instance, RoboTwin2.0
in either a 14-D joint space or a 20-D bimanual end-effector space, and LIBERO in a 10-D end-effector
space), but training one model across embodiments requires a unified action head over bodies whose native
layouts differ in both dimensionality and semantics. A unified action space
$\mathbf{u}\in\mathbb{R}^{80}$ with fixed slot semantics is therefore defined:
\begin{itemize}
    \item Two mirrored 29-D arm blocks, each comprising joint angles (7), end-effector position (3), a 6D
        rotation (6), the gripper state (1), and 12 reserved slots. The end-effector rotation adopts a fixed
        row-ordered 6D representation $[R_{00}, R_{10}, R_{20}, R_{01}, R_{11}, R_{21}]$, and the gripper is
        encoded as $0=\text{open}$, $1=\text{closed}$. The end-effector frame is expressed in the robot
        coordinate system ($X$: forward, $Y$: left, $Z$: up).
    \item Three 6-D mobile/manipulator blocks: Base, Torso, and Head.
    \item Four additional reserved slots for embodiment-specific channels.
\end{itemize}
This yields $2\times29 + 3\times6 + 4 = 80$ dimensions. Because slot semantics are fixed, structural
components shared across embodiments map to identical coordinates. Each dataset declares an index map $\pi$
from its native dimensions into these slots, with normalization applied before scattering and inverted after gathering, and incoming proprioception traverses the same map forward. The validity mask $\mathbf{m}$ marks exactly the mapped slots, so unmapped coordinates receive no gradient during training and remain on their analytic noise path at inference.

\paragraph{Action normalization.}
All action dimensions are normalized per dataset using quantile statistics. For each action dimension $d$ in
dataset $k$, the 1st and 99th percentiles $q^{01}_k$ and $q^{99}_k$ are computed over all trajectories and a
linear mapping is applied, with the result clipped to $[-1, 1]$. This per-dataset quantile normalization removes scale differences across
embodiments and action spaces while preserving the relative motion structure within each source.

\subsubsection{Embodied Prompt}
\label{sec:prompt-conditioning}

The textual component of each training example comprises three parts: embodiment identification, language instruction, and camera-view representation. Diversity across these components is preserved to enhance generalization. The three parts are illustrated by the following example:
\begin{quote}
\small
Embodiment identification: AgiBot G1, dual-arm, fixed base.\\
Language instructions: A multi-view video shows a robot performing the task: Pick up items in the
supermarket. The robot is positioned in front of the fruit stand in the supermarket environment.\\
Camera view representation: The video is split into 3 views: the top view shows the primary external
camera (head\_camera); the bottom-left view shows the robot's wrist camera (hand\_left\_camera); the
bottom-right view shows the robot's wrist camera (hand\_right\_camera).
\end{quote}

\paragraph{Embodiment identification.}
The embodied prompt informs the model of the current control convention. Each training
example is prepended with a robot-specific prompt that specifies the platform, arm configuration, and control
convention in effect.

\paragraph{Language instructions.}
Language instructions come from a combination of original dataset annotations and model-generated captions provided alongside the data. All instructions pass through a quality-filtering and consistency-checking pipeline: trajectories whose language annotations are inconsistent with the observed motion are discarded, ensuring reliable language-action alignment across diverse sources.

\paragraph{Camera view representation.}
Many robot datasets provide observations from multiple camera viewpoints simultaneously, for example a
head-mounted ego-centric camera together with one or two wrist-mounted cameras. To make view provenance
explicit to the model, a view-representation scheme is incorporated into the prompt. This enables the
backbone to form view-aware representations and lets the model attend selectively to each viewpoint
when generating actions, without requiring any architectural modification.

\begin{figure}[tp]
    \centering
    \includegraphics[
        width=\linewidth,
        height=0.48\textheight,
        keepaspectratio
    ]{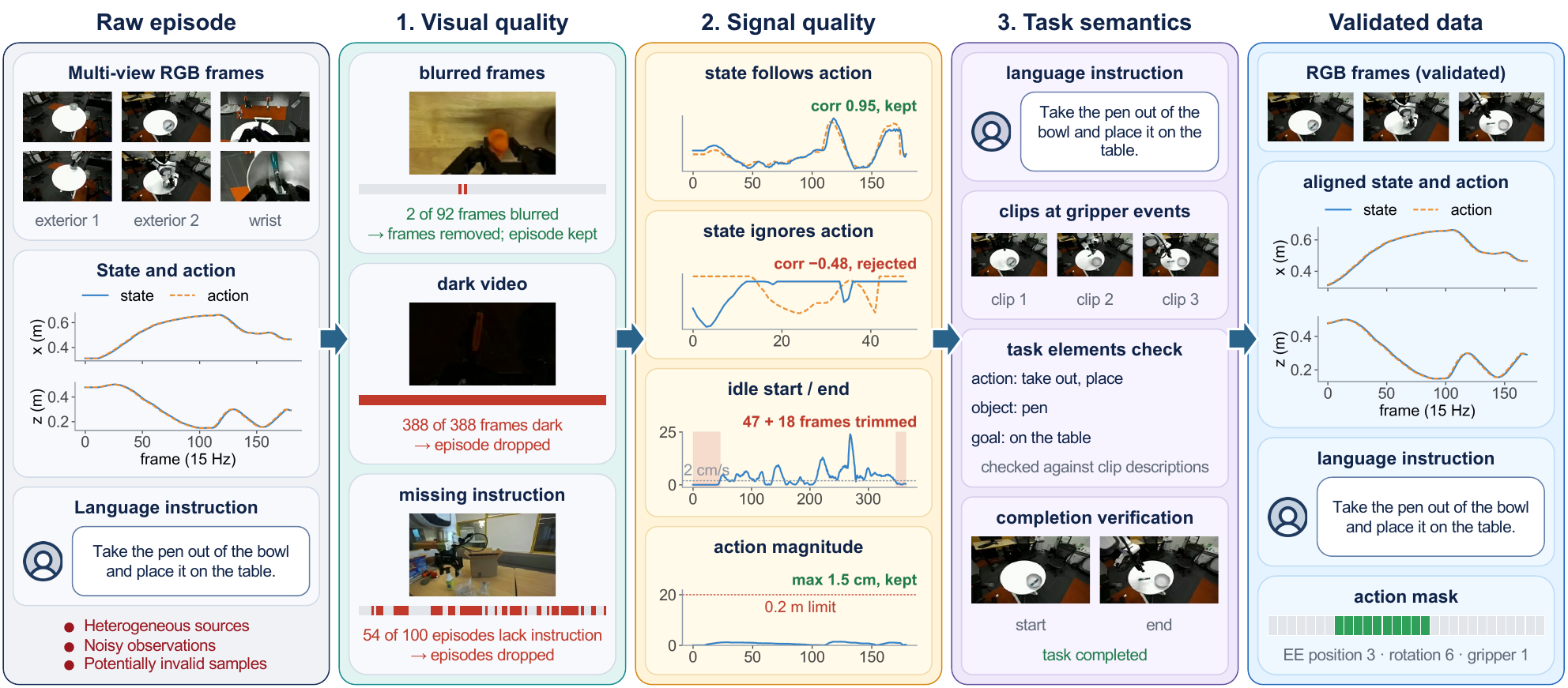}
    \caption{Real robot data cleaning pipeline.}
    \label{fig:data-cleaning}
\end{figure}

\subsubsection{Data Cleaning Pipeline}
\label{sec:data-cleaning}

Data cleaning follows three stages, illustrated on real-robot data in \cref{fig:data-cleaning}. Visual screening also applies to the other sources, signal validation applies to real-robot, simulated, and UMI data, and language review is performed on surviving samples. The pipeline draws on Qwen-RobotManip~\cite{yuan2026a} and incorporates checks for failure modes observed in our collection. Specifically, our data cleaning pipeline reduces 60K hours of raw data to 36.8K hours of validated training data.

\paragraph{Stage 1: Visual screening.}
All sources are checked for visual quality. Frames are removed if they are missing, corrupted, or undecodable; frozen, repeated, or abruptly discontinuous; uniformly black, white, or single-coloured; over- or under-exposed or affected by exposure flicker; or blurred. For egocentric recordings, intervals in which neither hand is visible are also removed. This stage alone drops \SI{18}{\percent} of raw hours, primarily from egocentric video with poor lighting or motion blur.

\paragraph{Stage 2: Signal validation.}
Real-robot, simulated, and UMI sources carry state and action streams in addition to video, and these are validated through a chain of physical-coherence checks. The checks are applied in fixed order, and each step receives only the data that survived the previous one. Motion thresholds are calibrated per embodiment rather than globally, since a single numeric cutoff does not transfer across robots with different link lengths and control rates.
\begin{enumerate}
    \item \textbf{Tracking validity.} An episode is rejected when the logged end-effector state does not follow the action stream, or when video and signal streams are misaligned.
    \item \textbf{Edge inactivity.} Leading and trailing stretches in which the state barely moves are trimmed. Pauses inside an episode are left alone, because excising them would concatenate frames that were never adjacent in time. Discontinuities such as jerk and spike outliers are caught separately with robust median-MAD screening.
    \item \textbf{Motion corroboration.} Reported state motion is checked against the imagery. A frame that
        reports movement while every camera view is visually still is sensor jitter and is trimmed; conversely,
        an end effector that visibly moves under a frozen camera indicates a capture fault, and the episode is removed.
    \item \textbf{Episode rejection.} An episode that surrenders most of its frames to the stages above, or whose video is frozen for most of its duration, is discarded.
    \item \textbf{Action magnitude.} In robot data, startup and reset routines near episode boundaries emit sustained large
        actions, such as rapid arm retraction, that stay temporally smooth and state-consistent and so escape
        the earlier checks. Because such excursions skew the quantile statistics used for normalization, samples
        with excessive single-step end-effector translation or rotation are dropped from every source with end-effector actions.
\end{enumerate}
\cref{app:signal-thresholds} lists the thresholds of each check. Signal validation removes another \SI{11}{\percent} of the remaining hours, with the largest losses from simulation episodes that violate physics constraints and from real-robot trajectories with tracker dropout.

\paragraph{Stage 3: Language and semantic review.}
After the visual and signal stages, every surviving episode undergoes a final language check. Each instruction is
screened for emptiness, malformation, and a missing action, object, or goal. Surviving instructions are then
checked against the video: gripper open and close events split the episode into action-centred clips, a
vision-language model describes each clip, and the clip descriptions together with sparsely sampled global
frames and the original instruction decide whether the observed behaviour matches the instruction and whether
the task completes. Sampled episodes from every robot dataset-embodiment pair are finally replayed and compared with the recorded multi-camera video, confirming that conventions such as
gripper polarity and coordinate frames have been mapped correctly. Semantic review drops \SI{12}{\percent} of the remaining data, chiefly egocentric video where the narrated goal does not match the observed motion.

The cumulative effect is a \num{1}${\times}$ concentration of data quality.  Retained episodes have clean visuals, physically consistent signals, and semantically verified language---three properties that are jointly necessary for cross-embodiment pretraining.  The 23.3K hours of rejected data are not discarded outright; they are logged with rejection tags (blur, tracking loss, semantic mismatch, \emph{etc.}) and fed back into the collection pipeline to guide targeted re-collection.

\subsection{Data Organization with Atomic Skills}
\label{sec:capability-monitoring}

We organize training data around \emph{atomic skills} (A1--A16) rather than end-to-end tasks.
This enables compositional generalization, makes coverage gaps directly measurable, and supports
cross-embodiment transfer: the same ``open a drawer'' atom can be collected on a single-arm gripper,
a bimanual platform, or a dexterous hand and still carry a consistent label. Table~\ref{tab:atomic} lists the sixteen families consolidated from prior kitchen, laboratory, office, home, and mobile-manipulation taxonomies.

\subsubsection{Design Principles.}
The sixteen families are chosen by four criteria that together ensure coverage, measurability, and reuse.

\emph{Perceptual diversity.}  Each family exercises a distinct visual modality.  A1--A3 (Pick \& Place, Door, Lid) require object--container spatial reasoning; A4--A7 (Insertion, Button, Lever, Knob) demand fine-grained contact detection; A8--A10 (Slide Rack, Pour, Wipe) involve fluid or deformable dynamics; A11--A12 (Fold, Screw) test dexterous hand--object interaction; A13--A14 (Stir, Shake) capture repetitive oscillatory motion; and A15--A16 (Regrasp, Navigation) span in-hand manipulation and whole-body motion.  This spread prevents the validation set from collapsing into a single visual regime.

\emph{Action granularity.}  Families are aligned with the finest unit of control that still admits a binary success criterion.  ``Open a drawer'' is an atom because it has a clear terminal condition (door angle $> \SI{45}{\degree}$), whereas ``prepare breakfast'' is a composite.  Conversely, ``grasp'' and ``transport'' are merged into A1 because separating them would create intermediate states with no natural success predicate.  The granularity is therefore task-dependent: contact-rich actions (A4, A9, A12) are kept narrow, while whole-arm motions (A1, A16) are allowed broader scope.

\emph{Closed-loop success criterion.}  Every family has an unambiguous physical terminal condition (object fully inserted, button depressed, container emptied, target pose reached).  This makes the validation MAE a direct supervisory signal rather than a proxy: when MAE drops, the model is genuinely better at predicting the action that achieves the terminal state.  Families for which no closed-loop criterion exists (e.g., ``polish'' without a surface-reflectance sensor) were excluded.

\emph{Composability.}  Families are the smallest units from which long-horizon tasks compose; L2 composites and L3 workflows are sequences of these atoms rather than new primitives.  A ``pick-and-place then open drawer'' task is simply A1 followed by A2, each validated independently.  The result is a closed set---every task in the training corpus decomposes into a subset of A1--A16.  This closure property is what makes the taxonomy useful for both coverage auditing and compositional generalization.

\begin{table}[htp]
	\centering

	\footnotesize
	\setlength{\tabcolsep}{3pt}
	\renewcommand{\arraystretch}{1.15}
	\captionsetup{justification=justified,singlelinecheck=true}
	\caption{Pretraining atomic skill families.}
	\label{tab:atomic}
	\begin{tabular}{cll}
		\toprule
		ID  & Family            & Definition                                           \\
		\midrule
		A1  & Pick \& Place     & Grasp, transport, and release an object              \\
		A2  & Open/Close Door   & Rotate or pull an articulated door to a target angle \\
		A3  & Lid               & Cap a vessel or close an appliance head              \\
		A4  & Insertion         & Align and insert into a target opening               \\
		A5  & Press Button      & Make accurate contact and trigger a control          \\
		A6  & Turn Lever        & Flip or actuate a lever-shaped control               \\
		A7  & Twist Knob        & Rotate a knob to set a parameter                     \\
		A8  & Slide Rack        & Push in or pull out a rack or tray                   \\
		A9  & Pour              & Reorient a container to transfer contents            \\
		A10 & Wipe/Clean        & Clean a surface with repeated strokes                \\
		A11 & Fold              & Fold and shape deformable objects                    \\
		A12 & Screw/Fasten      & Rotate a threaded part to fasten or assemble         \\
		A13 & Stir              & Stir continuously inside a container                 \\
		A14 & Shake             & Move an object back and forth                        \\
		A15 & Regrasp/In-hand   & Re-orient an object without setting it down          \\
		A16 & Mobile Navigation & Navigate to a target pose in a cluttered space       \\
		\bottomrule
	\end{tabular}
\end{table}

\subsubsection{Atomic Skill Annotation}
\label{sec:capability-annotation}

Every validated episode is annotated with an atomic skill label and, where applicable, a compositional decomposition.  This annotation happens \emph{after} cleaning so that labels are applied only to physically valid trajectories.

\paragraph{Atomic Labeling.}
Each episode is assigned a single primary family from A1--A16 by a two-stage labeller.  First, a lightweight rule-based classifier maps the natural-language instruction to a family using verb--object patterns (e.g., ``put X in Y'' $\rightarrow$ A1, ``open the drawer'' $\rightarrow$ A2, ``stir the soup'' $\rightarrow$ A13).  Second, a small human review panel corrects edge cases---especially instructions that use generic verbs (``manipulate the knob'' could be A6 Turn Lever or A7 Twist Knob).  The inter-reviewer agreement on a \num{1000}-episode audit is $\kappa = \num{0.91}$, so the rule-based label is accepted without review for the remaining corpus.

In addition to the primary family, every episode receives cross-cutting annotations that are used for stratified validation:
\begin{itemize}
    \item \textbf{Scene:} kitchen, laboratory, office, or home.
    \item \textbf{Operating mode:} single-arm, bimanual, or mobile.
    \item \textbf{Object property:} rigid, articulated, deformable, or liquid.
\end{itemize}
These tags ensure that the validation set is stratified across dimensions that are orthogonal to the family label, preventing the model from overfitting to scene-specific cues.

\paragraph{Compositional Decomposition.}
Long-horizon episodes are decomposed into atomic segments at gripper events (open/close transitions) and at language conjunctions (``and'', ``then'').  A ``pick-and-place then open drawer'' episode is split into an A1 segment followed by an A2 segment, each inheriting the same scene and object-property tags but with distinct operating-mode annotations.  The decomposition is stored as a directed acyclic graph in which nodes are atomic segments and edges encode temporal order.  This graph is used for two purposes: (1) curriculum learning, where the model first trains on single-atom episodes and later on two-atom and three-atom compositions; and (2) evaluation, where held-out compositions test whether the model has learned to chain atoms rather than memorise whole-task trajectories.

\paragraph{Data Organization.}
Training data is stored in a skill-indexed repository rather than a flat episode list.  The top level partitions by family (A1--A16).  This structure makes it trivial to audit coverage and to rebalance the training mixture when per-family validation MAE signals a bottleneck.  During training, each batch samples uniformly over families, then uniformly within the selected family's scene and operating mode buckets. This two-level sampling guarantees that every family receives gradient updates while preserving the natural variation of scene and mode within each family.

%% file: section/04_pretrain_atomic_ability.tex
\subsection{Atomic Skill Analysis}
\label{sec:capability-monitoring}

We evaluate sixteen \emph{atomic skill} families during pretraining. For each family we curate a held-out validation set disjoint from the training pools in scenes,
objects, and instructions. The set covers background, object, instruction, and mixed perturbations with at least \num{100} episodes per condition. Every episode is labelled with its family, cross-cutting annotations (scene, operating mode, object property), and the validity mask from the cleaning pipeline.

\begin{figure}[t]
	\centering
	\begin{subfigure}[b]{0.43\linewidth}
		\centering
		\includegraphics[width=\linewidth]{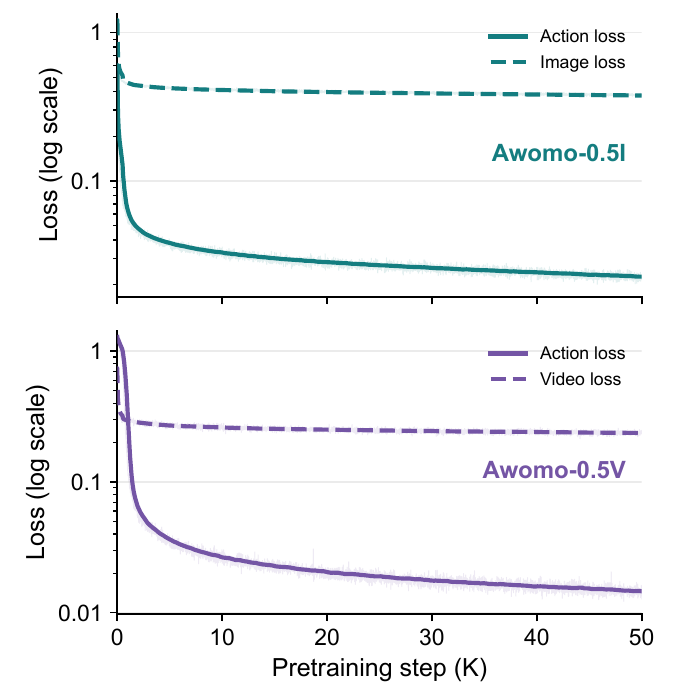}
		\caption{\textbf{Pretraining loss.}}
		\label{fig:combined-curves-loss}
	\end{subfigure}\hfill
	\begin{subfigure}[b]{0.55\linewidth}
		\centering
		\includegraphics[width=\linewidth]{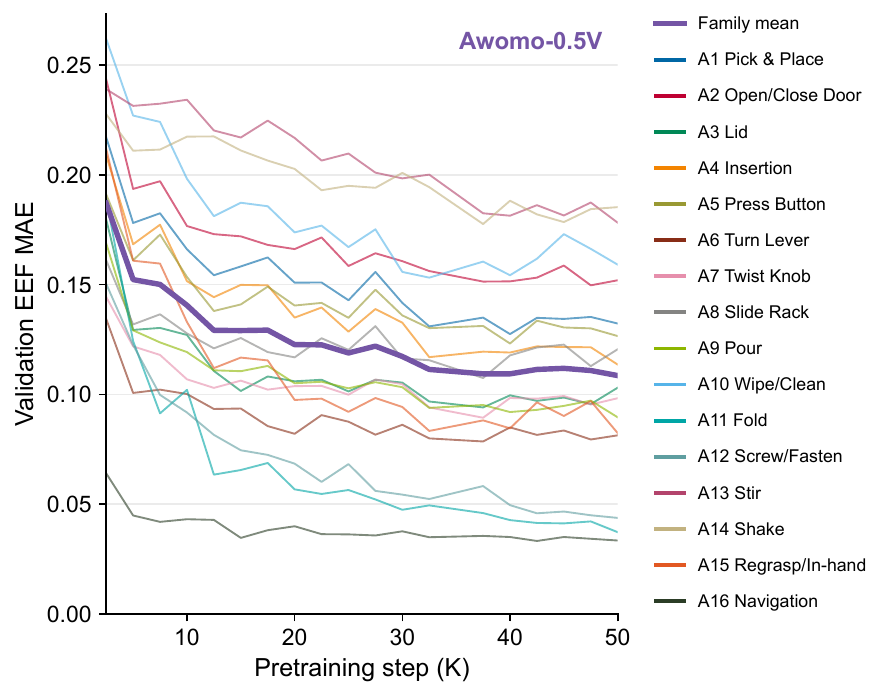}
		\caption{\textbf{Atomic skill validation EEF MAE.}}
		\label{fig:combined-curves-mae}
	\end{subfigure}
	\caption{Pretraining loss and atomic skill validation EEF MAE. (a) Training loss of \AMOImage{} (top) and \AMOVideo{} (bottom). (b) Validation EEF MAE of \AMOVideo{}.}
	\label{fig:combined-curves}
\end{figure}

\Cref{fig:combined-curves} shows the training loss of both variants and the per-family validation EEF MAE of \AMOVideo{}.
In \cref{fig:combined-curves-loss}, \AMOImage{} reports image and action loss, and \AMOVideo{} reports video and action loss; raw traces are thin semi-transparent lines, and the \num{500}-step simple moving average is drawn as thick lines, solid for action loss and dashed for image or video loss. \Cref{fig:combined-curves-mae} draws the family mean as a thick solid line.

\paragraph{Per-family MAE.} The per-family validation MAE at training step $s$ is
\begin{equation}
	\mathrm{MAE}_c(s) \;=\; \frac{1}{|\mathcal{E}_c|\, H\, |\mathcal{M}_c|}
	\sum_{e \in \mathcal{E}_c}\; \sum_{h = 1}^{H}\; \sum_{i \in \mathcal{M}_c}
	\big|\hat a^{(e,h,s)}_i - a^{(e,h)}_i\big|,
	\label{eq:capability-mae}
\end{equation}
where $\mathcal{E}_c$ is the validation set, $H$ the action horizon, and $\mathcal{M}_c$ the mapped end-effector slots (position, 6D rotation, and gripper) for family $c$. Unmapped slots are excluded by the validity mask.

The MAE panel reveals a clear spread across families, but it is not ordered by data volume alone.
At step \num{50000} the values fall into three bands.

Low-error families (below \num{0.05}): A16 Navigation (\num{0.034}), A11 Fold
(\num{0.037}), and A12 Screw/Fasten (\num{0.044}).  All three have a narrow motion manifold:
navigation follows largely planar paths, folding is dominated by a small set of crease lines, and
screw fastening is close to a single-axis rotation.  Their low error therefore reflects constrained
kinematics as much as corpus size.

Mid-range families (\num{0.08}--\num{0.14}): A6 Turn Lever (\num{0.081}), A15
Regrasp/In-hand (\num{0.082}), A9 Pour (\num{0.090}), A7 Twist Knob (\num{0.098}), A3 Lid
(\num{0.103}), A4 Insertion (\num{0.114}), A8 Slide Rack (\num{0.121}), A5 Press Button
(\num{0.127}), and A1 Pick \& Place (\num{0.132}).  Notably, A1 and A5 are among the most frequent
families in the corpus yet sit in the middle of the range rather than at the bottom.  Their error is
driven by distribution breadth rather than scarcity: A1 spans essentially every object, container,
and scene in the corpus, so its average error aggregates over a far wider support than A16.  The
same argument applies to A4 and A8, whose intra-family variability (insertion clearances, rack
friction) is large.

High-error families (above \num{0.15}): A2 Open/Close Door (\num{0.152}), A10 Wipe/Clean
(\num{0.159}), A13 Stir (\num{0.178}), and A14 Shake (\num{0.185}).  A13 and A14 are the two most
data-scarce families.  A2 and
A10 have adequate volume but large embodiment-dependent variation: door articulation differs across
revolute and prismatic joints, and wiping contact patterns depend on surface texture.

Finally, the MAE trajectories correlate with closed-loop success in a non-uniform way.  On
RoboCasa365, where open-loop MAE is computed on the benchmark's own task groups rather than on the
sixteen-family validation sets above, the relationship between open-loop MAE and closed-loop success
is roughly log-linear (Figure~\ref{fig:robocasa365-error-sr}), but the slope differs by task group: contact-rich groups show a steeper slope
than kinematic ones, because small action errors at contact onset compound into large trajectory
deviations.  This group-dependent sensitivity is why per-family MAE is a more useful diagnostic than
a single aggregate metric.

%% file: section/04_pretraining_adaptation.tex
\subsection{Effect of Pretraining}
\label{sec:pretraining-adaptation}

\begin{figure}[!tp]
  \centering
  \includegraphics[width=\textwidth]{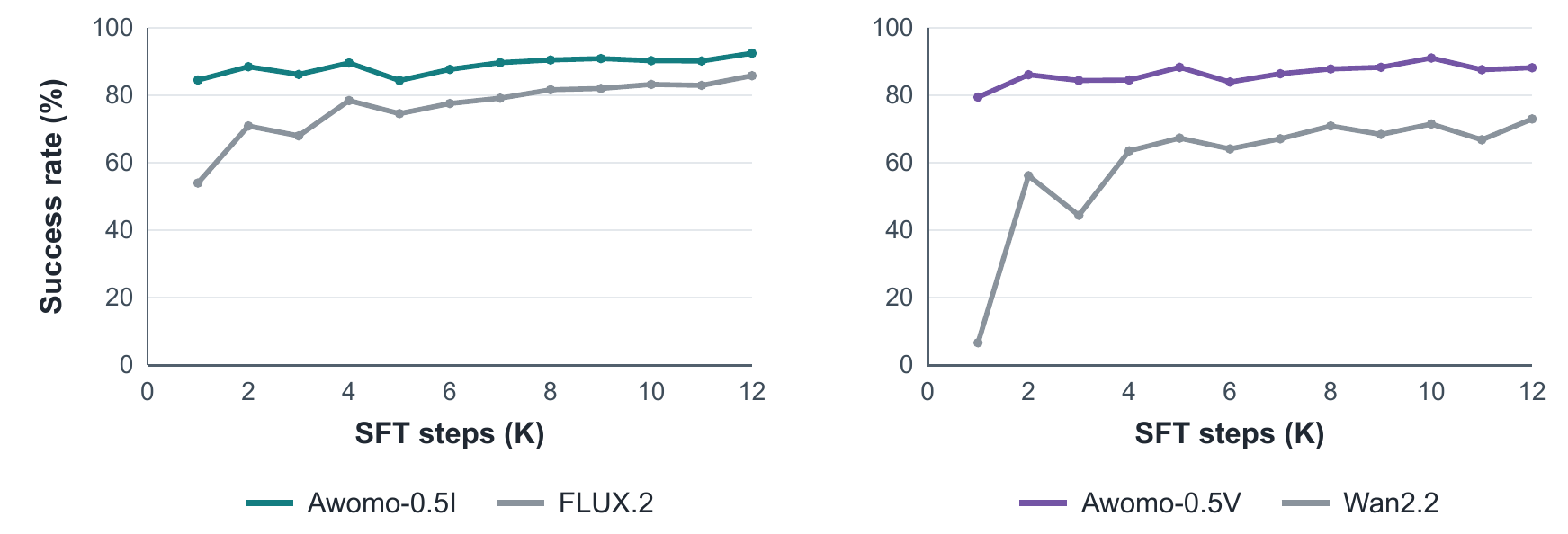}
  \caption{Effect of embodied pre-training on LIBERO-Plus.}
  \label{fig:downstream-adaptation}
\end{figure}

\cref{fig:downstream-adaptation} compares the available LIBERO-Plus (\cref{sec:libero-plus-results}) fine-tuning trajectories on a 10\% evaluation subset. For \AMOVideo{}, the run initialized from our pretrained checkpoint reaches 86.2\% success after 2,000 optimizer steps, compared with 56.2\% for the Wan2.2-initialized run, which normalizes the action loss over the ten valid LIBERO-Plus action dimensions and weights it twice the visual loss. At 12,000 steps, the respective success rates are 88.3\% and 73.0\%. Within the displayed 12,000 steps, the highest observed subset success rates are 91.1\% for the pretrained run at 10,000 steps and 73.0\% for the Wan2.2 run at 12,000 steps. The pretrained run therefore adapts faster and achieves higher success within these observed trajectories. For \AMOImage{}, the two runs share code, downstream data, optimization recipe, and evaluation subset, and differ only in initialization: our pretrained checkpoint or the original FLUX.2-klein-base-4B weights. After 1,000 optimizer steps, the pretrained run reaches 84.6\% success, compared with 54.0\% for the FLUX.2-initialized run. At 12,000 steps, the last evaluated step of the FLUX.2 run, the respective success rates are 92.5\% and 85.9\%. Both panels display up to 12,000 optimizer steps. Because initialization is the only changed variable, this gap measures the effect of pretraining on \AMOImage{} adaptation within the evaluated budget. The \AMOVideo{} runs differ in training configuration; their gap is descriptive and does not isolate the causal effect of pretraining.

%% file: section/04_human_pretraining_ablation.tex
\subsection{Human Data Ablations}
\label{sec:human-pretraining-ablation}

We study transfer from human data with an early version of \AMOVideo{} on
RoboTwin 2.0, using joint visual prediction and action generation. Two separate
experiments examine the benefit of an additional
UMI pretraining stage and the effect of replacing part of the UMI corpus with
egocentric video. Each comparison holds its downstream fine-tuning settings
fixed.

\paragraph{UMI pretraining before robot fine-tuning.}
Both conditions use the same initialization and joint visual-action training
objective. The baseline is fine-tuned directly on robot demonstrations;
the other condition first receives
24,065 updates on UMI recordings. Both then receive five epochs of fine-tuning
on the same 2,500 RoboTwin clean demonstrations, with the same optimizer,
learning-rate schedule, and global batch size. We evaluate the final
fine-tuning checkpoint on 50 tasks with ten episodes per task. UMI pretraining
increases clean success from 5.6\% to 15.0\%, an improvement of 9.4
percentage points (\cref{tab:human-pretraining-ablation-umi}).

\paragraph{Replacing UMI recordings with egocentric video.}
At a fixed corpus size of 1,000 hours, we compare 1,000 hours of UMI with
500 hours of UMI and 500 hours of egocentric video. The mixed condition retains
the same 500-hour UMI subset and replaces the other 500 hours. Both runs use
the same initialization, optimizer, learning-rate schedule, global batch size
of 512, and 33-frame visual windows. UMI supplies visual and action supervision,
whereas egocentric video supplies visual supervision only. Each run splits its
corpus into two frozen 500-hour pools, the shared UMI subset and either the
remaining UMI or the egocentric video, and each batch draws equally from them. We use checkpoints after 20,000
pretraining updates and apply identical five-epoch robot fine-tuning.

The mixed corpus achieves 25.2\% mean clean success, compared with 20.0\%
for UMI alone, a gain of 5.2 percentage points (\cref{tab:human-pretraining-ablation-mixture}). The gain is positive
in all three repeated evaluations. The number of episodes that succeed in
all three evaluations also increases from 65 to 95 out of 500. Thus, in this
setting, replacing half of the action-supervised UMI corpus with visual-only
egocentric experience improves downstream performance. The comparison supports
combining the two forms of human experience, while leaving their individual
contributions and the best mixture ratio to further study.

The randomized setting shows a smaller increase, from 5.3\% (26/488) for
UMI alone to 6.1\% (29/479) for the mixed corpus, approximately 0.7
percentage points. These scores come from one evaluation per model and exclude
environment initialization failures; the clean comparison provides stronger
evidence of the transfer benefit.

\input{tables/human_pretraining_ablation}

%% file: tables/human_pretraining_ablation.tex
\begin{table}[!tp]
  \centering
  \small
  \caption{RoboTwin 2.0 clean success rate (\%) of early \AMOVideo{}. Each checkpoint is evaluated three times.}
  \label{tab:human-pretraining-ablation}
  \begin{subtable}[t]{0.38\linewidth}
    \centering
    \caption{UMI pretraining}
    \label{tab:human-pretraining-ablation-umi}
    \begin{tabular}{cc}
      \toprule
      \textbf{UMI pretraining} & \textbf{Success rate} \\
      \midrule
      \xmark & 5.6 \\
      \cmark & \textbf{15.0} \\
      \midrule
      $\Delta$ & +9.4 \\
      \bottomrule
    \end{tabular}
  \end{subtable}
  \begin{subtable}[t]{0.45\linewidth}
    \centering
    \caption{Data mixture}
    \label{tab:human-pretraining-ablation-mixture}
    \begin{tabular}{ccc}
      \toprule
      \textbf{UMI (h)} & \textbf{Ego (h)} & \textbf{Success rate} \\
      \midrule
      1,000 & 0   & 20.0 \\
      500   & 500 & \textbf{25.2} \\
      \midrule
      \multicolumn{2}{c}{$\Delta$} & +5.2 \\
      \bottomrule
    \end{tabular}
  \end{subtable}
\end{table}

%% file: post_training.tex
\input{figures/benchmark_radar_five}

\section{Simulation Post-Training}
\label{sec:downstream-finetuning}

We study post-training of \AMOImage{} and \AMOVideo{} on five simulation benchmarks, training a separate policy for each benchmark and evaluating it under the corresponding protocol. We report benchmark performance alongside comparisons with representative VLA and WAM models, then examine action-space choices. Training settings, evaluation episode counts, and inference configurations are listed in \cref{app:sim-training}.

\input{tables/robodojo}

\subsection{Simulation Results}
\label{sec:benchmark-adaptation}
\label{sec:sim-benchmark-comparison}

RoboDojo, RoboCasa365, LIBERO-Plus, MolmoSpaces, and RoboTwin 2.0 probe diverse task requirements, compositional kitchen tasks, robustness to controlled perturbations, object-interaction skills, and bimanual manipulation, respectively. \Cref{fig:benchmark-radar-five} summarizes the results across the five simulation benchmarks and the real-world benchmark, using the clean-to-random protocol for the RoboTwin axis. Each benchmark's setting, results, and comparison table follow below.

\subsubsection{RoboDojo}
\label{sec:robodojo-results}

RoboDojo~\citep{chen2026robodojo} evaluates manipulation capabilities in simulation and the real world. Here we report the simulation benchmark, which covers generalization, precision, long-horizon execution, memory, and open-vocabulary instruction following.

Evaluation reports both
task-progress score and complete-task success rate. For generalization, each
metric is averaged across standard and randomized conditions. The overall
score and success rate are then computed by averaging their respective values
across the five capability dimensions. The reference protocol and episode
counts per seed are summarized in \cref{tab:robodojo-episodes} in the
appendix.

\AMOImage{} obtains an overall score of 35.3 and a success rate of 29.6\% (\cref{tab:robodojo}). Standard and randomized generalization yield 37.70 / 30.89\% and 22.92 / 16.78\%, respectively, where each pair denotes score / success rate. The remaining dimensions are precision at 39.7 / 33.5\%, long-horizon execution at 40.4 / 26.8\%, memory at 42.3 / 41.2\%, and open-vocabulary instruction following at 24.1 / 22.9\%. Memory has the highest completion rate, while the success-rate drop under randomized generalization identifies robustness as a remaining challenge. The gap between long-horizon score and complete-task success also indicates that partial task progress does not consistently lead to final completion.

\subsubsection{RoboCasa365}
\label{sec:robocasa-results}

RoboCasa365~\citep{nasiriany2026robocasa365} provides 365 kitchen tasks across 2,500 environments. Its multi-task learning benchmark evaluates 50 target tasks comprising 18 Atomic-Seen, 16 Composite-Seen, and 16 Composite-Unseen tasks. The unseen composite split tests whether a policy can execute task compositions excluded from its downstream training data.

Evaluation uses RoboCasa version 1.0.1
and runs 30 trials for each of the 50 target tasks, yielding 1,500 episodes:
540 Atomic-Seen, 480 Composite-Seen, and 480 Composite-Unseen. Each split
success rate is the fraction of successful evaluation episodes in that split.
Overall success is the total number of successful episodes divided by 1,500,
equivalent to weighting the three split success rates in an 18:16:16 ratio.

As shown in \cref{tab:robocasa365}, \AMOImage{} achieves 64.4\% overall success (966/1,500), with 86.5\% on Atomic-Seen, 58.8\% on Composite-Seen, and 45.2\% on Composite-Unseen. \AMOVideo{} reaches 62.5\% (938/1,500), with respective split success rates of 85.0\%, 60.4\%, and 39.4\%. Both models exceed Xiaomi-Robotics-1's reported overall success rate of 57.4\% by 7.0 and 5.1 percentage points, respectively. \AMOImage{} performs better on unseen compositions, while \AMOVideo{} is stronger on seen compositions. Both retain substantial success on unseen task compositions, demonstrating generalization beyond the downstream training tasks.

\input{tables/robocasa365}

\subsubsection{LIBERO-Plus}
\label{sec:libero-plus-results}

LIBERO-Plus~\citep{fei2025liberoplus} evaluates manipulation policies under controlled changes to camera viewpoints, robot initial states, language instructions, lighting, background textures, sensor noise, and object layouts. Its 10,030 evaluation tasks test whether a policy remains reliable when the scene and instructions differ from its training conditions.

Each
evaluation covers all 10,030 task instances, with one rollout per instance;
the category counts are listed in \cref{tab:libero-plus-episodes} in the
appendix.
The reported policies are selected from multiple SFT trials, so the table
reports selected-checkpoint performance rather than an average over training
seeds. Each category success rate is the fraction of successful rollouts in
that category. The reported category mean is the arithmetic mean of the seven
category success rates, giving equal weight to each perturbation type.
Consequently, the 95.9\% and 92.5\% category means are distinct from a pooled
success rate over all 10,030 rollouts, which weights categories by their
episode counts.

\Cref{tab:libero-plus} reports a category mean of 95.9\% for \AMOImage{} and 92.5\% for \AMOVideo{}. Both models maintain success rates above 97\% under background, sensor-noise, camera, and lighting perturbations. \AMOImage{} reaches 94.3\% on language perturbations, 91.0\% on object layouts, and 89.9\% on robot initial states. The corresponding \AMOVideo{} results are 87.9\%, 83.3\%, and 84.0\%, identifying these three categories as its main remaining challenges. The two models exceed the 92.0\% category mean reported for Qwen-RobotManip-Context, showing strong robustness across the evaluated perturbations.

\input{tables/libero_plus}

\subsubsection{MolmoSpaces}
\label{sec:molmospaces-results}

MolmoSpaces~\citep{kim2026molmospaces} provides diverse simulated environments for robot navigation and manipulation. We evaluate four manipulation task families: Open, Close, Pick, and Pick-and-Place. These families cover articulated-object interaction and object transport.

For each task family,
success rate is the number of successful episodes divided by the number of
evaluated episodes. The combined average is the arithmetic mean of the Open,
Close, Pick, and Pick-and-Place success rates, weighting the four families
equally. The \AMOVideo{} evaluation contains 1,000 Open, 915 Close,
1,000 Pick, and 1,000 Pick-and-Place instances, each evaluated once
(\cref{tab:molmospaces-episodes} in the appendix), totaling 3,915 episodes.

\Cref{tab:molmospaces} reports a combined average of 73.4\% for \AMOVideo{}, with 62.4\% on Open, 86.0\% on Close, 86.4\% on Pick, and 58.9\% on Pick-and-Place. \AMOImage{} reaches 73.0\% overall, with respective success rates of 49.3\%, 87.2\%, 84.5\%, and 71.0\%. Both models perform strongly on closing and picking, and exceed PrimeR0's reported combined average of 60.3\%\footnote{Lumos, MolmoSpaces leaderboard, \url{https://molmospaces.allen.ai/benchmark}, Jun 10, 2026.}. Their task profiles are complementary: \AMOVideo{} is 13.1 percentage points higher on opening, whereas \AMOImage{} is 12.1 points higher on Pick-and-Place.

\input{tables/molmospaces}

\subsubsection{RoboTwin 2.0}
\input{tables/robotwin2}
\label{sec:robotwin-results}

RoboTwin 2.0~\citep{chen2025robotwin2} evaluates bimanual manipulation across 50 tasks under clean and randomized scene conditions. Its domain randomization varies clutter, lighting, backgrounds, tabletop height, and language instructions, testing policy robustness to changes in the observation and task context.

We report two post-training settings: full-data uses both clean and randomized demonstrations, whereas clean-to-random uses clean demonstrations only. Both settings evaluate in clean and randomized scenes.

We compute success rates across the 50 tasks separately for clean and
randomized scenes, then take the arithmetic mean of the two condition-level
success rates as the reported average.

\AMOImage{} achieves 96.0\% success in clean scenes and 96.2\% in randomized scenes, averaging 96.1\% across the two conditions (\cref{tab:robotwin-full}). The difference between conditions is only 0.2 percentage points, indicating consistent aggregate performance under the evaluated randomization. It exceeds MotuBrain's reported average of 95.9\% by 0.2 percentage points.

Under clean-to-random post-training, \AMOImage{} reaches 88.2\% in clean scenes and 84.2\% in randomized scenes, with an average of 86.2\% (\cref{tab:robotwin-c2r}). Randomized-scene success is 10.8 percentage points lower than clean-scene success in this setting. These results characterize robustness after training on clean demonstrations only.

\subsection{Open-loop Error and Closed-loop Success}
\label{sec:robocasa365-error-sr}

\begin{figure}[!tp]
	\centering
	\includegraphics[width=\linewidth]{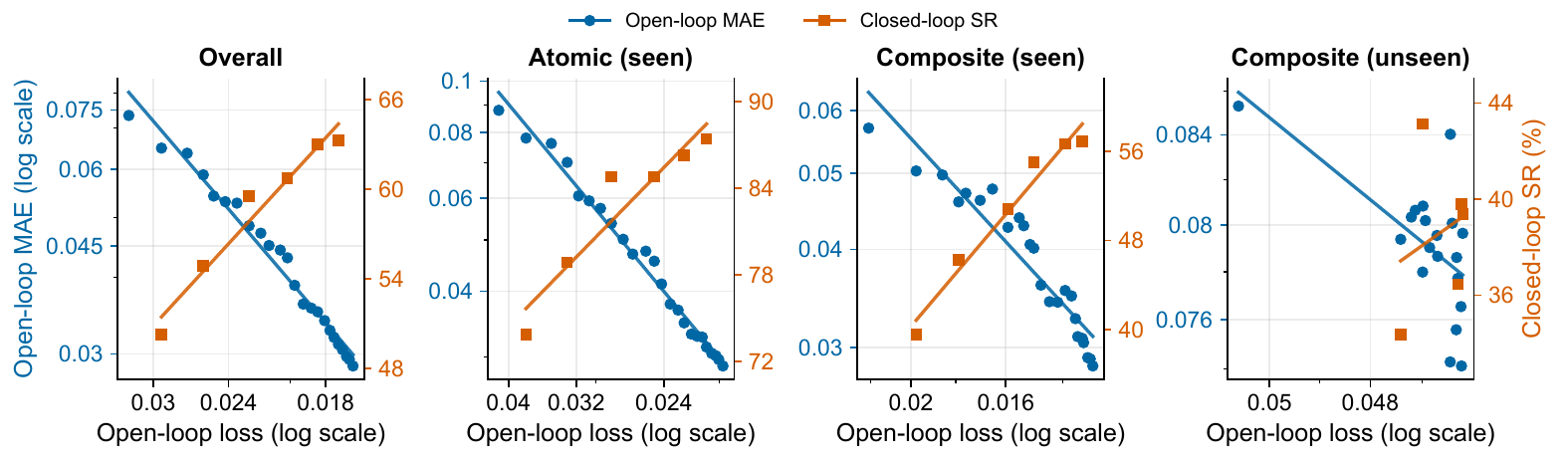}
	\caption{Open-loop loss, open-loop MAE and closed-loop SR of \AMOImage{} on RoboCasa365.}
	\label{fig:robocasa365-error-sr}
	\par\bigskip
	\input{tables/robocasa365_error_fit}
\end{figure}

We relate open-loop action error to closed-loop success for \AMOImage{} during
RoboCasa365 post-training (\cref{sec:robocasa-results}). Open-loop MAE and loss are computed on fixed reference
windows of each task group every \num{2.5}K updates from \num{2.5}K to \num{60}K;
closed-loop SR is evaluated at 5, 10, 20, 30, 40 and 50K updates. The 60K SR in
\cref{tab:robocasa365} comes from a separate evaluation batch and is excluded from the fits.
\Cref{fig:robocasa365-error-sr} plots MAE and SR against loss for each
task group, and \cref{tab:robocasa365-error-fit} lists the
corresponding fits.
Overall open-loop error covers Atomic-Seen and Composite-Seen windows, while
overall SR covers all three task groups.
On Atomic-Seen and Composite-Seen tasks, SR decreases linearly with the logarithm of loss, and
MAE follows a power law of loss. On Composite-Unseen tasks, MAE and loss
stay near 0.08 and 0.047 from \num{2.5}K updates onward while SR rises from
34.4\% at 5K to 42.5\% at 50K, so open-loop error on unseen tasks does not
follow closed-loop success.

\begin{figure}[!tp]
	\centering
	\includegraphics[width=0.85\linewidth]{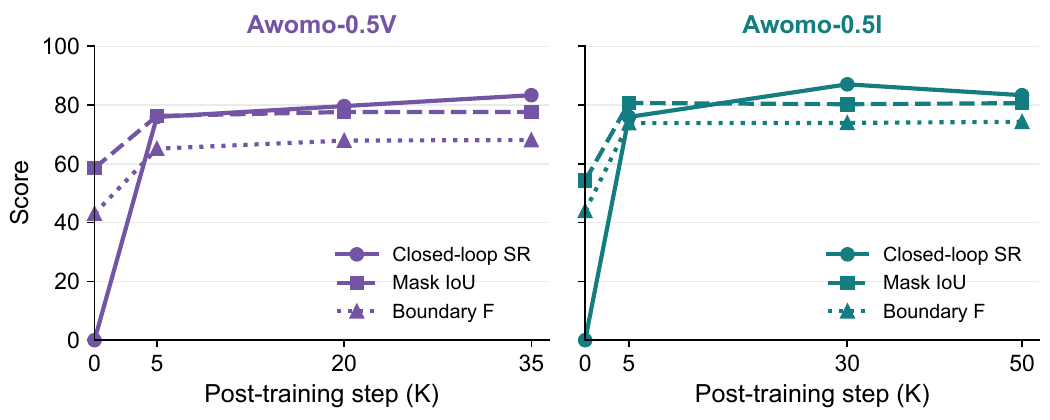}
	\caption{Visual prediction-execution consistency and closed-loop SR on RoboCasa365 Atomic-Seen tasks.}
	\label{fig:robocasa365-consistency}
\end{figure}

We also measure whether the future frames predicted by each model agree with
the executed rollout. For each episode, we compare the frame predicted
0.8 s ahead with the frame observed at the same time during execution, and
compute two scores on the robot region: Mask IoU, the intersection over union
of the predicted and executed robot masks, and Boundary F, the F-score of the
two robot contours under a two-pixel tolerance. Both scores range from 0 to 100.
The study covers 18 Atomic-Seen tasks with three episodes each, 54 episodes per
checkpoint, and SR is computed on the same episodes.
\Cref{fig:robocasa365-consistency} shows that both scores rise together
with SR within the first 5K updates. After 5K updates, Mask IoU and Boundary F
change by at most 3.0 points, while the Atomic-Seen SR of \AMOImage{} in
\cref{fig:robocasa365-error-sr}, evaluated on 540 episodes, keeps rising from
73.9\% at 5K to 87.4\% at 50K. Visual consistency therefore tracks early adaptation and does not
separate later checkpoints.

\begin{figure}[!tp]
	\centering
	\includegraphics[width=\linewidth]{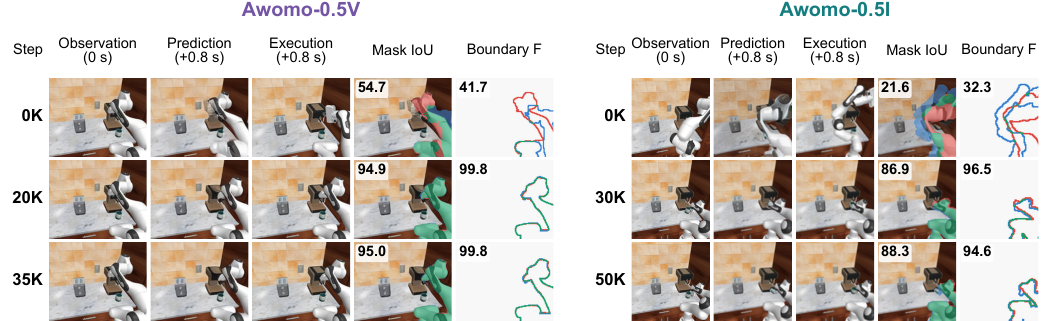}
	\caption{Predicted and executed frames on the RoboCasa365 CoffeeSetupMug task from the external camera. In the Mask IoU and Boundary F columns, red marks predicted-only robot pixels, blue marks executed-only pixels, and green marks their overlap.}
	\label{fig:robocasa365-case}
\end{figure}

\Cref{fig:robocasa365-case} shows one Atomic-Seen episode,
CoffeeSetupMug from the external camera, at the first, middle and last
checkpoints of each model. At step 0, the predicted arm is displaced from the
executed arm, with Mask IoU of 54.7 for \AMOVideo{} and 21.6 for
\AMOImage{}. At the middle checkpoint, the predicted and executed arms nearly
coincide, with Mask IoU above 86 and Boundary F above 96 for both models, and
both scores change by less than 2 points at the last checkpoint.

\subsection{Action-Space Ablations}
\label{sec:sft-action-ablations}

These ablations study action-space choices at a fixed post-training budget. All comparisons use SFT step 20k, and Avg is the
equal-weight mean of LIBERO-Plus and RoboCasa atom. Each table changes one
action-space choice while holding the other fixed.

\paragraph{Rotation representation.}
\Cref{tab:sft-ablation-rotation} compares 3D axis-angle and 6D rotation
with q01/q99 normalization fixed. The 6D representation is 0.5 points higher
on Avg; this direction is consistent with the 6D representation used in
pretraining.

\paragraph{Action normalization.}
\Cref{tab:sft-ablation-normalization} compares raw actions and q01/q99
clipping with 6D rotation fixed. q01/q99 improves Avg by 2.2 points, mainly
through a 3.0-point gain on RoboCasa atom.

\input{tables/sft_action_ablation}
\FloatBarrier

%% file: figures/benchmark_radar_five.tex
\begin{figure}[!tp]
  \centering
  \includegraphics[width=\textwidth]{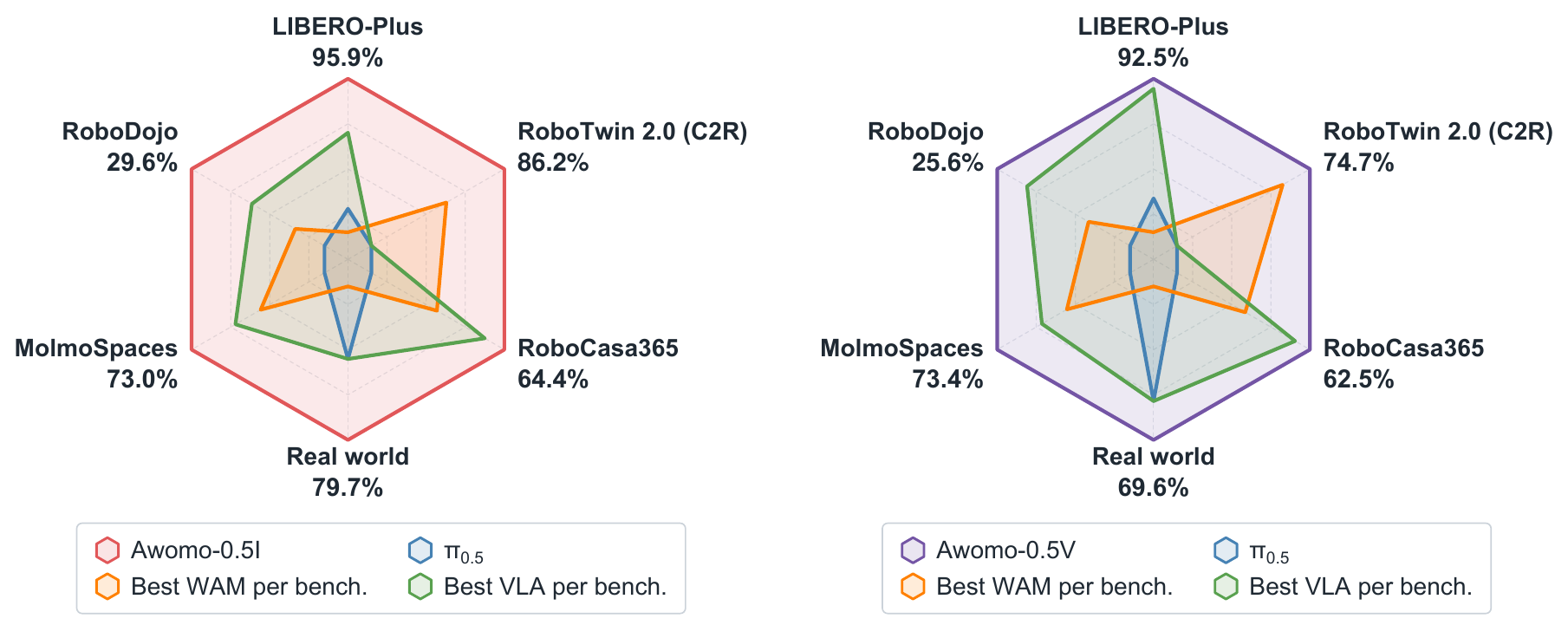}
  \caption{Comparison across five simulation benchmarks and the real-world
  benchmark.}
  \label{fig:benchmark-radar-five}
\end{figure}

%% file: tables/robodojo.tex
\begingroup
\auditreviewfalse
\newcommand{\robodojoarxiv}[2]{%
  \ifauditreview
    \hyperlink{audit:robodojo:leaderboard-#1}{#2}%
  \else\ifauditpaper
    \href{https://arxiv.org/abs/#2}{#2}%
  \else #2\fi\fi
}
\begin{table}[!tp]
  \centering
  \captionsetup{justification=justified,singlelinecheck=true}
  \caption{RoboDojo simulation score and success rate (\%), as of October 7, 2026.}
  \label{tab:robodojo}
  \adjustbox{max width=\textwidth}{%
  \begin{tabular}{lHcccccc}
    \toprule
    \textbf{Model} & \textbf{Open-source} & \textbf{Generalization} & \textbf{Precision} & \textbf{Long-Horizon} & \textbf{Memory} & \textbf{Open} & \textbf{Overall} \\
    \midrule
    \multicolumn{8}{l}{\textcolor{awomolinkcolor}{\textbf{\textit{VLAs}}}} \\
    GalaxeaVLA (G0)~\citep{jiang2025galaxeaopenworlddatasetg0} & \hfcheck{https://huggingface.co/OpenGalaxea/G0-VLA} & 4.5 / 2.8 & 8.1 / 3.8 & 12.6 / 5.6 & 3.2 / 1.9 & 0.7 / 0.7 & 5.8 / 3.0    \\
    StarVLA~\citep{ye2026starvlaalpha} & \hfcheck{https://huggingface.co/StarVLA/Qwen3VL-OFT-Bridge-RT-1} & 3.9 / 2.3 & 9.9 / 4.3 & 14.2 / 6.5 & 3.3 / 2.4 & 0.7 / 0.6 & 6.4 / 3.2    \\
    Xiaomi-Robotics-0~\citep{cai2026xiaomirobotics0opensourcedvisionlanguageactionmodel} & \hfcheck{https://huggingface.co/XiaomiRobotics/Xiaomi-Robotics-0-Pretrain} & 7.4 / 5.6 & 8.4 / 4.6 & 13.5 / 6.9 & 5.1 / 3.7 & 0.2 / 0.2 & 6.9 / 4.2    \\
    StarVLA-OFT~\citep{community2026starvlalegolikecodebasevisionlanguageaction} & \hfcheck{https://huggingface.co/StarVLA/Qwen3vl4b-OFT-RoboDojo} & 7.4 / 4.8 & 16.1 / 10.2 & 14.3 / 6.2 & 1.7 / 1.7 & 1.4 / 1.3 & 8.2 / 4.8    \\
    StarVLA-GR00T~\citep{community2026starvlalegolikecodebasevisionlanguageaction} & \hfcheck{https://huggingface.co/StarVLA/Qwen3vl4b-GR00T-RoboDojo} & 8.0 / 5.3 & 9.6 / 4.7 & 16.2 / 7.2 & 5.6 / 4.3 & 1.9 / 1.9 & 8.3 / 4.7    \\
    MolmoAct2~\citep{fang2026molmoact2actionreasoningmodels} & \hfcheck{https://huggingface.co/allenai/MolmoAct2-DROID} & 8.5 / 4.7 & 10.9 / 4.5 & 15.2 / 7.0 & 5.5 / 4.6 & \textbf{4.8} / \textbf{4.4} & 9.0 / 5.0    \\
    X-VLA~\citep{zheng2025xvlasoftpromptedtransformerscalable} & \hfcheck{https://huggingface.co/2toINF/X-VLA-Pt} & 10.5 / 6.8 & 18.3 / 12.0 & 16.5 / 9.8 & 4.8 / 3.6 & 0.6 / 0.5 & 10.1 / 6.5    \\
    VLAct~\citep{yang2026datascalingrepresentationcentriccontinued} & \hfcheck{https://huggingface.co/StarVLA/VLAct-Qwen3VL4B-OFT-RoboDojo} & 9.5 / 6.3 & 20.6 / 15.2 & 20.1 / 13.7 & 0.7 / 0.6 & 2.4 / 2.3 & 10.7 / 7.6    \\
    StarVLA-PI\_v3~\citep{community2026starvlalegolikecodebasevisionlanguageaction} & \hfcheck{https://huggingface.co/StarVLA/StarVLA-Qwen3vl4b-PIv3-RoboDojo} & 11.2 / 8.1 & 17.8 / 12.5 & 18.5 / 11.0 & 4.6 / 4.0 & 2.0 / 2.0 & 10.8 / 7.5    \\
    InternVLA-A1.5~\citep{ma2026internvlaa15unifyingunderstandinglatent} & \hfcheck{https://huggingface.co/InternRobotics/InternVLA-A1.5-base} & 10.4 / 6.8 & 15.2 / 10.2 & 23.8 / 13.8 & 4.9 / 3.6 & 1.4 / 1.4 & 11.2 / 7.1    \\
    Pi-05~\citep{intelligence2025pi05visionlanguageactionmodelopenworld} & \hfcheck{https://huggingface.co/lerobot/pi05_base} & 13.4 / 8.2 & 12.4 / 5.5 & 23.5 / 14.7 & 5.9 / 4.7 & 2.0 / 1.7 & 11.4 / 6.9    \\
    Spatial Forcing~\citep{li2025spatialforcingimplicitspatial} & \hfcheck{https://huggingface.co/haofuly/spatial-forcing-7b-finetuned-libero-spatial} & 14.1 / 9.3 & 17.3 / 10.6 & 23.3 / 14.6 & 5.4 / 4.1 & 1.8 / 1.6 & 12.4 / 8.0    \\
    Hy-Embodied-0.5-VLA~\citep{zhang2026hyembodied} & \hfcheck{https://huggingface.co/tencent/Hy-Embodied-0.5-VLA-UMI} & 11.8 / 8.4 & 13.8 / 8.0 & 25.7 / 14.9 & \underline{13.4} / \underline{12.1} & 0.7 / 0.6 & 13.1 / 8.8    \\
    Meituan-Robotics-0~\citep{meituan2026robotics0} & \hfcheck{https://huggingface.co/wz7in/mr0} & 13.8 / 8.2 & 16.8 / 7.8 & 29.6 / 18.6 & 10.1 / 8.9 & \underline{4.5} / \underline{4.3} & 15.0 / 9.5    \\
    Xiaomi-Robotics-1~\citep{xiaomiroboticsteam2026xiaomirobotics1scalingvisionlanguageactionmodels} & \hfcheck{https://huggingface.co/XiaomiRobotics/Xiaomi-Robotics-1-RoboCasa365} & \textbf{23.5} / \textbf{17.0} & \underline{26.7} / \underline{18.8} & \underline{38.4} / \underline{23.7} & 7.8 / 6.6 & 3.9 / 3.6 & 20.1 / 13.9    \\
    GalaxeaVLA (G0.5)~\citep{liu2026g05} & \hfcheck{https://huggingface.co/OpenGalaxea/G05} & \underline{18.5} / \underline{12.8} & \textbf{28.3} / \textbf{20.4} & \textbf{44.1} / \textbf{32.3} & 8.6 / 7.3 & 1.7 / 1.6 & \underline{20.2} / \underline{14.9  }  \\
    DM0.5 (Dexmal)~\citep{dexmal2026dm05} & \hfcheck{https://huggingface.co/Dexmal/DM05-MEM-Robodojo-Sim} & 15.8 / 10.9 & 24.8 / 16.8 & 33.7 / 19.5 & \textbf{47.7} / \textbf{47.4} & 2.4 / 2.1 & \textbf{24.9} / \textbf{19.3  }  \\
    \midrule
    \multicolumn{8}{l}{\textcolor{awomolinkcolor}{\textbf{\textit{WAMs}}}} \\
    LDA-1B~\citep{lyu2026lda1b} & \hfcheck{https://huggingface.co/Wayer2/LDA-pretrain} & 0.8 / 0.1 & 3.3 / 0.7 & 2.0 / 0.1 & 2.1 / 1.8 & 0.1 / 0.1 & 1.7 / 0.5    \\
    Fast-WAM~\citep{yuan2026fastwamworldactionmodels} & \hfcheck{https://huggingface.co/yuanty/fastwam} & 2.3 / 1.1 & 2.0 / 0.0 & 9.1 / 5.2 & 3.5 / 3.4 & 0.4 / 0.4 & 3.5 / 2.0    \\
    AHA-WAM~\citep{cai2026ahawamasynchronoushorizonadaptiveworldactionmodeling} & \hfcheck{https://huggingface.co/SereneC/AHA-WAM-RoboTwin2.0} & 5.8 / 3.3 & 5.9 / 2.4 & 8.6 / 2.7 & 3.0 / 2.8 & 0.9 / 0.8 & 4.8 / 2.4    \\
    GigaWorld-Policy-0~\citep{ye2026gigaworldpolicyefficientactioncenteredworldaction} & \hfcheck{https://huggingface.co/datasets/RoboDojo-Benchmark/RoboDojo/tree/main/ckpt/RoboDojo/GigaWorldPolicy/checkpoint-769167} & 5.3 / 2.9 & 6.2 / 1.8 & 15.5 / 8.9 & 3.5 / 2.2 & 0.5 / 0.5 & 6.2 / 3.3    \\
    X-WAM~\citep{guo2026xwam} & \hfcheck{https://huggingface.co/sharinka0715/X-WAM-checkpoints} & 7.4 / 3.3 & 6.7 / 1.8 & 17.5 / 9.1 & 6.3 / 4.7 & 0.6 / 0.3 & 7.7 / 3.8    \\
    OpenWAM-$\alpha$~\citep{wang2026openwamopenmodularexploration} & \hfcheck{https://huggingface.co/OpenWAM/OpenWAM-Alpha-Sim-RoboDojo} & 20.7 / 14.8 & 18.4 / 9.3 & 34.9 / \underline{25.3} & 10.4 / 9.1 & 1.4 / 1.1 & 17.2 / 11.9    \\
    \rowcolor[gray]{0.95}
    \textbf{\AMOVideo{}} & \cmark & \underline{33.2} / \underline{25.4} & \underline{42.6} / \underline{35.6} & \underline{43.4} / 26.3 & \underline{17.3} / \underline{16.7} & \textbf{25.5} / \textbf{24.2} & \underline{32.4} / \underline{25.6} \\
    \rowcolor[gray]{0.95}
    \textbf{\AMOImage{}} & \cmark & \textbf{30.3} / \textbf{23.8} & \textbf{39.7} / \textbf{33.5} & \textbf{40.4} / \textbf{26.8} & \textbf{42.3} / \textbf{41.2} & \underline{24.1} / \underline{22.9} & \textbf{35.3} / \textbf{29.6} \\
    \bottomrule
  \end{tabular}%
  }
\end{table}
\ifauditreview
  \clearpage
  \hypertarget{audit:robodojo:leaderboard-1}{}
  \begin{center}
    \includegraphics[page=1,width=\textwidth]{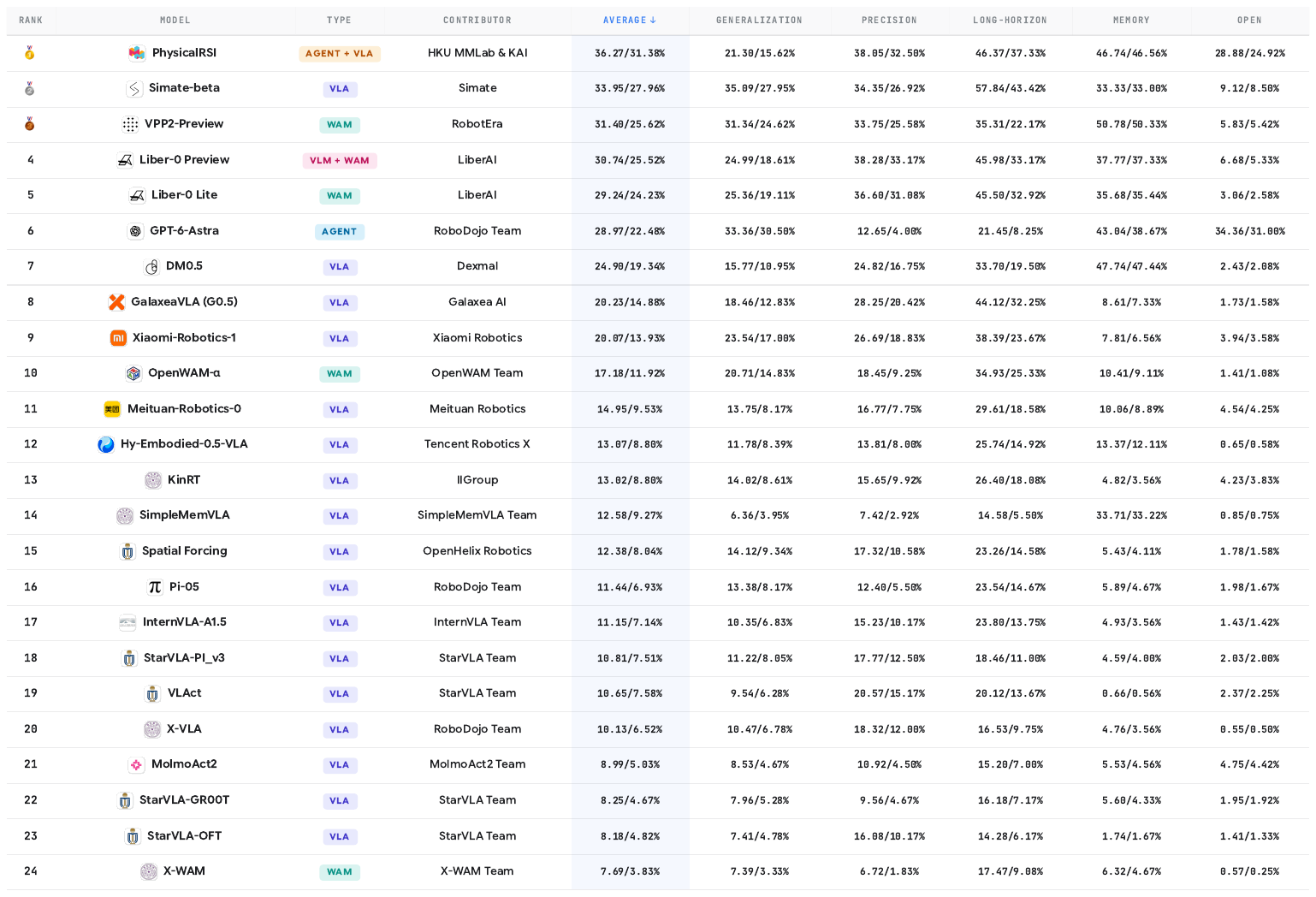}
  \end{center}
  \clearpage
  \hypertarget{audit:robodojo:leaderboard-2}{}
  \begin{center}
    \includegraphics[page=2,width=\textwidth]{audit/robodojo/leaderboard.pdf}
  \end{center}
  \clearpage
  \hypertarget{audit:robodojo:leaderboard-3}{}
  \begin{center}
    \includegraphics[page=3,width=\textwidth]{audit/robodojo/leaderboard.pdf}
  \end{center}
\fi
\endgroup

%% file: tables/robocasa365.tex
\begingroup
\newcommand{\robocasasource}[2]{\ifauditreview\hyperlink{audit:robocasa365:source-#1}{#2}\else\ifauditpaper\href{https://github.com/robocasa-benchmark/leaderboard/blob/main/submissions_md/#1.md}{#2}\else#2\fi\fi}
\newcommand{\robocasasourceoff}[2]{#2}
\newif\ifrobocasaupperproof
\robocasaupperprooffalse
\newif\ifrobocasalowerproof
\robocasalowerprooffalse
\newif\ifrobocasaazeroproof
\robocasaazeroprooffalse
\begin{table}[!tp]
	\centering
	\captionsetup{justification=justified,singlelinecheck=true}
	\caption{RoboCasa 365 success rate (\%).}
	\label{tab:robocasa365}
	\adjustbox{max width=\textwidth}{%
		\begin{tabular}{lHcccc}
			\toprule
			\textbf{Model}                                                                                   & \textbf{Open-source}                                                                               & \textbf{Atomic (seen)} & \textbf{Composite (seen)} & \textbf{Composite (unseen)} & \textbf{Overall} \\
			\midrule
			\multicolumn{6}{l}{\textcolor{awomolinkcolor}{\textbf{\textit{VLAs}}}}                                                                                                                                                                                                                                      \\
			Azero-Robotics-1~\citep{yuxin1012026azerorobotics1}                                              & \xmark                                                                                             & 30.3 & 3.8 & 1.6 & 12.6 \\
			$\pi_0$~\citep{black2026pi0visionlanguageactionflowmodel}                                        & \hfcheck{https://huggingface.co/robocasa/robocasa365_checkpoints/tree/main/pi0}                    & 34.6 & 6.1 & 1.1 & 14.8 \\
			$\pi_{0.5}$~\citep{intelligence2025pi05visionlanguageactionmodelopenworld}                       & \hfcheck{https://huggingface.co/robocasa/robocasa365_checkpoints/tree/main/pi05_pretrain_human300} & 39.6 & 7.1 & 1.2 & 16.9 \\
			GR00T N1.6~\citep{nvidia2025gr00tn1openfoundation}                                               & \hfcheck{https://huggingface.co/Abhi03/grootn16_robocasa365_multitask_learning}                    & 51.1 & 9.4 & 1.7 & 21.9 \\
			GR00T N1.5~\citep{nvidia2025gr00tn1openfoundation}                                               & \hfcheck{https://huggingface.co/robocasa/robocasa365_checkpoints/tree/main/gr00t_n1-5}             & 50.7 & 14.8 & 2.7 & 23.9 \\
			WorldDreamer                                                                                     & \hfcheck{https://huggingface.co/WorldAgents-c/world_dreamer-robocasa365-multi_task}                & 66.3 & 26.7 & 9.0 & 35.3 \\
			RLDX-1~\citep{kim2026rldx1technicalreport}                                                       & \hfcheck{https://huggingface.co/RLWRLD/RLDX-1-FT-RC365}                                            & 67.6 & 27.9 & 8.5 & 36.0 \\
			PRTS~\citep{zhang2026prtsprimitivereasoningtasking}                                              & \hfcheck{https://huggingface.co/TeleEmbodied/PRTS-RoboCasa365}                                     & 66.3 & 30.3 & 18.8 & 39.6 \\
			Phasor-m7~\citep{phasor2026phasorm7}                                                             & \hfcheck{https://huggingface.co/Ujere/phasor-m7-robocasa365}                                       & \underline{78.7} & \textbf{57.4} & \underline{31.5} & \underline{56.8} \\
			Xiaomi-Robotics-1~\citep{xiaomiroboticsteam2026xiaomirobotics1scalingvisionlanguageactionmodels} & \hfcheck{https://huggingface.co/XiaomiRobotics/Xiaomi-Robotics-1-RoboCasa365}                      & \textbf{80.2} & \underline{57.1} & \textbf{32.1} & \textbf{57.4} \\
			\midrule
			\multicolumn{6}{l}{\textcolor{awomolinkcolor}{\textbf{\textit{WAMs}}}}                                                                                                                                                                                                                                      \\
			GigaWorld-Policy 0.1~\citep{ye2026gigaworldpolicyefficientactioncenteredworldaction}             & \hfcheck{https://huggingface.co/HengtaoLi/gwp01-robocasa-multi-task}                               & 44.4 & 11.8 & 2.9 & 20.7 \\
			ABot-M0.5~\citep{chen2026abotm05}                                                                & \hfcheck{https://huggingface.co/acvlab/ABot-M0.5-RoboCasa365}                                      & 75.6 & 37.7 & 3.3 & 40.3 \\
            \rowcolor{gray!5} \textbf{\AMOVideo{}} & \cmark & \underline{85.0} & \textbf{60.4} & \underline{39.4} & \underline{62.5} \\
            \rowcolor{gray!5} \textbf{\AMOImage{}} & \cmark & \textbf{86.5} & \underline{58.8} & \textbf{45.2} & \textbf{64.4} \\
			\bottomrule
		\end{tabular}}
\end{table}
\ifauditreview
	\ifrobocasaupperproof
		\clearpage
		\makeatletter
		\@for\@source:=Paimon-0_2026_09_11,Xiaomi-Robotics_2026_07_08,Phasor_m7_2026_09_15,abot-m0.6_2026_06_26,abot-m0.5_2026_06_29,PRTS-2026_08_18,rldx-1_2026_05_20,worlddreamer_2026_06_20,gr00t_n1.5_2026_05_19\do{\hypertarget{audit:robocasa365:source-\@source}{}}
		\makeatother
		\begin{center}
			\textbf{RoboCasa 365 leaderboard}\par\medskip
			\includegraphics[width=\textwidth]{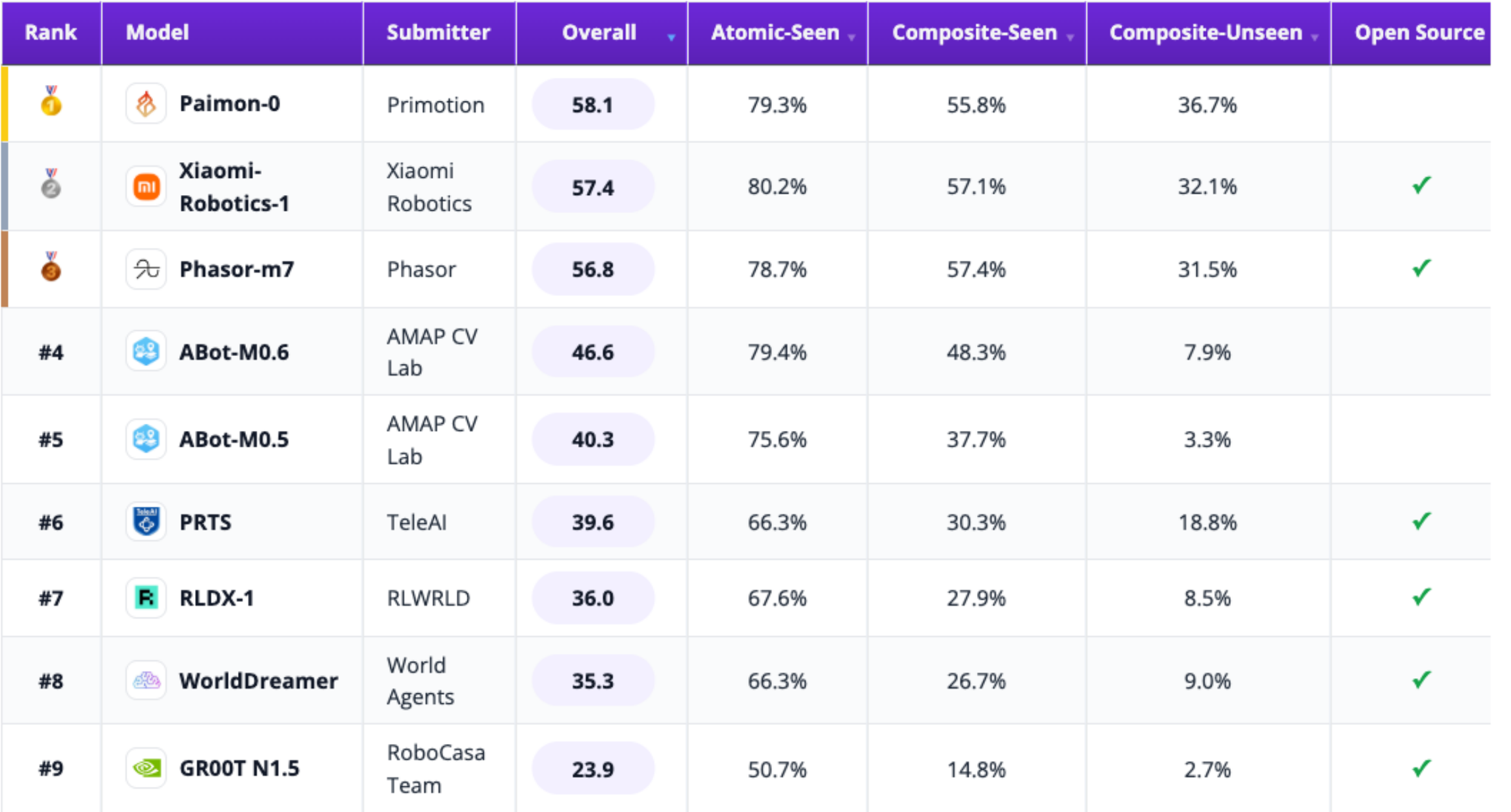}\par\medskip
			\href{https://robocasa.ai/leaderboard.html}{robocasa.ai/leaderboard.html}
		\end{center}
	\fi
	\ifrobocasalowerproof
		\clearpage
		\makeatletter
		\@for\@source:=gr00t_n1.6_2026_05_14,gwp01_2026_05_11,pi05_2026-04-02,pi0_2026-04-02,dp_2026_04_02\do{\hypertarget{audit:robocasa365:source-\@source}{}}
		\makeatother
		\begin{center}
			\textbf{RoboCasa 365 leaderboard}\par\medskip
			\includegraphics[width=\textwidth]{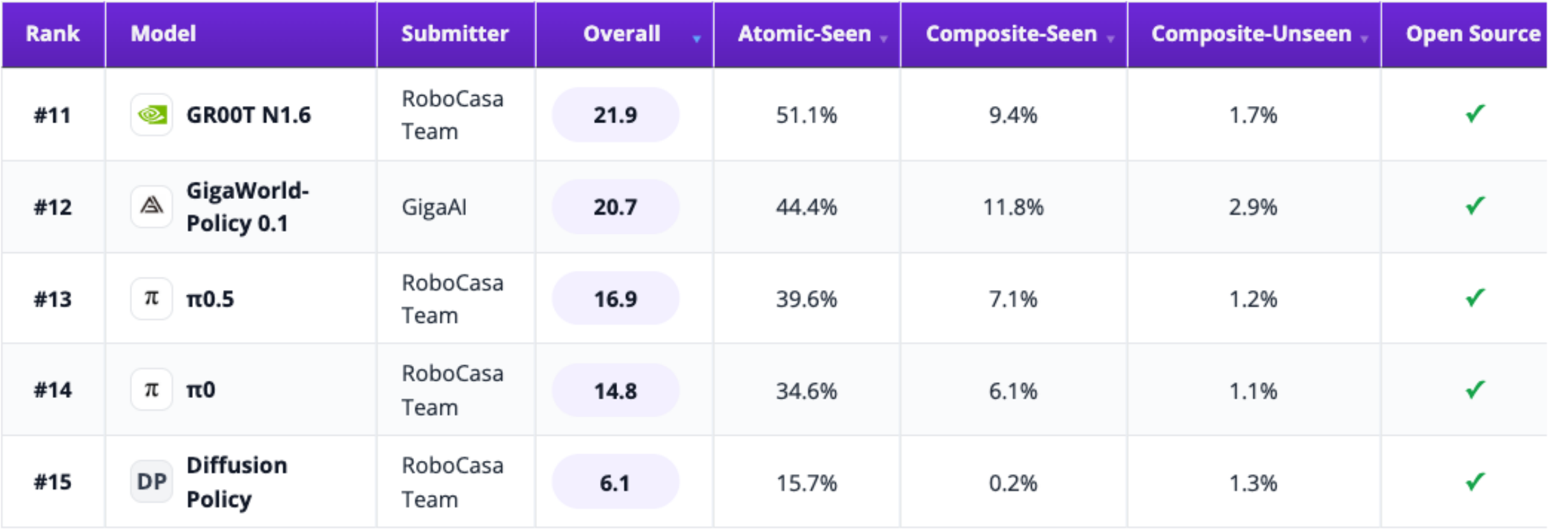}\par\medskip
			\href{https://robocasa.ai/leaderboard.html}{robocasa.ai/leaderboard.html}
		\end{center}
	\fi
	\ifrobocasaazeroproof
		\clearpage
		\hypertarget{audit:robocasa365:source-Azero-Robotics-1_2026-08-17}{}
		\begin{center}
			\textbf{Azero-Robotics-1}\par\medskip
			\includegraphics[width=\textwidth]{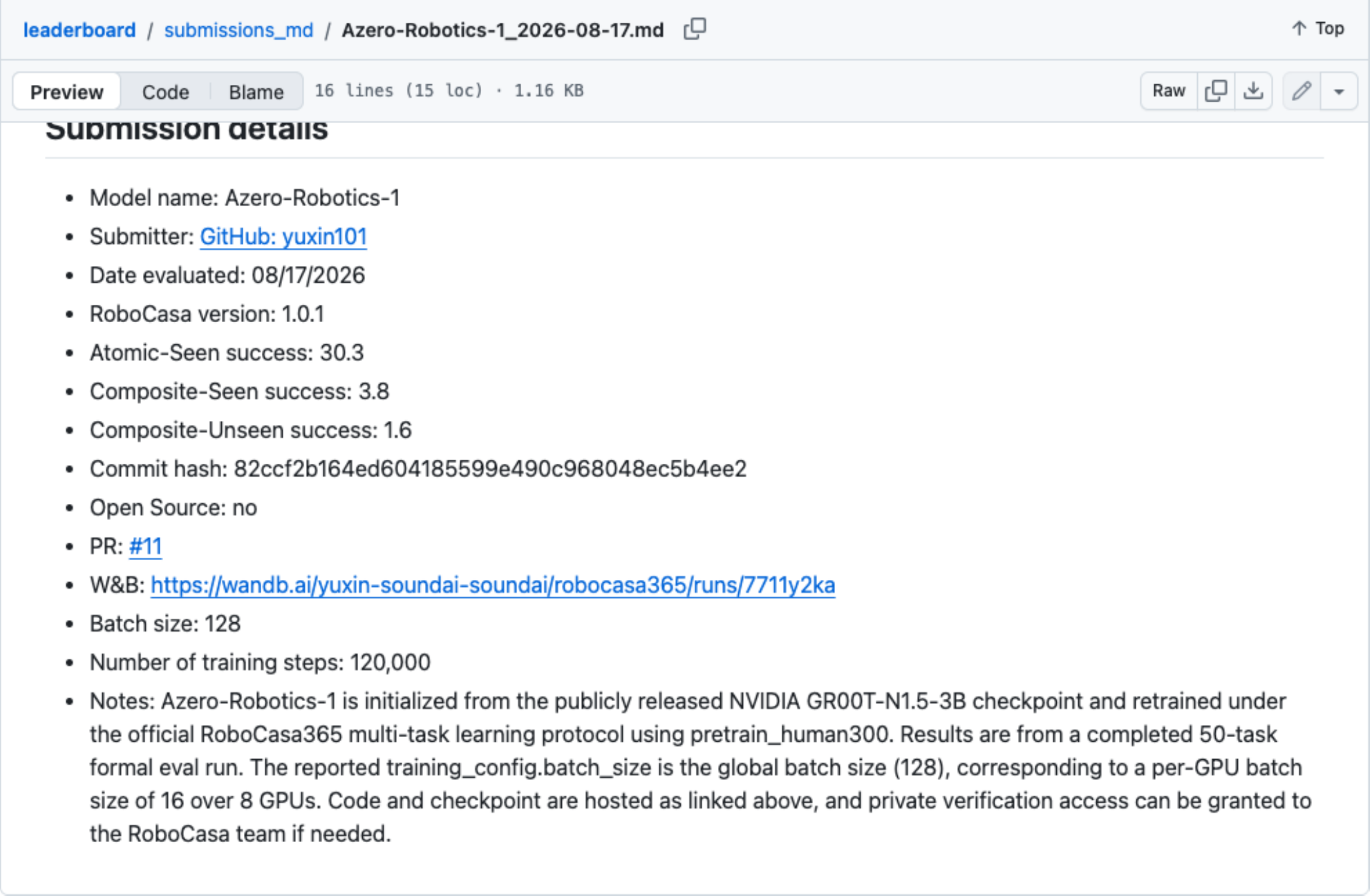}\par\medskip
			\href{https://github.com/robocasa-benchmark/leaderboard/blob/main/submissions_md/Azero-Robotics-1_2026-08-17.md}{Official submission record}
		\end{center}
		\clearpage
	\fi
\fi
\endgroup

%% file: tables/libero_plus.tex
\begin{table}[!tp]
	\centering
	\caption{LIBERO-Plus success rate (\%) by perturbation category.}
	\label{tab:libero-plus}
	\adjustbox{max width=\textwidth}{%
		\begin{tabular}{lH*{8}{c}}
			\toprule
			\textbf{Model} & \textbf{Open-source} & \textbf{Camera} & \textbf{Robot} & \textbf{Language} & \textbf{Light} & \textbf{Background} & \textbf{Noise} & \textbf{Layout} & \textbf{Overall} \\
			\midrule
			\multicolumn{10}{l}{\textcolor{awomolinkcolor}{\textbf{\textit{VLAs}}}} \\
			GAM~\citep{han2026geometricactionmodelrobot} & \hfcheck{https://huggingface.co/SeonghuJeon/3da-libero-gam} & 83.1 & 70.0 & 84.8 & 97.2 & 94.3 & 95.3 & 79.1 & 86.3 \\
			$\pi_{0.5}$~\citep{intelligence2025pi05visionlanguageactionmodelopenworld} & \hfcheck{https://huggingface.co/lerobot/pi05_base} & 75.8 & 79.4 & 83.3 & 95.5 & 95.0 & 89.6 & 87.0 & 86.5 \\
			Multi-view VLA~\citep{xiao2026learningactionmanifoldmultiview} & \hfcheck{https://huggingface.co/junjin0/Multi-view-VLA} & 89.6 & 60.1 & 86.9 & 98.0 & 95.7 & 97.2 & 78.2 & 86.5 \\
			3DVLA~\citep{xia20263dvlaenhancingvisionlanguageactionmodels} & \xmark & 75.6 & 77.4 & \underline{88.6} & 97.4 & 97.7 & 85.3 & 86.6 & 86.9 \\
			ERVLA~\citep{sun2026revisitingembodiedchainofthoughtgeneralizable} & \xmark & 77.2 & 75.3 & 87.1 & 95.1 & 94.7 & 92.3 & 86.4 & 86.9 \\
			RLDX-1~\citep{kim2026rldx1technicalreport} & \hfcheck{https://huggingface.co/RLWRLD/RLDX-1-FT-RC365} & 75.0 & \textbf{91.8} & \textbf{92.2} & 97.1 & 95.5 & 80.3 & 80.7 & 87.5 \\
			Reflective VLA~\citep{lian2026reflectivevlaincontextaction} & \xmark & 95.7 & 72.9 & \textbf{92.2} & 92.1 & 92.7 & 95.4 & 73.0 & 87.7 \\
			ACoT-VLA~\citep{zhong2026acotvlaactionchainofthoughtvisionlanguageaction} & \xmark & \underline{96.6} & 70.4 & 79.7 & 95.1 & 97.1 & 95.9 & 85.0 & 88.5 \\
			Anchor-Align VLA~\citep{dalal2026generalizablevlafinetuningrepresentation} & \hfcheck{https://huggingface.co/Dwipz/Anchor-Align} & 96.3 & 59.1 & 87.2 & \textbf{99.0} & \underline{99.6} & 96.9 & \textbf{97.4} & 90.8 \\
			QuoVLA~\citep{wang2026quovlaquotientspacevisionlanguageaction} & \xmark & \textbf{98.4} & 73.5 & 83.7 & 96.3 & 99.0 & 94.8 & \underline{90.4} & 90.9 \\
			CAC-VLA~\citep{xiong2026cacvlacontextgatedactionconditioning} & \xmark & 94.8 & 72.5 & 86.6 & \underline{98.9} & 98.6 & \textbf{98.3} & 87.6 & 91.0 \\
			Hermite-VLA$_{\mathrm{Reg}}$~\citep{lv2026hermitecurvestrajectorypriors} & \xmark & 89.2 & \underline{85.4} & 87.3 & 97.7 & 96.7 & 93.8 & 89.9 & \underline{91.4} \\
			Qwen-RobotManip-Context~\citep{yuan2026qwenrobotmanip} & \xmark & 89.9 & 83.9 & 86.5 & 98.6 & \textbf{99.9} & \underline{97.9} & 87.5 & \textbf{92.0} \\
			\midrule
			\multicolumn{10}{l}{\textcolor{awomolinkcolor}{\textbf{\textit{WAMs}}}} \\
			Fast-WAM~\citep{yuan2026fastwamworldactionmodels} & \xmark & 16.4 & 44.5 & 68.9 & 78.2 & 53.7 & 37.7 & 60.7 & 51.4 \\
			Cosmos-Policy~\citep{kim2026cosmospolicyfinetuningvideo} & \hfcheck{https://huggingface.co/nvidia/Cosmos-Policy-LIBERO-Predict2-2B} & 75.8 & 63.3 & 81.7 & 96.5 & 88.9 & 92.7 & 82.2 & 83.0 \\
			ImageWAM~\citep{zhang2026imagewam} & \hfcheck{https://huggingface.co/yuyangalin/ImageWAM-FLUX.2-4B-LIBERO} & 80.8 & 50.3 & \underline{91.4} & \underline{98.1} & 85.5 & 93.8 & 80.5 & 82.9 \\
			ABot-M0.5~\citep{chen2026abotm05} & \hfcheck{https://huggingface.co/manifoldai-research/WorldScape-Policy-2.0} & 70.5 & \underline{87.4} & 88.6 & 94.0 & 89.7 & 75.5 & 85.2 & 84.4 \\
			Being-H0.7~\citep{luo2026beingh07latentworldactionmodel} & \xmark & 82.0 & 59.0 & 82.8 & 97.8 & 90.0 & 93.5 & \underline{88.5} & 84.8 \\
			\rowcolor[gray]{0.95}
			\textbf{\AMOVideo{}} & \cmark & \textbf{98.7} & 84.0 & 87.9 & 97.4 & \underline{98.5} & \underline{97.8} & 83.3 & \underline{92.5} \\
			\rowcolor[gray]{0.95}
			\textbf{\AMOImage{}} & \cmark & \underline{98.6} & \textbf{89.9} & \textbf{94.3} & \textbf{99.5} & \textbf{98.8} & \textbf{99.1} & \textbf{91.0} & \textbf{95.9} \\
			\bottomrule
		\end{tabular}
	}
\end{table}

\auditproofblock{2601.11404,2605.00078,2605.03269,2605.11832,2605.24890,2605.29416,2606.03784,2606.17046,2606.25215,2606.17846,2607.00678,2607.04816,2607.13429,2607.18060,2608.01265}
\ifauditreview\clearpage\fi
\auditproofsourcehidden{being-h07-finetuned}{2606.17846}
\auditproofsourcehidden{wam-abot-table6}{2607.00678}

%% file: tables/molmospaces.tex
\begingroup
\newcommand{\molmospacesauditedwebids}{}
\makeatletter
\newcommand{\molmospacesweblink}[3]{%
	\def\@molmoarxiv{#2}%
	\def\@molmokey{#1}%
	\global\rowauditedfalse
	\@for\@molmodone:=\molmospacesauditedwebids\do{\ifx\@molmodone\@molmokey\global\rowauditedtrue\fi}%
	\ifauditreview
		\ifrowaudited
			\ifx\@molmoarxiv\@empty\href{https://molmospaces.allen.ai/benchmark}{#3}\else\href{https://arxiv.org/abs/#2}{#3}\fi
		\else\hyperlink{audit:molmospaces:web-#1}{#3}\fi
	\else\ifauditpaper
			\ifx\@molmoarxiv\@empty\href{https://molmospaces.allen.ai/benchmark}{#3}\else\href{https://arxiv.org/abs/#2}{#3}\fi
		\else #3\fi\fi
}
\makeatother
\begin{table}[!tp]
	\centering
	\captionsetup{justification=justified,singlelinecheck=true}
	\caption{MolmoSpaces success rate (\%).}
	\label{tab:molmospaces}
	\begin{tabular}{lHccccc}
		\toprule
		\textbf{Model}                                                                  & \textbf{Open-source}                                              & \textbf{Pick}    & \textbf{Pick \& Place}   & \textbf{Open}    & \textbf{Close}   & \textbf{Overall} \\
		\midrule
		\multicolumn{7}{l}{\textcolor{awomolinkcolor}{\textbf{\textit{VLAs}}}}                                                                                                                                                                             \\
		$\pi_0$-FAST DROID~\cite{pertsch2025fastefficientactiontokenization}            & \hfcheck{https://huggingface.co/lerobot/pi0fast-base}             & 22.0 & 10.9 & 11.1 & 38.6 & 20.7 \\
		LAP-VLA~\cite{zha2026laplanguageactionpretrainingenables}                       & \hfcheck{https://huggingface.co/lihzha/LAP-3B}                    & 24.9 & 6.6 & 11.4 & 45.9 & 22.2 \\
		$\pi_0$ DROID~\cite{black2026pi0visionlanguageactionflowmodel}                  & \hfcheck{https://huggingface.co/lerobot/pi0_base}                 & 16.2 & 12.5 & 11.0 & 53.1 & 23.2 \\
		$\pi_{0.5}$ DROID~\cite{intelligence2025pi05visionlanguageactionmodelopenworld} & \hfcheck{https://huggingface.co/lerobot/pi05_droid}               & 36.4 & 13.6 & \underline{22.7} & 65.1 & 34.5 \\
		MolmoAct2 DROID~\cite{fang2026molmoact2actionreasoningmodels}                   & \hfcheck{https://huggingface.co/allenai/MolmoAct2-DROID}          & 48.3 & 23.3 & 11.7 & 71.3 & 38.6 \\
		PRTS-Droid~\cite{zhang2026prtsprimitivereasoningtasking}                        & \hfcheck{https://huggingface.co/TeleEmbodied/PRTS-4B}             & 53.8 & 27.7 & 12.0 & 76.3 & 42.4 \\
		WALL-OSS-0.5~\cite{zhai2025ignitingvlmsembodiedspace}                           & \hfcheck{https://huggingface.co/x-square-robot/wall-oss-0.5}      & \underline{73.8} & \underline{46.0} & 16.8 & \underline{78.5} & \underline{53.8} \\
		\molmospacesweblink{primer0}{}{PrimeR0}                                         & \xmark                                                            & \textbf{77.5} & \textbf{54.6} & \textbf{27.8} & \textbf{81.3} & \textbf{60.3} \\
		\midrule
		\multicolumn{7}{l}{\textcolor{awomolinkcolor}{\textbf{\textit{WAMs}}}}                                                                                                                                                                             \\
		\molmospacesweblink{psi-r2}{}{Psi-R2}                                           & \xmark                                                            & 73.1 & 41.5 & 9.0 & 62.2 & 46.4 \\
		\molmospacesweblink{vana}{}{Vana-Policy}                                        & \xmark                                                            & 59.7 & 36.1 & 35.1 & 60.8 & 47.9 \\
		Cosmos3-Nano-Policy~\cite{nvidia2026cosmos3omnimodalworld}                      & \hfcheck{https://huggingface.co/nvidia/Cosmos3-Nano-Policy-DROID} & 65.5 & 35.2 & 32.0 & 79.1 & 53.0 \\
		\rowcolor[gray]{0.95}
        \textbf{\AMOVideo{}} & \cmark & \textbf{86.4} & \underline{58.9} & \textbf{62.4} & \underline{86.0} & \textbf{73.4} \\
		\rowcolor[gray]{0.95}
        \textbf{\AMOImage{}} & \cmark & \underline{84.5} & \textbf{71.0} & \underline{49.3} & \textbf{87.2} & \underline{73.0} \\
		\bottomrule
	\end{tabular}
\end{table}
\endgroup

%% file: tables/robotwin2.tex
\begingroup
\let\auditlink\robotwinlink
\newcommand{\robotwinscore}[1]{\pgfmathprintnumber[fixed,precision=1,fixed zerofill,assume math mode=true]{#1}}
\begin{table}[!tp]
	\centering
	\begin{minipage}[t]{0.485\textwidth}
		\centering
		\caption{RoboTwin 2.0 success rate (\%) under the full-data protocol: training on clean and randomized demonstrations and evaluation in clean and randomized scenes.}
		\label{tab:robotwin-full}
		\resizebox{\linewidth}{!}{%
			\begin{tabular}{lHccc}
				\toprule
				\textbf{Model}                                                             & \textbf{Open-source}                                                                   & \textbf{Clean}                    & \textbf{Randomized}               & \textbf{Average}                  \\
				\midrule
				\multicolumn{5}{l}{\textcolor{awomolinkcolor}{\textbf{\textit{VLAs}}}}                                                                                                                                                                                                          \\
				$\pi_0$~\citep{black2026pi0visionlanguageactionflowmodel}                  & \href{https://huggingface.co/lerobot/pi0_base}{\cmark}                                 & \robotwinscore{65.92}             & \robotwinscore{58.40}             & \robotwinscore{62.16}             \\
				X-VLA~\citep{zheng2025xvlasoftpromptedtransformerscalable}                 & \href{https://huggingface.co/2toINF/X-VLA-Pt}{\cmark}                                  & \robotwinscore{72.80}             & \robotwinscore{72.84}             & \robotwinscore{72.82}             \\
				$\pi_{0.5}$~\citep{intelligence2025pi05visionlanguageactionmodelopenworld} & \href{https://huggingface.co/lerobot/pi05_base}{\cmark}                                & \robotwinscore{82.74}             & \robotwinscore{76.76}             & \robotwinscore{79.75}             \\
				LingBot-VLA~\citep{wu2026pragmaticvlafoundationmodel}                      & \href{https://huggingface.co/robbyant/lingbot-vla-4b-depth-posttrain-robotwin}{\cmark} & \robotwinscore{88.56}             & \robotwinscore{86.68}             & \robotwinscore{87.62}             \\
				ZR-0~\citep{li2026zr0}                                                     & \href{https://modelscope.cn/models/seeklhy/ZR-0-robotwin}{\cmark}                      & \robotwinscore{88.70}             & \robotwinscore{87.98}             & \robotwinscore{88.34}             \\
				HoloBrain-0-QW~\citep{lin2026holobrain0}                                   & \href{https://huggingface.co/HorizonRobotics/HoloBrain_v0.0_Qwen}{\cmark}              & \underline{\robotwinscore{91.90}} & \robotwinscore{92.30}             & \robotwinscore{92.10}             \\
				G0.5~\citep{liu2026g05}                                                    & \href{https://huggingface.co/OpenGalaxea/G05}{\cmark}                                  & \textbf{\robotwinscore{93.70}}    & \underline{\robotwinscore{92.80}} & \underline{\robotwinscore{93.25}} \\
				Qwen-RobotManip~\citep{yuan2026qwenrobotmanip}                             & \xmark                                                                                 & \textbf{\robotwinscore{93.70}}    & \textbf{\robotwinscore{94.00}}    & \textbf{\robotwinscore{93.85}}    \\
				\midrule
				\multicolumn{5}{l}{\textcolor{awomolinkcolor}{\textbf{\textit{WAMs}}}}                                                                                                                                                                                                          \\
				X-WAM~\citep{guo2026xwam}                                                  & \href{https://huggingface.co/sharinka0715/X-WAM-checkpoints}{\cmark}                   & \robotwinscore{89.80}             & \robotwinscore{90.70}             & \robotwinscore{90.25}             \\
				LaWAM~\citep{chen2026lawam}                                                & \href{https://huggingface.co/jialei02/lawam_robotwin_sft_release}{\cmark}              & \robotwinscore{92.64}             & \robotwinscore{89.80}             & \robotwinscore{91.22}             \\
				LingBot-VA~\citep{li2026lingbotva}                                         & \href{https://huggingface.co/robbyant/lingbot-va-posttrain-robotwin}{\cmark}           & \robotwinscore{92.93}             & \robotwinscore{91.55}             & \robotwinscore{92.24}             \\
				Faster-WAM~\citep{zhao2026fasterwam}                                       & \href{https://huggingface.co/hustvl/FasterWAM}{\cmark}                                 & \robotwinscore{92.80}             & \robotwinscore{92.30}             & \robotwinscore{92.55}             \\
				SelfWAM~\citep{pan2026selfwam}                                             & \xmark                                                                                 & \robotwinscore{92.16}             & \robotwinscore{93.08}             & \robotwinscore{92.62}             \\
				MECo-WAM~\citep{zhang2026mecowam}                                          & \xmark                                                                                 & \robotwinscore{93.26}             & \robotwinscore{91.98}             & \robotwinscore{92.62}             \\
				AIM~\citep{fan2026aim}                                                     & \href{https://huggingface.co/AUTMOEN999/AIM}{\cmark}                                   & \robotwinscore{94.00}             & \robotwinscore{92.10}             & \robotwinscore{93.05}             \\
				ImageWAM~\citep{zhang2026imagewam}                                         & \href{https://huggingface.co/yuyangalin/ImageWAM-FLUX.2-4B-RoboTwin}{\cmark}           & \robotwinscore{93.20}             & \robotwinscore{93.56}             & \robotwinscore{93.38}             \\
				LingBot-VA 2.0~\citep{zhang2026lingbotva2}                                 & \xmark                                                                                 & \robotwinscore{93.80}             & \robotwinscore{93.40}             & \robotwinscore{93.60}             \\
				Next Forcing~\citep{xu2026nextforcing}                                     & \href{https://huggingface.co/gangweix/next-forcing-posttrain-robotwin}{\cmark}         & \robotwinscore{94.10}             & \robotwinscore{93.50}             & \robotwinscore{93.80}             \\
				ABot-M0.5~\citep{chen2026abotm05}                                          & \href{https://huggingface.co/acvlab/ABot-M0.5-RoboCasa365}{\cmark}                     & \robotwinscore{94.00}             & \robotwinscore{94.20}             & \robotwinscore{94.10}             \\
				MotuBrain~\citep{motubrain2026}                                            & \xmark                                                                                 & \underline{\robotwinscore{95.80}} & \underline{\robotwinscore{96.08}} & \underline{\robotwinscore{95.94}} \\
				\rowcolor[gray]{0.95}
				\textbf{\AMOVideo{}}                                                       & \cmark                                                                                 & \robotwinscore{92.80}             & \robotwinscore{91.60}             & \robotwinscore{92.20}             \\
				\rowcolor[gray]{0.95}
				\textbf{\AMOImage{}}                                                       & \cmark                                                                                 & \textbf{\robotwinscore{96.04}}    & \textbf{\robotwinscore{96.20}}    & \textbf{\robotwinscore{96.12}}    \\
				\bottomrule
			\end{tabular}}
	\end{minipage}\hfill
	\begin{minipage}[t]{0.485\textwidth}
		\centering
		\caption{RoboTwin 2.0 success rate (\%) under the clean-to-random protocol: training on clean demonstrations only and evaluation in clean and randomized scenes.}
		\label{tab:robotwin-c2r}
		\resizebox{\linewidth}{!}{%
			\begin{tabular}{lHccc}
				\toprule
				\textbf{Model}                                                                       & \textbf{Open-source}                                                                      & \textbf{Clean}                    & \textbf{Randomized}               & \textbf{Average}                  \\
				\midrule
				\multicolumn{5}{l}{\textcolor{awomolinkcolor}{\textbf{\textit{VLAs}}}}                                                                                                                                                                                                                       \\
				starVLA~\citep{community2026starvlalegolikecodebasevisionlanguageaction}             & \href{https://huggingface.co/StarVLA/Qwen3-VL-OFT-Robotwin2}{\cmark}                      & \robotwinscore{46.52}             & \robotwinscore{3.16}              & \robotwinscore{24.84}             \\
				GalaxeaVLA~\citep{jiang2025galaxeaopenworlddatasetg0}                                & \href{https://huggingface.co/OpenGalaxea/G0-VLA}{\cmark}                                  & \robotwinscore{62.70}             & \robotwinscore{12.72}             & \robotwinscore{37.71}             \\
				Xiaomi Robotics-0~\citep{cai2026xiaomirobotics0opensourcedvisionlanguageactionmodel} & \href{https://huggingface.co/XiaomiRobotics/Xiaomi-Robotics-0-Pretrain}{\cmark}           & \robotwinscore{62.90}             & \robotwinscore{18.20}             & \robotwinscore{40.55}             \\
				EventVLA~\citep{yang2026eventvlaeventdrivenvisualevidence}                           & \href{https://huggingface.co/ganlinyang/EventVLA}{\cmark}                                 & \robotwinscore{65.60}             & \robotwinscore{15.70}             & \robotwinscore{40.65}             \\
				X-VLA~\citep{zheng2025xvlasoftpromptedtransformerscalable}                           & \href{https://huggingface.co/2toINF/X-VLA-Pt}{\cmark}                                     & \underline{\robotwinscore{68.00}} & \underline{\robotwinscore{20.90}} & \underline{\robotwinscore{44.45}} \\
				$\pi_{0.5}$~\citep{intelligence2025pi05visionlanguageactionmodelopenworld}           & \href{https://huggingface.co/lerobot/pi05_base}{\cmark}                                   & \textbf{\robotwinscore{70.70}}    & \textbf{\robotwinscore{46.00}}    & \textbf{\robotwinscore{58.35}}    \\
				\midrule
				\multicolumn{5}{l}{\textcolor{awomolinkcolor}{\textbf{\textit{WAMs}}}}                                                                                                                                                                                                                       \\
				AHA-WAM~\citep{cai2026ahawamasynchronoushorizonadaptiveworldactionmodeling}          & \href{https://huggingface.co/SereneC/AHA-WAM-RoboTwin2.0}{\cmark}                         & \robotwinscore{64.30}             & \robotwinscore{3.20}              & \robotwinscore{33.75}             \\
				FastWAM~\citep{yuan2026fastwamworldactionmodels}                                     & \href{https://huggingface.co/yuanty/fastwam}{\cmark}                                      & \robotwinscore{77.80}             & \robotwinscore{1.90}              & \robotwinscore{39.85}             \\
				Abot-M0~\citep{yang2026abotm0vlafoundationmodel}                                     & \href{https://huggingface.co/acvlab/ABot-M0-RoboTwin2}{\cmark}                            & \robotwinscore{57.40}             & \robotwinscore{30.36}             & \robotwinscore{43.88}             \\
				X-WAM~\citep{guo2026xwam}                                                            & \href{https://huggingface.co/sharinka0715/X-WAM-checkpoints}{\cmark}                      & \robotwinscore{70.00}             & \robotwinscore{25.80}             & \robotwinscore{47.90}             \\
				Spatial Forcing~\citep{li2025spatialforcingimplicitspatial}                          & \href{https://huggingface.co/haofuly/spatial-forcing-7b-finetuned-libero-spatial}{\cmark} & \robotwinscore{77.20}             & \robotwinscore{26.74}             & \robotwinscore{51.97}             \\
				OLA-Geo                                                                              & \xmark                                                                                    & \robotwinscore{82.96}             & \robotwinscore{33.64}             & \robotwinscore{58.30}             \\
				4D-WAM~\citep{yang20264dwaminfusingspatiotemporalawareness}                          & \href{https://huggingface.co/lishanyang/4dwam_fastwam_joint_robotwin_full}{\cmark}        & \robotwinscore{81.50}             & \robotwinscore{41.80}             & \robotwinscore{61.65}             \\
				GigaBrain-0.7~\citep{gigabrainteam2026gigabrain07scalingembodiedfoundation}          & \href{https://huggingface.co/open-gigaai/GigaBrain-0.7-3.5B-RoboTwin2.0-Clean}{\cmark}    & \robotwinscore{66.80}             & \underline{\robotwinscore{67.90}} & \robotwinscore{67.35}             \\
				OLA-Sem                                                                              & \xmark                                                                                    & \robotwinscore{75.12}             & \robotwinscore{67.56}             & \robotwinscore{71.34}             \\
				\rowcolor[gray]{0.95}
				\textbf{\AMOVideo{}}                                                                 & \cmark                                                                                    & \underline{\robotwinscore{84.60}} & \robotwinscore{64.80}             & \underline{\robotwinscore{74.70}} \\
				\rowcolor[gray]{0.95}
				\textbf{\AMOImage{}}                                                                 & \cmark                                                                                    & \textbf{\robotwinscore{88.2}}    & \textbf{\robotwinscore{84.2}}             & \textbf{\robotwinscore{86.2}}    \\
				\bottomrule
			\end{tabular}}
	\end{minipage}
\end{table}
\auditproofblockpath{audit/robotwin2}{full-2606.30552-pi0,full-2512.13030-xvla,full-2601.18692}
\endgroup

%% file: tables/robocasa365_error_fit.tex
\begin{minipage}{\linewidth}
	\captionsetup{type=table}
	\centering
	\captionsetup{justification=justified,singlelinecheck=true}
	\caption{Fitting parameters of \cref{fig:robocasa365-error-sr}.}
	\label{tab:robocasa365-error-fit}
	\reporttablesetup
	\adjustbox{max width=\textwidth}{%
	\begin{tabular}{llccccc}
		\toprule
		\textbf{Task group} & \textbf{Fitted relation} & \textbf{Checkpoints} & \textbf{$b$} & \textbf{$a$} & \textbf{$R^2$} & \textbf{RMSE} \\
		\midrule
		\multirow{2}{*}{Overall} & $\log_{10}\mathrm{MAE}=a+b\log_{10}\mathrm{loss}$ & 24 & 1.48 & 1.11 & 0.98 & 0.018 \\
		 & $\mathrm{SR}=a+b\log_{10}\mathrm{loss}$ & 6 & $-56.8$ & $-35.6$ & 0.96 & 1.0 \\
		\midrule
		\multirow{2}{*}{Atomic (seen)} & $\log_{10}\mathrm{MAE}=a+b\log_{10}\mathrm{loss}$ & 24 & 1.60 & 1.19 & 0.99 & 0.017 \\
		 & $\mathrm{SR}=a+b\log_{10}\mathrm{loss}$ & 6 & $-49.6$ & 5.1 & 0.90 & 1.5 \\
		\midrule
		\multirow{2}{*}{Composite (seen)} & $\log_{10}\mathrm{MAE}=a+b\log_{10}\mathrm{loss}$ & 24 & 1.35 & 1.04 & 0.90 & 0.028 \\
		 & $\mathrm{SR}=a+b\log_{10}\mathrm{loss}$ & 6 & $-103.7$ & $-135.9$ & 0.97 & 1.1 \\
		\midrule
		\multirow{2}{*}{Composite (unseen)} & $\log_{10}\mathrm{MAE}=a+b\log_{10}\mathrm{loss}$ & 19 & 1.09 & 0.34 & 0.38 & 0.012 \\
		 & $\mathrm{SR}=a+b\log_{10}\mathrm{loss}$ & 5 & $-167.5$ & $-184.4$ & 0.06 & 2.9 \\
		\bottomrule
	\end{tabular}}
\end{minipage}

%% file: tables/sft_action_ablation.tex
\begin{table}[!tp]
	\centering
	\captionsetup{justification=justified,singlelinecheck=true}
	\caption{Action-space ablations.}
	\label{tab:sft-ablation}
	\reporttablesetup
	\begin{subtable}[t]{0.49\linewidth}
		\centering
		\caption{Rotation representation}
		\label{tab:sft-ablation-rotation}
		\begin{tabular}{lccc}
			\toprule
			\textbf{Rotation} & \textbf{LIBERO-Plus} & \textbf{RoboCasa atom} & \textbf{Avg} \\
			\midrule
			3D axis-angle & 88.9 & 79.7 & 84.3 \\
			\rowcolor{amoShade}
			6D representation & \textbf{89.0} & \textbf{80.6} & \textbf{84.8} \\
			\midrule
			$\Delta$ & +0.1 & +0.9 & +0.5 \\
			\bottomrule
		\end{tabular}
	\end{subtable}\hfill
	\begin{subtable}[t]{0.49\linewidth}
		\centering
		\caption{Action normalization}
		\label{tab:sft-ablation-normalization}
		\begin{tabular}{lccc}
			\toprule
			\textbf{Normalization} & \textbf{LIBERO-Plus} & \textbf{RoboCasa atom} & \textbf{Avg} \\
			\midrule
			None & 87.6 & 77.6 & 82.6 \\
			\rowcolor{amoShade}
			q01/q99 & \textbf{89.0} & \textbf{80.6} & \textbf{84.8} \\
			\midrule
			$\Delta$ & +1.4 & +3.0 & +2.2 \\
			\bottomrule
		\end{tabular}
	\end{subtable}
\end{table}

%% file: section/07_real_world_experiments.tex
\section{Real-World Post-Training}
\label{sec:real_world_experiments}
We evaluate \AMOVideo{} and \AMOImage{} on the Piper platform, comparing them with $\pi_{0.5}$~\cite{intelligence2025pi05visionlanguageactionmodelopenworld} and DreamZero~\cite{ye2026world}. The experiments measure atomic manipulation under seen conditions, transfer to unseen conditions, and generalization to compositions of learned atomic skills.

\subsection{Atomic Skill Benchmark}
\label{sec:atom_benchmarks}

We design the Real-World Atomic Skill Benchmark to evaluate compositional generalization from atomic tasks. The design treats each individual task goal as a reusable skill unit. Seen atomic tasks assess the execution of trained skills, unseen atomic conditions assess transfer across task parameters, and compositional tasks assess whether these skills can be reused to complete multiple goals under a single instruction.

\begin{figure}[htp]
    \centering
    \includegraphics[
        width=\linewidth,
        height=0.48\textheight,
        keepaspectratio
    ]{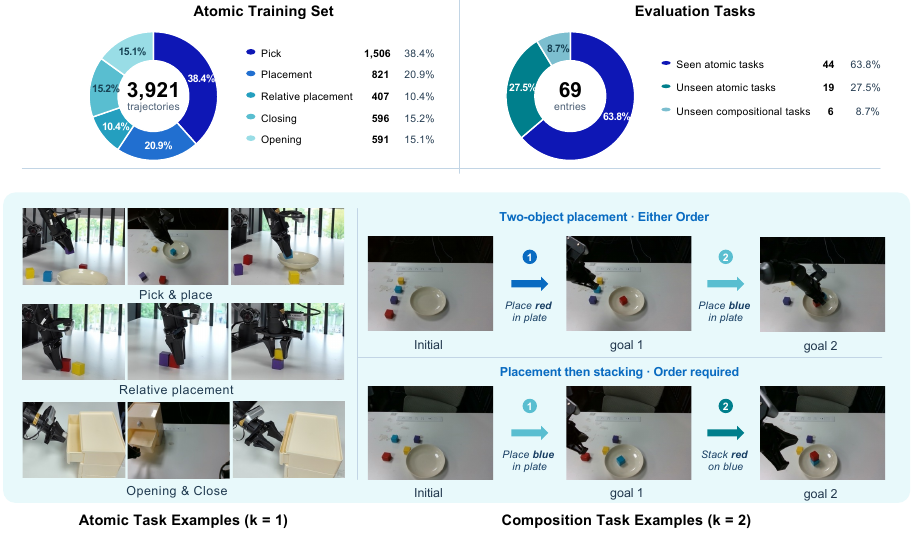}
    \caption{Real-World Atomic Skill Benchmark on Piper. Policies are trained only on single-goal demonstrations and evaluated on both atomic tasks and compositions of two trained skills. The upper panels show 3,921 atomic demonstration trajectories and 69 evaluation entries, comprising 44 seen atomic entries, 19 unseen atomic entries, and 6 compositional entries. The lower panels illustrate atomic skills and their composition. Two-object plate placement permits either order; plate placement followed by stacking requires the specified order. Composition length $k$ counts atomic task goals, and all evaluated compositions have $k=2$.}
    \label{fig:real_world_atom_benchmark}
\end{figure}

We collect 3,921 demonstrations for five atomic task types, varying block colors, spatial relations, and drawer levels within each family. Each demonstration provides supervision for an individual goal. Piper post-training uses only atomic-task demonstrations, with compositional instructions reserved for evaluation. This design tests whether learning individual operations supports repeated use of the same skill for different objects and the ordered execution of different skills. \Cref{fig:real_world_atom_benchmark} summarizes the training collection and evaluation design.

The training collection covers five atomic task types:

\begin{itemize}
    \item \textit{Pick.}\quad
    The policy grasps the named object. Standalone grasping demonstrations provide supervision for object acquisition, a component shared by subsequent@ placement tasks.

    \item \textit{Placement.}\quad
    The policy picks up a named block and places it inside a container. Training uses blue, purple, red, and yellow blocks and a white plate. Held-out evaluation introduces green and orange blocks for white-plate placement and a black basket for placement of the four training colors.

    \item \textit{Relative placement.}\quad
    The policy places a target block in the instructed relation to a reference block. Training covers front, behind, right, and on-top relations, with on-top placement requiring physical stacking. Seen evaluation includes five target and reference color pairs per relation. Left placement is reserved for held-out evaluation.

    \item \textit{Closing.}\quad
    The policy fully closes the specified drawer. Training covers the second and third drawers from the top; first-drawer closing is reserved for held-out evaluation.

    \item \textit{Opening.}\quad
    The policy fully opens the specified drawer. Training covers the first and second drawers from the top; third-drawer opening is reserved for held-out evaluation. Drawer levels are numbered from top to bottom.
\end{itemize}

The benchmark contains 69 entries, each entry specifies an instruction, an object arrangement, and an initial robot pose. The 44 seen atomic entries comprise 10 single-block plate placements, 20 relative placements, 7 drawer closings, and 7 drawer openings. The 19 held-out atomic entries vary spatial relations, drawer action and level pairings, block colors, and destination containers. Together with the 6 compositional entries, they form the 25-entry unseen split. Atomic task results are aggregated by category over their color, spatial, and scene variants.

Composition length $k$ counts the atomic tasks specified by an instruction. A single-block placement has $k=1$, encompassing grasping, transport, and release. Four require placing two named blocks into the plate in either order, testing repeated use of the placement skill across objects. Two require plate placement followed by stacking, testing ordered integration of placement and relative-placement skills. In the latter tasks, the first operation creates the configuration required by the second: the block placed in the plate becomes the support for stacking. These two composition types assess both skill reuse across multiple objects and execution of dependent goals under a compound instruction.

Before each execution, an operator restores the object arrangement from the three-camera reference images and resets the arms to the specified starting pose. Atomic tasks have a 60-second budget, and compositional tasks have a 120-second budget. The operator ends an execution when its goal is complete. Executions that reach the time limit without completing the goal receive a failure label.

Success is scored manually as a binary outcome. Container placement requires the target block inside the specified container; relative placement requires the instructed relation; drawer manipulation requires a complete opening or closing of the target drawer. Two-object placement requires both blocks inside the plate. Ordered composition requires plate placement followed by stacking, with the completed stack inside the plate.

\subsection{Experiment Setup}
\label{sec:experiment_setup}
Models receive three RGB views from the front, left-wrist, and right-wrist cameras, together with a 14-dimensional state comprising twelve joint positions in radians and two gripper openings in meters. The workspace contains colored blocks, a white plate, a black basket, and a three-level drawer unit. Block-manipulation instructions specify the right gripper. Spatial relations follow the front-camera image: front and behind correspond to positions below and above the reference block, respectively, while left and right follow the image axes. On-top placement requires physical stacking.

\label{sec:real_world_baselines}
We select $\pi_{0.5}$~\cite{intelligence2025pi05visionlanguageactionmodelopenworld}
and DreamZero~\cite{ye2026world} as representative baselines for VLA models and
WAMs, respectively. $\pi_{0.5}$ generates actions conditioned on visual
observations and language instructions, while DreamZero jointly predicts
future video and robot actions. We initialize $\pi_{0.5}$ from the official checkpoint through OpenPI, which is pretrained on more
than 10,000 hours of robot data. The evaluated DreamZero baseline starts
Piper adaptation from the video-pretrained Wan2.2-TI2V-5B backbone, whereas
both Awomo-0.5 variants start from our pretrained checkpoints.
Thus, the DreamZero baseline uses the DreamZero architecture with a
Wan2.2 initialization; it is not initialized from a robot-pretrained
DreamZero policy checkpoint. Both baselines are fine-tuned on the same Piper
demonstration collection of 3,921 trajectories, with common atomic task definitions in the Atomic Skill
Benchmark. Model-specific data conversion, optimization, and deployment
settings are detailed in \cref{app:real-world}. All
policies are evaluated using the same instructions, reference scenes,
execution budgets, and success criteria. These comparisons measure the
performance of the complete adapted policies under a common downstream
protocol; they do not isolate architecture from pretraining data and
initialization.

\subsection{Real-World Results}
\label{sec:real_world_results}

\Cref{tab:overall_conditions} summarizes seen conditions, unseen conditions, unseen compositional tasks, and overall performance. The unseen compositional tasks average weights the six compositional entries equally. Using the same real demonstration for fine-tuning, both Awomo-0.5 models outperform the baselines overall and on compositional generalization tasks. These results demonstrate effective adaptation of our pretrained models to real-world manipulation and their ability to reuse atomic skills to complete multi-goal instructions using only atomic-task supervision.

\begin{table}[!tp]
    \centering
    \caption{Success rate (\%) on the Atomic Skill Benchmark, with success counts and evaluation totals. Composition avg. reports the mean success across the six compositional entries.}
    \label{tab:overall_conditions}
    \reporttablesetup
    \begin{tabularx}{\textwidth}{l*{4}{>{\centering\arraybackslash}X}}
        \toprule
        \textbf{Model} & \textbf{Seen conditions} & \textbf{Unseen conditions} & \textbf{Unseen composition tasks avg.} & \textbf{Overall} \\
        \midrule
        \multicolumn{5}{l}{\tablegroup{Baselines}} \\
        $\pi_{0.5}$~\cite{intelligence2025pi05visionlanguageactionmodelopenworld} & 77.3 (34/44) & \textbf{57.9 (11/19)} & 0.0 (0/6) & 65.2 (45/69) \\
        DreamZero~\cite{ye2026world} & 63.6 (28/44) & 42.1 (8/19) & 0.0 (0/6) & 52.2 (36/69) \\
        \midrule
        \multicolumn{5}{l}{\tablegroup{Awomo-0.5 models}} \\
        \rowcolor{amoShade}
        \textbf{\AMOVideo{}} & \underline{81.8 (36/44)} & \underline{52.6 (10/19)} & \underline{33.3 (2/6)} & \underline{69.6 (48/69)} \\
        \rowcolor{amoShade}
        \textbf{\AMOImage{}} & \textbf{88.6 (39/44)} & \textbf{57.9 (11/19)} & \textbf{83.3 (5/6)} & \textbf{79.7 (55/69)} \\
        \bottomrule
    \end{tabularx}
\end{table}

\subsubsection{Seen Conditions Evaluation}
\label{sec:seen_conditions_evaluation}

\Cref{tab:seen_conditions} groups the 44 seen entries into four atomic task categories. \AMOImage{} leads at 88.6\%, followed by \AMOVideo{} at 81.8\%, $\pi_{0.5}$ at 77.3\%, and DreamZero at 63.6\%.

\begin{table}[!tp]
    \centering
    \caption{Success rate (\%) by seen atomic task category, with success counts and evaluation totals.}
    \label{tab:seen_conditions}
    \reporttablesetup
    \begin{tabularx}{\textwidth}{l*{4}{>{\centering\arraybackslash}X}}
        \toprule
        \textbf{Model} & \textbf{Pick \& Place to white plate} & \textbf{Relative placement} & \textbf{Close drawers 2-3} & \textbf{Open drawers 1-2} \\
        \midrule
        \multicolumn{5}{l}{\tablegroup{Baselines}} \\
        $\pi_{0.5}$~\cite{intelligence2025pi05visionlanguageactionmodelopenworld} & \textbf{100.0} (10/10) & 50.0 (10/20) & \textbf{100.0} (7/7) & \textbf{100.0} (7/7) \\
        DreamZero~\cite{ye2026world} & 90.0 (9/10) & 35.0 (7/20) & \textbf{100.0} (7/7) & 71.4 (5/7) \\
        \midrule
        \multicolumn{5}{l}{\tablegroup{Awomo-0.5 models}} \\
        \rowcolor{amoShade}
        \textbf{\AMOVideo{}} & \textbf{100.0} (10/10) & 60.0 (12/20) & \textbf{100.0} (7/7) & \textbf{100.0} (7/7) \\
        \rowcolor{amoShade}
        \textbf{\AMOImage{}} & \textbf{100.0} (10/10) & \textbf{75.0} (15/20) & \textbf{100.0} (7/7) & \textbf{100.0} (7/7) \\
        \bottomrule
    \end{tabularx}
\end{table}

The Awomo-0.5 models' advantage over $\pi_{0.5}$ on seen conditions comes entirely from relative placement. Both Awomo-0.5 variants and $\pi_{0.5}$ achieve 100.0\% on plate placement and the seen drawer tasks. Relative placement requires identifying the target and reference blocks and satisfying the instructed spatial relation. \AMOImage{} and \AMOVideo{} improve over $\pi_{0.5}$ by 25.0 and 10.0 percentage points in this category, respectively, demonstrating more reliable execution of instructions that combine object identities with spatial constraints. \AMOImage{} achieves 100.0\% on front and behind placement and 80.0\% on stacking, showing successful execution of both planar relations and physical block-on-block placement. Its 20.0\% success rate on right placement identifies this relation as the main remaining weakness under seen conditions. \Cref{fig:real_world_executions}(a)-(c) illustrates successful plate placement, stacking, and drawer opening, showing the progression from the initial scene to the completed task goal.

\subsubsection{Unseen Conditions Evaluation}
\label{sec:unseen_conditions_evaluation}

The unseen atomic entries test five categories. Left placement uses five pairs of target and reference colors: (red, yellow), (red, blue), (blue, purple), (purple, blue), and (yellow, red). The color and container categories introduce green and orange blocks and a black basket. Container transfer uses one entry for each training color (blue, purple, red, and yellow). \Cref{tab:unseen_conditions} aggregates the color and scene variants within each category.

\begin{table}[!tp]
    \centering
    \caption{Success rate (\%) by unseen atomic task category, with success counts and evaluation totals.}
    \label{tab:unseen_conditions}
    \reporttablesetup
    \begin{tabularx}{\textwidth}{l*{5}{>{\centering\arraybackslash}X}}
        \toprule
        \textbf{Model} & \mbox{\textbf{Left of reference}} & \mbox{\textbf{Close drawer 1}} & \mbox{\textbf{Open drawer 3}} & \mbox{\textbf{New colors to plate}} & \mbox{\textbf{To black basket}} \\
        \midrule
        \multicolumn{6}{l}{\tablegroup{Baselines}} \\
        $\pi_{0.5}$~\cite{intelligence2025pi05visionlanguageactionmodelopenworld} & 0.0 (0/5) & \textbf{100.0} (3/3) & 0.0 (0/3) & \textbf{100.0} (4/4) & \textbf{100.0} (4/4) \\
        DreamZero~\cite{ye2026world} & 0.0 (0/5) & 66.7 (2/3) & 0.0 (0/3) & 50.0 (2/4) & \textbf{100.0} (4/4) \\
        \midrule
        \multicolumn{6}{l}{\tablegroup{Awomo-0.5 models}} \\
        \rowcolor{amoShade}
        \textbf{\AMOVideo{}} & 0.0 (0/5) & \textbf{100.0} (3/3) & 0.0 (0/3) & 75.0 (3/4) & \textbf{100.0} (4/4) \\
        \rowcolor{amoShade}
        \textbf{\AMOImage{}} & 0.0 (0/5) & \textbf{100.0} (3/3) & 0.0 (0/3) & \textbf{100.0} (4/4) & \textbf{100.0} (4/4) \\
        \bottomrule
    \end{tabularx}
\end{table}

The placement results reveal selective transfer of learned atomic skills. Color and container changes preserve the goal of placing a named block inside a container. All four models achieve 100.0\% on black-basket placement, and \AMOImage{} maintains 100.0\% on unseen colors, matching $\pi_{0.5}$. \AMOVideo{} achieves 75.0\% on color transfer. These outcomes demonstrate successful extension of the trained placement goal to objects and destinations excluded from real adaptation.

\begin{figure}[p]
    \centering
    \includegraphics[
        width=\linewidth,
        height= 0.95\textheight
    ]{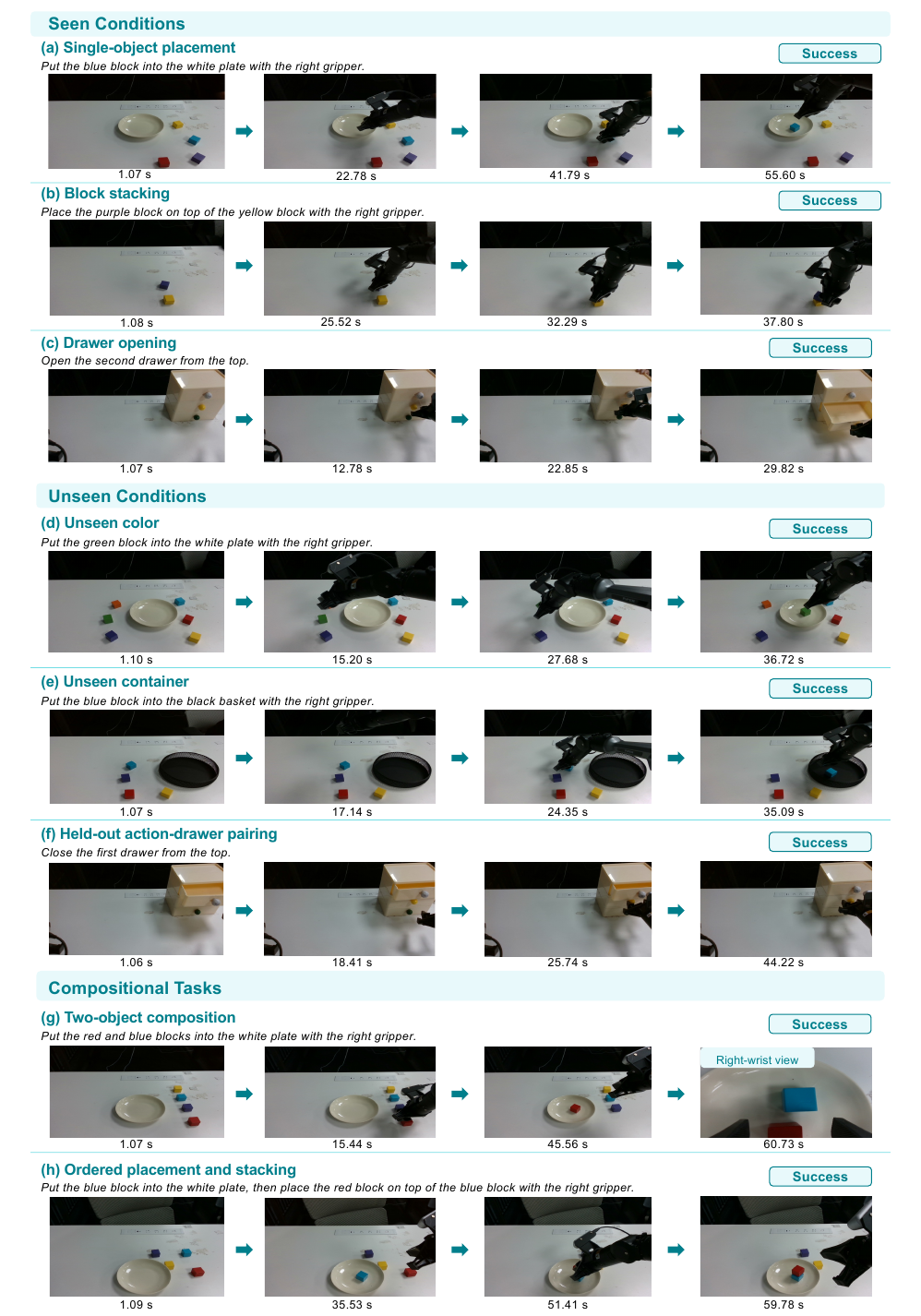}
    \caption{Representative successful \AMOImage{} executions.}
    \label{fig:real_world_executions}
\end{figure}

The shared zero success rates on left placement and third-drawer opening identify a common generalization gap across the evaluated policies. Left placement requires executing a spatial relation absent from training, while third-drawer opening applies a familiar action to a level trained only for closing. All four models record successes on the corresponding seen task families, yet none completes these held-out conditions. Their failures locate the gap in extending learned operations to these specific spatial and action-level requirements. Drawer transfer further illustrates this selectivity. Both Awomo-0.5 models achieve 100.0\% on first-drawer closing, although training covers that level through opening. The contrasting outcomes for first-drawer closing and third-drawer opening show asymmetric transfer between action-level pairings. \Cref{fig:real_world_executions}(d)-(f) illustrates successful \AMOImage{} executions under changes in block color, destination container, and drawer action-level pairing.

\subsubsection{Compositional Tasks Generalization}
\label{sec:compositional_tasks_generalization}

The compositional entries combine trained atomic skills under a single instruction. Four require placing two named blocks into the white plate, with either placement order permitted. Two require placing one block into the plate and then stacking a second block on it. \Cref{tab:compositional_tasks} lists the complete prompts and scores completion of the full instruction.

\begin{table}[htp]
    \centering
    \caption{Success rate (\%) on compositional instructions. Each prompt is evaluated once.}
    \label{tab:compositional_tasks}
    \reporttablesetup[1.12]
    \begin{tabularx}{\textwidth}{>{\raggedright\arraybackslash}Xcccc}
        \toprule
        \textbf{Prompt} & $\pi_{0.5}$~\cite{intelligence2025pi05visionlanguageactionmodelopenworld} & DreamZero~\cite{ye2026world} & \textbf{\AMOVideo{}} & \textbf{\AMOImage{}} \\
        \midrule
        \multicolumn{5}{l}{\tablegroup{Two specified blocks into the white plate}} \\
        put the red and blue blocks into the white plate with the right gripper & 0.0 & 0.0 & 0.0 & \textbf{100.0} \\
        put the purple and yellow blocks into the white plate with the right gripper & 0.0 & 0.0 & \textbf{100.0} & \textbf{100.0} \\
        put the red and yellow blocks into the white plate with the right gripper & 0.0 & 0.0 & 0.0 & \textbf{100.0} \\
        put the blue and purple blocks into the white plate with the right gripper & 0.0 & 0.0 & \textbf{100.0} & \textbf{100.0} \\
        \midrule
        \multicolumn{5}{l}{\tablegroup{White-plate placement followed by stacking}} \\
        put the blue block into the white plate, then place the red block on top of the blue block with the right gripper & 0.0 & 0.0 & 0.0 & \textbf{100.0} \\
        put the red block into the white plate, then place the yellow block on top of the red block with the right gripper & 0.0 & 0.0 & 0.0 & 0.0 \\
        \midrule
        \textbf{All compositional entries} & 0.0 & 0.0 & 33.3 & \textbf{83.3} \\
        \bottomrule
    \end{tabularx}
\end{table}

The compositional results demonstrate reuse of atomic skills under compound instructions excluded from Piper fine-tuning. \AMOImage{} and \AMOVideo{} achieve 83.3\% and 33.3\% across the six compositional entries, respectively, while both baselines achieve 0.0\%. These results establish real-world transfer from training on individual task goals to executing multiple goals within a single instruction.

Two-object placement tests repeated use of the same skill for different named objects. \AMOImage{} completes all evaluated object pairs, while \AMOVideo{} achieves 50.0\%. Both Awomo-0.5 variants and $\pi_{0.5}$ achieve 100.0\% on seen single-object plate placement. Their different compositional outcomes therefore distinguish the ability to extend a successful placement operation to multiple instructed objects within one execution.

Ordered placement and stacking tests the integration of two different skills with a dependency between their goals. The first operation moves the support block into the plate; the second uses that block as the stacking reference and must follow the specified order. \AMOImage{} achieves 50.0\% and is the only model to complete an evaluated instruction in this category. Its successful execution demonstrates coordination of container placement and relative placement under a temporal constraint. The lower success rate compared with two-object placement identifies ordered composition as a remaining challenge. \Cref{fig:real_world_executions}(g) and (h) illustrates these two forms of skill reuse. The two-object sequence repeats plate placement for the red and blue blocks. The ordered sequence places the blue block into the plate and then uses the resulting configuration to stack the red block on it.

%% file: appendix.tex
\clearpage
\appendix
\crefalias{section}{appendix}
\crefalias{subsection}{appendix}
\section{Pretraining Data Details}
\subsection{UMI Action Solving}
\label{app:umi-action-solving}
UMI recordings are not robot trajectories; the end-effector state and the action stream must be solved from multi-camera video, 6D pose reconstructions, and raw gripper encoder readings. The constituent streams (camera frames at $\ge\SI{30}{Hz}$, pose at $\ge\SI{30}{Hz}$, and the gripper encoder at $\ge\SI{50}{Hz}$) are first resampled onto a common timestamp grid, interpolating pose and encoder readings onto the visual frames only within intervals marked valid, so that tracking losses propagate as masked intervals rather than fabricated measurements. Each gripper pose is transformed into a common reference frame $c$ using the calibrated extrinsics, and the encoder distance is mapped to a normalized closure $g_t = \mathrm{clip}\bigl((d_{\mathrm{open}} - d_t) / (d_{\mathrm{open}} - d_{\mathrm{closed}}),\, 0,\, 1\bigr)$, so that $0$ denotes open and $1$ denotes closed as in the unified action space, yielding the state.

\subsection{UMI Retargeting}
\label{app:umi-retargeting}
Actions follow the same absolute parameterization as robot data: each gripper contributes its end-effector position (3), 6D rotation (6), and gripper closure (1) in the reference frame. The two grippers populate the corresponding slots of the two mirrored 29-D arm blocks, so a single bimanual recording fills both arms; slots the rig cannot supply (dexterous hand, base, torso, head) are excluded by the validity mask.

\subsection{Signal Thresholds}
\label{app:signal-thresholds}
The signal validation checks of \cref{sec:data-cleaning} use the following criteria.
\begin{enumerate}
    \item \textbf{Tracking validity.} An episode is rejected when the logged end-effector state does not follow the action stream, judged by an amplitude ratio of at least $3\times$ together with a per-axis correlation below $0.5$, or when more than \SI{2}{\percent} of frames are misaligned between the video and signal streams.
    \item \textbf{Edge inactivity.} Leading and trailing stretches in which the state barely moves are trimmed.
        Thresholds are set from the $p99.5$ of single-frame deltas for the embodiment in question, and a stretch
        counts as inactive once mean end-effector translation and geodesic rotation fall below \SI{2}{cm/s} and \SI{5}{\degree}/s. Pauses inside an episode are left alone, because excising them would concatenate frames that were never adjacent in time. Discontinuities such as jerk and spike outliers are caught separately with robust median-MAD screening.
    \item \textbf{Motion corroboration.} Reported state motion is checked against the imagery. A frame that
        reports movement while every camera view is visually still is sensor jitter and is trimmed; conversely,
        an end effector that visibly moves under a frozen camera indicates a capture fault, and the episode is removed.
    \item \textbf{Episode rejection.} An episode that surrenders more than \SI{70}{\percent} of its frames to the
        stages above, or whose video is frozen for at least \SI{90}{\percent} of its duration, is discarded.
    \item \textbf{Action magnitude.} In robot data, startup and reset routines near episode boundaries emit sustained large
        actions, such as rapid arm retraction, that stay temporally smooth and state-consistent and so escape
        the earlier checks. Because such excursions skew the quantile statistics used for normalization, samples
        whose single-step end-effector translation exceeds \SI{0.2}{m} or whose single-step rotation exceeds
        \SI{0.5}{rad} are dropped from every source with end-effector actions.
\end{enumerate}

\clearpage
\section{Simulation Post-Training Details}
\label{app:sim-training}
\subsection{RoboDojo}
We train the reported policy for one epoch with a global batch size of 128.

\input{tables/robodojo_episodes}
\FloatBarrier

\subsection{RoboCasa365}
We fine-tune \AMOImage{} for 60,000 steps and \AMOVideo{} for 40,000 steps,
both with a global batch size of 512 and initialization from their respective
pretrained checkpoints. Adaptation uses Human300 demonstrations and
does not use Target50 demonstrations.

\input{tables/robocasa365_episodes}
\FloatBarrier

\subsection{LIBERO-Plus}
We fine-tune both models for 10 epochs with a global batch size of 256,
starting from their respective pretrained checkpoints and using the
LIBERO-Plus training set together with our augmented demonstrations.

\input{tables/libero_plus_episodes}
\FloatBarrier

\subsection{MolmoSpaces}
We fine-tune both models for three epochs with a global batch size of 512,
starting from their respective pretrained checkpoints.

\input{tables/molmospaces_episodes}
\FloatBarrier

\subsection{RoboTwin 2.0}
For the full-data setting, we train the reported policy for five epochs with a global batch size of 256.

\input{tables/robotwin2_episodes}
\FloatBarrier

\subsection{Inference Configuration}
\label{app:inference-config}
\cref{tab:inference-config} summarizes the inference settings used for the reported downstream evaluations.

\input{tables/inference_config}
\FloatBarrier

\clearpage
\section{Real-World Post-Training Details}
\label{app:real-world}
\subsection{Training}
\label{sec:training_inference_details}
The $\pi_{0.5}$~\cite{intelligence2025pi05visionlanguageactionmodelopenworld}, DreamZero~\cite{ye2026world}, and Awomo-0.5 training pipelines use the same 3,921 trajectories. The five training task families receive equal sampling weights.

\paragraph{\AMOImage{}.}
\AMOImage{} is fine-tuned from the pretrained checkpoint for 46,500 optimizer updates using 16 NVIDIA H800 GPUs, a global batch size of 128, and two gradient-accumulation steps. We use AdamW with a peak learning rate of \(2.83\times10^{-5}\), 50 warmup steps, cosine decay to \(2.83\times10^{-6}\), weight decay of \(10^{-5}\), and gradient clipping at 1.0. Data augmentation is applied with probability 0.5, and EMA weights with decay 0.999 are used for evaluation.

\paragraph{\AMOVideo{} and DreamZero.}
Both use a global batch size of 128, a 24-step action horizon, 33-frame training sequences, and data augmentation with probability 0.5. Both use 24,800 adaptation updates over 800 epochs and 16 NVIDIA H200 GPUs. The learning rate follows cosine decay from $2.83\times10^{-5}$ to $2.83\times10^{-6}$ after 50 warmup updates. Training image sequences are sampled at 5\,Hz and robot states and actions at 15\,Hz.

\paragraph{$\pi_{0.5}$.}
The $\pi_{0.5}$ adaptation runs for 18,006 updates with a per-process batch size of 24. Its learning rate follows cosine decay from $2.5\times10^{-5}$ to $2.5\times10^{-6}$ after 901 warmup updates. The training pipeline uses robot data sampled at 30\,Hz and applies min-max normalization to states and actions.

\subsection{Inference}
\label{app:real-world-inference}
All policies are deployed on an NVIDIA RTX 5090 host. \AMOImage{}, \AMOVideo{}, and DreamZero use three-camera mosaics of $320\times288$ pixels. \AMOImage{} conditions on the current mosaic, predicts a 24-step action chunk, and executes the full chunk before replanning. \AMOVideo{} conditions on a 25-frame observation history sampled at 5\,Hz, predicts 24 actions, and executes the full chunk before replanning. $\pi_{0.5}$ receives the three current camera views separately, each resized to $224\times224$ pixels, together with the current robot state. It predicts a 50-step action chunk and executes the first 20 actions before acquiring new observations and replanning. \Cref{tab:inference-config} lists the denoising steps and control rates of both Awomo-0.5 models.

%% file: tables/robodojo_episodes.tex
\begin{table}[htp]
\centering
\caption{RoboDojo simulation task and episode counts per seed.}
\label{tab:robodojo-episodes}
\begin{tabular}{lcccccc}
\toprule
 & \textbf{Generalization} & \textbf{Precision} & \textbf{Long-Horizon} & \textbf{Memory} & \textbf{Open} & \textbf{Total} \\
\midrule
\textbf{Tasks} & 12 & 8 & 8 & 6 & 8 & 42 \\
\textbf{Episodes} & 600 & 400 & 400 & 300 & 400 & 2,100 \\
\textbf{Score weight} & 20\% & 20\% & 20\% & 20\% & 20\% & 100\% \\
\bottomrule
\end{tabular}
\end{table}

\Cref{tab:robodojo-episodes} lists the tasks and episodes of the five
evaluation dimensions per seed. Generalization uses 25 standard and 25 randomized episodes per task.
The paper evaluates most policies with three training seeds, totaling
6,300 episodes per policy. Overall score and success rate are computed
separately as equal-weight averages across the five dimensions:
\[
\mathrm{Overall}(m)=\tfrac{1}{5}
\left(m_{\mathrm{Generalization}}+m_{\mathrm{Precision}}
+m_{\mathrm{Long\text{-}Horizon}}+m_{\mathrm{Memory}}+m_{\mathrm{Open}}\right),
\]
where $m$ denotes either score or success rate.

%% file: tables/robocasa365_episodes.tex
\begin{table}[htp]
\centering
\caption{RoboCasa365 multi-task evaluation task and episode counts.}
\label{tab:robocasa365-episodes}
\begin{tabular}{lcccc}
\toprule
 & \textbf{Atomic (seen)} & \textbf{Composite (seen)} & \textbf{Composite (unseen)} & \textbf{Total} \\
\midrule
\textbf{Tasks} & 18 & 16 & 16 & 50 \\
\textbf{Episodes} & 540 & 480 & 480 & 1,500 \\
\textbf{Score weight} & 36\% & 32\% & 32\% & 100\% \\
\bottomrule
\end{tabular}
\end{table}

\Cref{tab:robocasa365-episodes} lists the tasks and episodes of the three
task groups. The benchmark protocol evaluates 30 episodes per task. Overall averages
task success rates across the 50-task suite:
\[
\mathrm{Overall}=\frac{18\,\mathrm{SR}_{\mathrm{Atomic\text{-}seen}}
+16\,\mathrm{SR}_{\mathrm{Composite\text{-}seen}}
+16\,\mathrm{SR}_{\mathrm{Composite\text{-}unseen}}}{50}.
\]

%% file: tables/libero_plus_episodes.tex
\begin{table}[htp]
\centering
\caption{LIBERO-Plus episode counts.}
\label{tab:libero-plus-episodes}
\begin{tabular}{ccccccccc}
\toprule
 & \textbf{Camera} & \textbf{Robot} & \textbf{Language} & \textbf{Light} & \textbf{Background} & \textbf{Noise} & \textbf{Layout} & \textbf{Total} \\
\midrule
\textbf{Tasks} & 1,599 & 1,550 & 1,537 & 1,142 & 1,076 & 1,601 & 1,525 & 10,030 \\
\textbf{Episodes} & 1,599 & 1,550 & 1,537 & 1,142 & 1,076 & 1,601 & 1,525 & 10,030 \\
\textbf{Score weight} & 14.3\% & 14.3\% & 14.3\% & 14.3\% & 14.3\% & 14.3\% & 14.3\% & 100\% \\
\bottomrule
\end{tabular}
\end{table}

\Cref{tab:libero-plus-episodes} lists the perturbed task instances of the
seven perturbation dimensions. Each task instance is evaluated in one episode.
Overall is the arithmetic mean of the seven dimension success rates, with equal
weights regardless of episode counts.

%% file: tables/molmospaces_episodes.tex
\begin{table}[htp]
\centering
\caption{MolmoSpaces task and episode counts for \AMOVideo{}.}
\label{tab:molmospaces-episodes}
\begin{tabular}{cccccc}
\toprule
 & \textbf{Pick-v1.1} & \textbf{Pick \& Place-v1} & \textbf{Open-v1} & \textbf{Close-v1} & \textbf{Total} \\
\midrule
\textbf{Tasks} & 1,000 & 1,000 & 1,000 & 915 & 3,915 \\
\textbf{Episodes} & 1,000 & 1,000 & 1,000 & 915 & 3,915 \\
\textbf{Score weight} & 25\% & 25\% & 25\% & 25\% & 100\% \\
\bottomrule
\end{tabular}
\end{table}

\Cref{tab:molmospaces-episodes} lists the tasks and episodes of the four
sub-benchmarks. Each task instance is evaluated in one episode. Overall is the macro-average
of the four sub-benchmark oracle success rates, with equal weights regardless
of episode counts:
\[
\mathrm{Overall}=\tfrac{1}{4}\left(
\mathrm{SR}_{\mathrm{Pick}}+\mathrm{SR}_{\mathrm{Place}}+
\mathrm{SR}_{\mathrm{Open}}+\mathrm{SR}_{\mathrm{Close}}\right).
\]

%% file: tables/robotwin2_episodes.tex
\begin{table}[htp]
\centering
\caption{RoboTwin 2.0 task and episode counts per evaluation run.}
\label{tab:robotwin2-episodes}
\begin{tabular}{lccc}
\toprule
 & \textbf{Clean} & \textbf{Randomized} & \textbf{Total} \\
\midrule
\textbf{Tasks} & 50 & 50 & 50 \\
\textbf{Episodes} & 5,000 & 5,000 & 10,000 \\
\textbf{Score weight} & 50\% & 50\% & 100\% \\
\bottomrule
\end{tabular}
\end{table}

\Cref{tab:robotwin2-episodes} lists the tasks and episodes per evaluation run.
Both settings evaluate the same 50 tasks. The full-data protocol trains on
clean and randomized demonstrations; clean-to-random trains on clean
demonstrations only. For both protocols, Average is
\[
\mathrm{Average}=\tfrac{1}{2}
\left(\mathrm{SR}_{\mathrm{Clean}}+\mathrm{SR}_{\mathrm{Randomized}}\right).
\]

%% file: tables/inference_config.tex
\begin{table}[htp]
	\centering
	\captionsetup{justification=justified,singlelinecheck=true}
	\caption{Inference configurations. Control rate is the frequency of predicted actions.}
	\label{tab:inference-config}
	\reporttablesetup
	\begin{tabular*}{\textwidth}{@{\hspace{\tabcolsep}\extracolsep{\fill}}cl*{5}{c}}
		\toprule
		\textbf{Model} & \textbf{Benchmark} & \textbf{Denoising steps} & \textbf{Predicted actions} & \textbf{Replanning steps} & \textbf{Control rate (Hz)} & \textbf{CFG scale} \\
		\midrule
		\multirow{6}{*}{\AMOImage{}} & LIBERO-Plus & 10 & 16 & 16 & 20 & 1 \\
		 & RoboTwin 2.0 & 10 & 16 & 16 & 50 & 1 \\
		 & RoboDojo & 10 & 16 & 8 & 25 & 1 \\
		 & RoboCasa365 & 16 & 16 & 16 & 20 & 1 \\
		 & MolmoSpaces & 16 & 24 & 24 & 15 & 1 \\
		 & Real-world & 16 & 24 & 24 & 15 & 1 \\
		\midrule
		\multirow{6}{*}{\AMOVideo{}} & LIBERO-Plus & 16 & 24 & 24 & 20 & 5 \\
		 & RoboTwin 2.0 & 16 & 16 & 8 & 50 & 5 \\
		 & RoboDojo & 16 & 20 & 10 & 25 & 1 \\
		 & RoboCasa365 & 16 & 24 & 12 & 15 & 1 \\
		 & MolmoSpaces & 16 & 24 & 24 & 15 & 5 \\
		 & Real-world & 16 & 24 & 24 & 15 & 1 \\
		\bottomrule
	\end{tabular*}
\end{table}